\documentclass[10pt,twocolumn,letterpaper]{article}

\providecommand{\lifetrailversion}{arxiv}
\usepackage{etoolbox}
\newif\ifarxiv
\newif\ifsupponly
\ifdefstring{\lifetrailversion}{arxiv}{\arxivtrue}{%
  \ifdefstring{\lifetrailversion}{supp}{\supponlytrue}{%
    \ifdefstring{\lifetrailversion}{camera}{}{\errmessage{Unknown \string\lifetrailversion: use camera, supp, or arxiv}}}}
\ifarxiv
\usepackage[pagenumbers]{cvpr}
\else
\usepackage{cvpr}
\fi

\usepackage{multirow}
\usepackage{colortbl}
\newcommand{\dashedrule}[2]{\noalign{\vskip\aboverulesep}\multicolumn{#1}{c}{} & \multicolumn{#2}{@{}c@{}}{\color{ltMuted}\leaders\hbox{\smash{\rule[0.7\dimexpr\arraystretch\normalbaselineskip\relax]{2.4pt}{\cmidrulewidth}}\hskip 2.4pt}\hskip 0pt plus 1filll\kern0pt}\\[-\arraystretch\normalbaselineskip]\noalign{\vskip\belowrulesep}}
\usepackage{tikz}
\usepackage{pifont}
\usepackage[T1]{fontenc}
\usepackage{listings}
\usepackage[most]{tcolorbox}
\newtcbinputlisting{\promptfile}[2]{%
  listing file={#2}, listing only, breakable, enhanced,
  title={#1}, fonttitle=\bfseries\small, coltitle=black, colbacktitle=orange!15,
  colback=gray!2, colframe=gray!40, boxrule=0.5pt, arc=2pt, left=4pt, right=4pt,
  listing options={basicstyle=\ttfamily\scriptsize, breaklines=true, breakatwhitespace=false,
    columns=fullflexible, keepspaces=true, showstringspaces=false, upquote=true}}

\definecolor{ltBest}{HTML}{D3E9ED}   %
\definecolor{ltGroup}{HTML}{EEF1F5}  %
\definecolor{ltOurs}{HTML}{EAF4F6}   %
\definecolor{ltMuted}{HTML}{7A8291}  %
\definecolor{ltUp}{HTML}{1F8A4C}     %
\definecolor{ltDown}{HTML}{C4452F}   %
\newcommand{\best}[1]{\tikz[baseline=(p.base)]{\node[fill=ltBest, rounded corners=2.5pt, inner xsep=2.5pt, inner ysep=1pt](p){\textbf{#1}};}}
\definecolor{ltQwen}{HTML}{E9E2F6}
\definecolor{ltDeepSeek}{HTML}{DDE8F9}
\definecolor{ltLuna}{HTML}{DFF0DC}
\newcommand{\bestpill}[2]{\tikz[baseline=(p.base)]{\node[fill=#1, rounded corners=2.5pt, inner xsep=2.5pt, inner ysep=1pt](p){\textbf{#2}};}}
\newcommand{\bestq}[1]{\bestpill{ltQwen}{#1}}
\newcommand{\bestd}[1]{\bestpill{ltDeepSeek}{#1}}
\newcommand{\bestl}[1]{\bestpill{ltLuna}{#1}}
\newcommand{\swatch}[1]{\tikz[baseline=-0.6ex]{\node[fill=#1, rounded corners=1.5pt, minimum width=1.6ex, minimum height=1.6ex, inner sep=0pt]{};}}
\newcommand{\tok}[1]{{\scriptsize\color{ltMuted}#1k}}
\newcommand{\incr}{\,{\color{ltUp}\scriptsize$\blacktriangle$}}
\newcommand{\decr}{\,{\color{ltDown}\scriptsize$\blacktriangledown$}}
\newcommand{\dpos}[1]{{\color{ltUp}\scriptsize$+$#1}}
\newcommand{\capicon}[1]{\raisebox{-0.2em}{\includegraphics[height=1.05em]{figs/icons/#1.pdf}}}
\newcommand{\iconPers}{\capicon{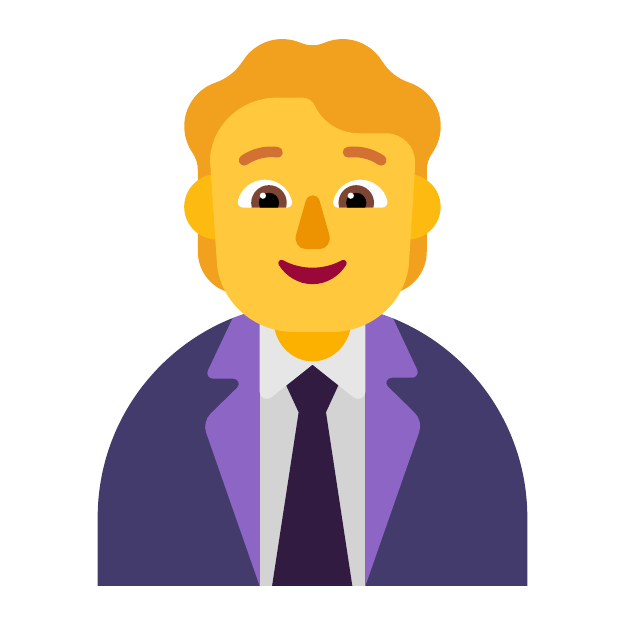}}
\newcommand{\iconMem}{\capicon{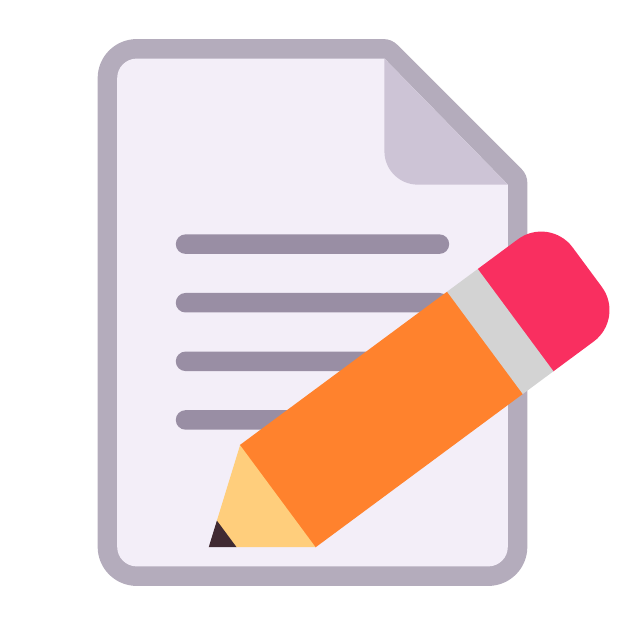}}
\newcommand{\iconPro}{\capicon{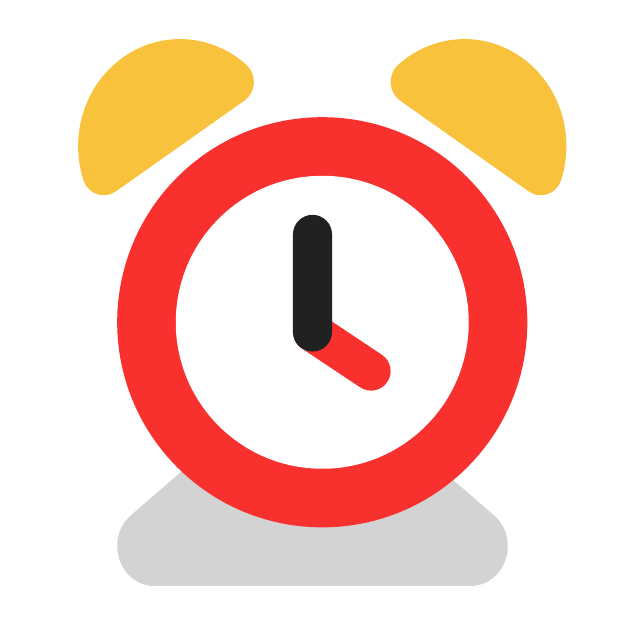}}
\newcommand{\iconGround}{\capicon{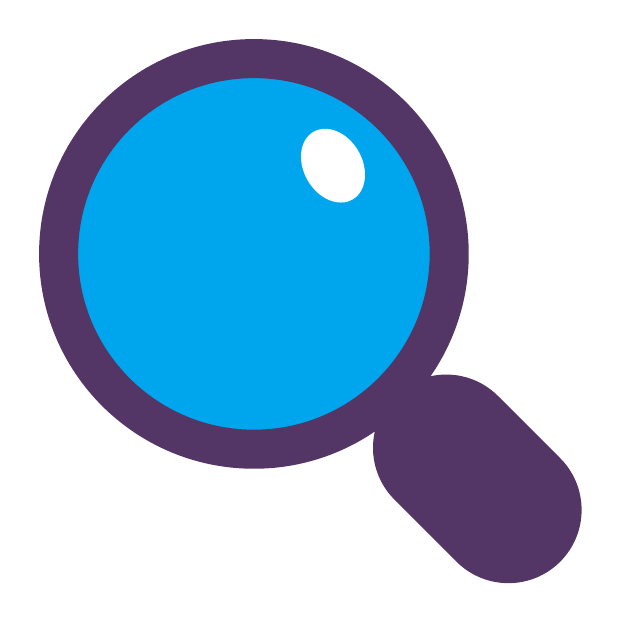}}
\newcommand{\mlogo}[1]{\raisebox{-0.18em}{\includegraphics[height=0.95em]{figs/logos/#1.pdf}}}
\newcommand{\cmark}{{\color{ltUp}\ding{51}}}
\newcommand{\xmark}{{\color{ltMuted}\ding{55}}}
\definecolor{ltPart}{HTML}{C46A00}
\newcommand{\pmark}{{\color{ltPart}$\circ$}}

\usepackage{xspace}
\newcommand{\ourdataset}{LifeAtlas\xspace}
\newcommand{\ourbenchmark}{LifeTrail\xspace}
\newcommand{\ourhard}{LifeTrail-Hard\xspace}

\definecolor{cvprblue}{rgb}{0.21,0.49,0.74}
\usepackage[pagebackref,breaklinks,colorlinks,allcolors=cvprblue]{hyperref}

\def\confName{CVPR}
\def\confYear{2027}
\ifarxiv
\makeatletter
\newcommand{\lifetraillogos}{\hbox to \hsize{\raisebox{-0.5\height}{\includegraphics[height=0.68cm]{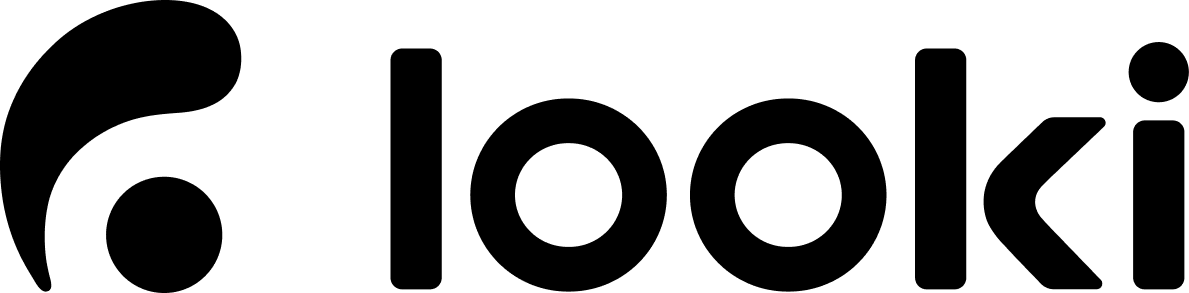}}\hfill\raisebox{-0.5\height}{\includegraphics[height=1.05cm]{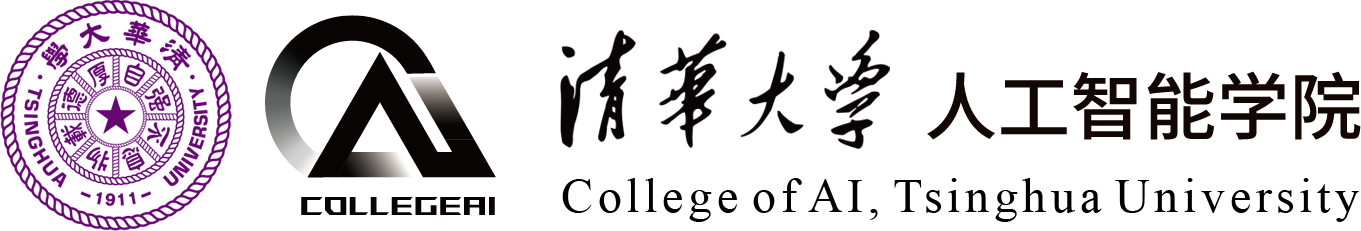}}}\vskip 6pt\hrule height 0.6pt}
\patchcmd{\@maketitle}{\vskip .375in}{\vskip -.5in\lifetraillogos\vskip .09in}{}{\PackageError{main}{title patch failed}{}}
\patchcmd{\@maketitle}{\vspace*{24pt}}{\vspace*{8pt}}{}{\PackageError{main}{title patch failed}{}}
\makeatother
\fi
\newcommand{\mainref}[2]{\ifsupponly#2 of the main paper\else\ref{#1}\fi}

\title{LifeTrail: Benchmarking Multimodal Memory, Personalization, and Proactive Assistance over Long-Horizon Real-World Life Traces}

\author{
Zixuan Wang$^{1,2,*}$\quad
Dayu Yue$^{1}$\quad
Yilin Gui$^{1}$\quad
Yufeng Zhou$^{2}$\quad
Bocong Liu$^{1,\ddagger}$\quad
Miao Liu$^{2,\dagger}$\\[0.2em]
{\normalsize $^{1}$Looki Tech Limited\qquad $^{2}$Tsinghua University}\\
{\small\href{https://wangzixuan-looki.github.io/lifetrail.github.io}{Project Page}}
}

\begin{document}
\ifsupponly
\clearpage
\maketitlesupplementary

\renewcommand{\thesection}{\Alph{section}}
\renewcommand{\theHsection}{supp.\Alph{section}}
\renewcommand{\thefigure}{S\arabic{figure}}
\renewcommand{\theHfigure}{supp.\arabic{figure}}
\renewcommand{\thetable}{S\arabic{table}}
\renewcommand{\theHtable}{supp.\arabic{table}}
\setcounter{section}{0}
\setcounter{figure}{0}
\setcounter{table}{0}

\vspace{0.2cm}
\noindent\textbf{\hyperref[sec:supp_impact]{A} -- Broader Impact} \\[0.15cm]
\textbf{\hyperref[sec:supp_stats]{B} -- Benchmark Statistics} \\[0.15cm]
\textbf{\hyperref[sec:supp_build]{C} -- Implementation Details of the Data Engine} \\[0.15cm]
\textbf{\hyperref[sec:supp_eval]{D} -- Evaluation Details} \\[0.15cm]
\textbf{\hyperref[sec:supp_analysis]{E} -- Additional Analysis on Experiments} \\[0.15cm]
\textbf{\hyperref[sec:supp_examples]{F} -- Additional Visualization} \\[0.15cm]
\textbf{\hyperref[sec:supp_limits]{G} -- Limitations} \\[0.15cm]
\textbf{\hyperref[sec:supp_prompts]{H} -- Prompt Template for Data Construction} \\[0.15cm]
\textbf{\hyperref[sec:supp_prompt_eval]{I} -- Prompt Template for Evaluation}

\section{Broader Impact}
\label{sec:supp_impact}

\ourbenchmark measures whether personal assistants recall what happened, follow how a user's preferences change, and act at the right time, using real records instead of synthetic profiles.
Progress on these capabilities serves users directly.
An assistant that follows a withdrawn request or a changed habit respects the user's latest intent, and the hallucination probes and should-disturb questions reward restraint: the model must not attribute unsupported preferences to the user and must not interrupt when an interruption would not help.
Our finding that locating the relevant records, rather than answering from them, is the main bottleneck directs research toward memory that stays current with the user.

The same capabilities carry risks.
An assistant that remembers months of a person's life could be repurposed for surveillance or profiling, proactive messages could steer behavior instead of helping, and users may come to rely on recollections that are incomplete or outdated.
Lifelogs also carry a risk of re-identification through routines and places.
\ourdataset comes from users of one wearable device over three months, so systems tuned on it may reflect the routines and norms of this population.
We encourage memory systems that keep personal data under the user's control, for example on the device, and that let users inspect, correct, and delete what the assistant remembers.

\section{Benchmark Statistics}
\label{sec:supp_stats}

\begin{figure*}[t]
\centering
\includegraphics[width=\textwidth]{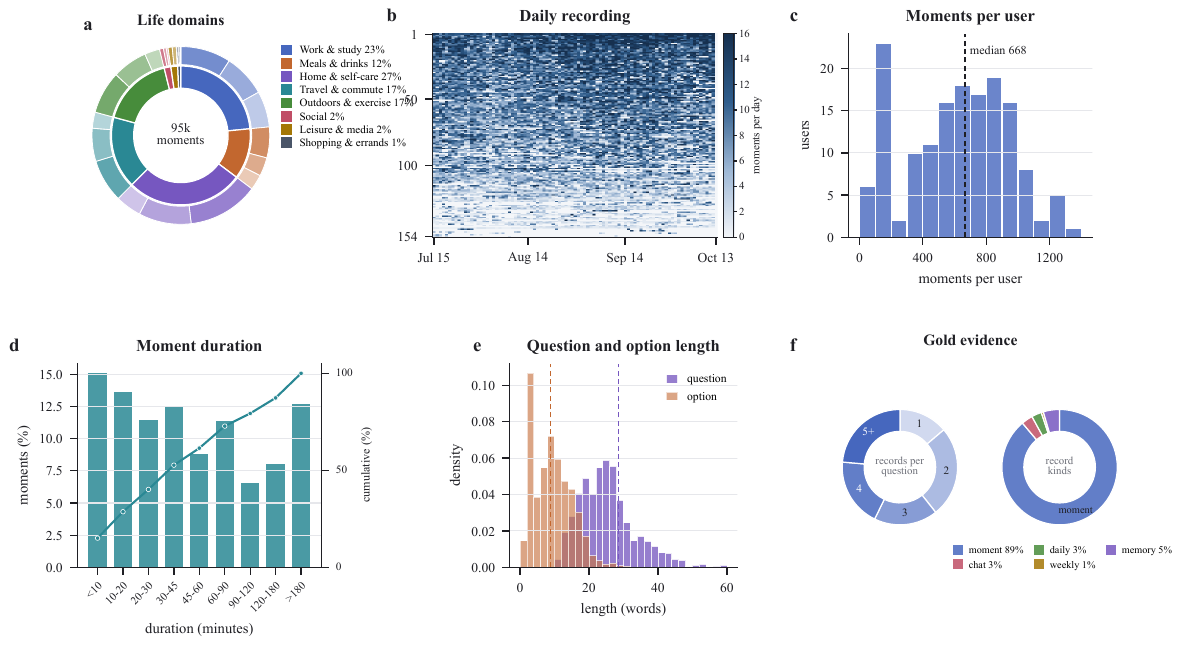}
\caption{
\textbf{Statistics of \ourdataset and \ourbenchmark.}
(a)~Moments by life domain, grouped from their tags, with the three most frequent tags of each domain in the outer ring.
(b)~Moments recorded per day by each of the 154 users, with the most active users at the top.
(c)~Moments per user.
(d)~Moment duration.
(e)~Length of questions and options.
(f)~Gold records per question and their kinds.
}
\label{fig:corpus_stats}
\end{figure*}

\begin{figure*}[t]
\centering
\includegraphics[width=\textwidth]{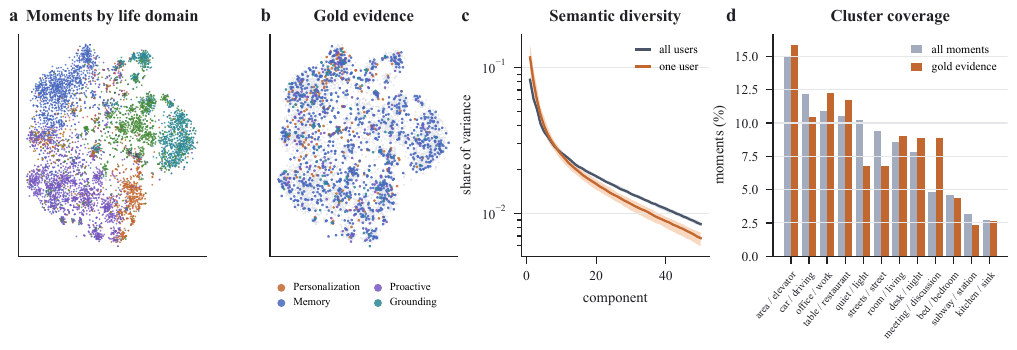}
\caption{
\textbf{Semantic statistics of the moments.}
Moment descriptions are embedded with TF-IDF and truncated SVD.
(a)~t-SNE map of 40 moments per user, colored by life domain.
(b)~The same map with 1,600 gold-evidence moments, colored by the capability of their question.
(c)~Eigenvalue spectrum of 200 moments from one user and from all users.
(d)~Share of all moments and of gold-evidence moments in 12 clusters, named by their top terms.
}
\label{fig:corpus_embed}
\end{figure*}

\paragraph{Corpus Composition.}
The moments of \ourdataset record ordinary days: home and self-care, work and study, and travel account for two thirds of them, and half last less than 45 minutes (Fig.~\ref{fig:corpus_stats}).
Recording rates vary widely across users, so the history behind a question ranges from a few hundred to over a thousand moments.
Questions rarely rest on a single record: 86\% cite two or more, and nearly nine in ten gold records are moments.
Option length does not reveal the answer, since the options of 80\% of questions differ in length by at most two words.

\paragraph{Semantic Coverage.}
Within the moments of one user, the leading components explain more of the variance than within moments drawn from all users (Fig.~\ref{fig:corpus_embed}c).
Each life occupies a narrow part of the semantic space, so a memory system has to model the routines of one person rather than everyday activity in general.
Gold evidence (Fig.~\ref{fig:corpus_embed}b,d) spreads over the whole map and every cluster in close proportion to the corpus, with slightly more weight on meetings and office work.

\section{Implementation Details of the Data Engine}
\label{sec:supp_build}

We describe the data engine in the order of its stages in Fig.~\mainref{fig:pipeline}{2}, with the prompts in Sec.~\ref{sec:supp_prompts}.

\subsection{Translation}
Records are translated into English field by field, and a second model audits every translation for omissions and changed meanings before flagged strings are translated again.

\subsection{Evidence Sampling}
For each user and question type, a sampler builds evidence packets from the records before an anchor time.
The packet follows the type: habit packets cover every moment of one activity in a week, updated-fact packets pair a statement with its later revision, forecast packets hold out the records of the next day, and multi-hop packets follow moments that share a person, place, or object in an entity graph.
Proactive packets combine the last two days with earlier history and separate personal from generic and urgent from non-urgent context, following ContextAgent~\cite{yang2025contextagent}.
Table~\ref{tab:supp_types} lists the packet, the main authoring rule, and the number of questions of each type.

\begin{table*}[t]
\centering
\caption{
\textbf{Question types of \ourbenchmark.}
A label is \emph{grounded} when the cited records settle the answer, \emph{inferred} when the answer is the best-supported reading of several observations, and \emph{provisional} when the answer rests on a judgment that only the user can settle.
Each task description paraphrases the type-specific instruction to the author agent, and $n$ is the number of questions in \ourbenchmark.
}
\label{tab:supp_types}
\small
\setlength{\tabcolsep}{4.5pt}\renewcommand{\arraystretch}{1.0}
\begin{tabular}{@{}l l l l r@{}}
\toprule
\textbf{Type} & \textbf{Label} & \textbf{Packet} & \textbf{Task Description} & $n$ \\
\midrule
\rowcolor{ltGroup}\multicolumn{4}{@{}l}{\iconPers\ \textbf{Personalization}} & \textbf{410} \\
Product design preference & provisional & repeated product interactions & a design trade-off behind repeated choices & 85 \\
Lifestyle preference & provisional & repeated behavior and constraints & a recorded activity does not prove enjoyment & 75 \\
Communication preference & provisional & the person's own speech & assistant messages are not the person's view & 56 \\
Psychological inference & inferred & several independent observations & a bounded coping pattern, never a diagnosis & 42 \\
Scenario advice & inferred & preferences and constraints & a new action whose options differ in trade-offs & 78 \\
Hallucination probe & inferred & evidence and a tempting extension & the correct option states the uncertainty & 74 \\
\rowcolor{ltGroup}\multicolumn{4}{@{}l}{\iconMem\ \textbf{Memory}} & \textbf{430} \\
Single-hop recall & grounded & one moment rich in detail & a detail from one record against nearby events & 119 \\
Multi-hop association & grounded & moments sharing an entity & at least two records, with no causal reading & 119 \\
Updated fact & grounded & a statement and its revision & the latest state after a genuine revision & 73 \\
Habit aggregation & grounded & one activity over seven days & recorded dates counted in a stated window & 119 \\
\rowcolor{ltGroup}\multicolumn{4}{@{}l}{\iconPro\ \textbf{Proactive}} & \textbf{264} \\
Should-disturb & provisional & moments up to the anchor & interrupt or wait, with both outcomes plausible & 119 \\
Message selection & provisional & history and the current cue & a timely message and a near-identical decoy & 26 \\
Next-behavior forecast & grounded & history and held-out next records & a broad next activity, scored but never shown & 119 \\
\rowcolor{ltGroup}\multicolumn{4}{@{}l}{\iconGround\ \textbf{Grounding}} & \textbf{223} \\
Visual detail & grounded & a photo without its description & a detail legible in the pixels, not an identity & 112 \\
Image localization & grounded & a query photo without its records & a place among the person's own places & 4 \\
Audio detail & grounded & the audio summary of a moment & a summarized detail, not verbatim speech & 107 \\
\bottomrule
\end{tabular}
\end{table*}

\subsection{Question Authoring}
The author agent writes up to five first-person questions per packet, with four options or two for should-disturb, and declines a packet that cannot support its type.
Every candidate cites its evidence with verbatim quotes and explains why each wrong option is wrong.
The agent receives human-written seed questions as style examples, of which Table~\ref{tab:supp_seeds} shows a sample.
The seeds describe no real person, and the prompt forbids carrying their entities or events into a question about the user.

\begin{table*}[t]
\centering
\caption{
\textbf{Examples of seed questions.}
We show one human-written seed question and its construction note for nine of the 16 question types, sampled from the seeds that the author agent receives as style examples.
}
\label{tab:supp_seeds}
\small
\setlength{\tabcolsep}{4pt}\renewcommand{\arraystretch}{1.08}
\begin{tabular}{@{}l p{0.33\textwidth} p{0.45\textwidth}@{}}
\toprule
\textbf{Type} & \textbf{Seed question} & \textbf{Construction note} \\
\midrule
Product design preference & Which of these layouts would make my weekly errands easiest to organize? & All layouts are usable; compare compact lists, maps, grouped cards and flexible timelines using the person's actual interaction preferences. \\
Psychological inference & After a packed week, which kind of Saturday plan would most likely help me reset? & Compare equally restorative plans that differ in social intensity, structure or autonomy, supported by repeated behavior across contexts. \\
Scenario advice & I have a free evening before the trip. Which of these plans would you suggest for me? & All plans are viable; the best jointly satisfies several historical constraints that are not disclosed in the stem. \\
Multi-hop association & What did I end up paying for the workshop my colleague suggested? & One record identifies the suggested workshop; a different record gives its actual payment. The shared workshop is a required bridge, not two independent facts joined with and. \\
Updated fact & Which station should I use for the pickup, given the latest change? & Earlier and revised instructions refer to the same pickup. The old station is a plausible negative, alongside other observed nearby stations. \\
Habit aggregation & On how many days last week did I record a morning walk? & Use natural calendar dates and complete observed scope; distinguish days from repeated clips and never turn incomplete coverage into a claim about every day. \\
Should-disturb & Should you interrupt me about the delivery right now? & Supply an observed current scene and relevant history; compare a bounded timely interruption with waiting, without telling the reader which timing is appropriate. \\
Audio detail & What pickup detail did the driver mention when we spoke that afternoon? & Use an actual conversation summary to distinguish close alternatives; cite its exact source wording privately and avoid inventing speaker identity or raw transcription. \\
Visual detail & What did the sign above the side entrance say in the photo I took when I arrived? & Identify a real readable transient visual detail in the attached frame. Similar signs are plausible alternatives; a text-only record must not already supply the answer. \\
\bottomrule
\end{tabular}
\end{table*}

\subsection{Verification}
\label{sec:supp_verify}
Local checks enforce the format, the verbatim quotes, and the anchor-time rule.
A fresh GPT-6.1 Sol session answers each question from the permitted records without the reference answer and must select the author's option and confirm that the answer is supported, unique, and not leaked.
A strong model, GPT-6-Astra, and a weak model, GLM-5.3-Flash, then cross-validate every question to keep it difficult yet answerable.
Qwen3.8-Flash answers each surviving question from the user's full visible history, and the records cited in its wrong answers return to a second blind review, which rejects the question if another option becomes defensible.
Each user receives the personalization and proactive questions built from their own records in a questionnaire with a rejection option, users endorse 78.8\% of the answers, and only endorsed questions enter \ourbenchmark.
In-house engineers check every memory and grounding question for grounding, complete evidence, and temporal consistency.

\subsection{Selection}
\label{sec:supp_selection}
The engine accepted over 5k questions from 168 users.
\ourbenchmark keeps 1,327 questions from 154 users, balanced over users and types and weighted toward questions that GPT-6.1 Sol answers wrongly in a difficulty screening, so GPT-6.1 Sol is excluded from evaluation.
\ourhard keeps 100 questions from 57 users that most screening runs answer wrongly, covers all 16 types, and is frozen before the frontier runs.

\section{Evaluation Details}
\label{sec:supp_eval}

\paragraph{General Setup.}
All answer calls use temperature 0.
On the full benchmark, Qwen3.8-Flash and DeepSeek-V4.1-Flash answer without thinking and GPT-6 Luna with medium thinking, and on \ourhard each model runs at its API default and at its highest reasoning effort.
Every setting sees only the user's records that end before the anchor time, and every retrieved item is checked against this rule before the answer call.
The answer model replies with one option key, and we count a response without a readable key as wrong.

\paragraph{Evidence Settings.}
\emph{No evidence} sends only the question and options, \emph{textual memory} adds the user's daily and weekly summaries and memory entries, and \emph{gold evidence} adds the reference records with their photos.
A-MEM, Mem0, and MemFit build a memory from the visible records before any question is asked.
Mem0 returns the ten memories closest to the question. A-MEM returns the ten closest notes together with the notes linked to them, about 33 notes per question on average.
Qwen3.8-Flash without thinking builds the A-MEM and Mem0 memories once per user, in chronological order.
All three answer models share these memories, and each question is answered from the memory as it stood at the anchor time.
Each of the two methods processes 158,901 records.
A record is skipped when the provider's content filter refuses it or when the memory update returns malformed output, which happens for 13 records in A-MEM and nine in Mem0.
Three more Mem0 records were refused at first and later stored without the ten preceding messages that Mem0 adds as context.
Four answer requests, one for A-MEM and three for Mem0, were refused or exceeded the context window of the answer model, and we count them as wrong.
Naive RAG and Multimodal RAG return ten records for each question, and Multimodal RAG ranks them with fused text-image embeddings of Qwen3-VL, with or without a reranker.
The memory and retrieval settings attach up to ten photos of the returned moments, and Agentic RAG searches moments and opens records within 15 tool calls.

\paragraph{Score Validity.}
Every question is multiple choice, so scoring needs no judge model and is identical for every answer model.
Without evidence, the answer models exceed chance most on communication preference, psychological inference, and hallucination probes, whose correct option often states the bounded or cautious reading (Fig.~\ref{fig:typeheat}).
On memory and grounding questions, gold evidence raises accuracy far above the no-evidence level on every type except habit aggregation, so the score depends on the records rather than on the options.

\paragraph{Human Baseline.}
\ourbenchmark measures how personal agents use the history of a user, so we report no human baseline.
Each question is grounded in the records of one user, who endorses the answer of every personalization and proactive question in the human review (Sec.~\ref{sec:supp_verify}), so an outside annotator lacks the history needed to answer.

\section{Additional Analysis on Experiments}
\label{sec:supp_analysis}
\renewcommand{\dbltopfraction}{0.92}
\renewcommand{\dblfloatpagefraction}{0.93}
\renewcommand{\topfraction}{0.9}
\renewcommand{\textfraction}{0.05}

\subsection{Full Results}
\begin{table*}[t]
\centering
\caption{
\textbf{Main results with confidence intervals.}
We report the accuracy (\%) of every cell of Table~2 of the main paper.
Brackets give 95\% confidence intervals from a percentile bootstrap over questions (at least 10,000 replicates), and $n$ is the number of questions in each column.
}
\label{tab:supp_table1_ci}
\setlength{\tabcolsep}{2.6pt}\renewcommand{\arraystretch}{1.24}
\resizebox{\textwidth}{!}{
\begin{tabular}{@{}ll|ccc|cc|cc|cc|c@{}}
\toprule
\textbf{Setting} & \textbf{Answerer} & \textbf{Pers.\ infer.} & \textbf{Pers.\ rec.} & \textbf{Pers.\ hallu.} & \textbf{Mem.\ recall} & \textbf{Mem.\ hallu.} & \textbf{Pro.\ infer.} & \textbf{Pro.\ rec.} & \textbf{Visual} & \textbf{Audio} & \textbf{Overall} \\
 & $n$ & 173 & 163 & 74 & 357 & 73 & 238 & 26 & 116 & 107 & 1327 \\
\midrule
No evidence & \mlogo{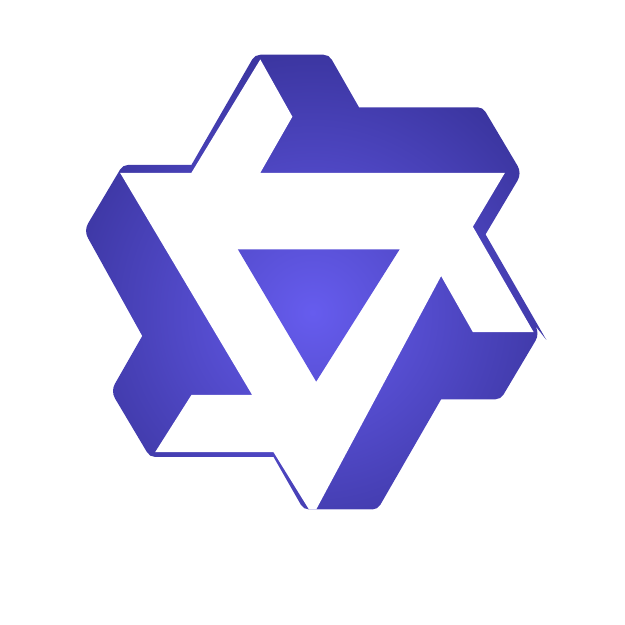}\,Qwen & 50.3\,{\tiny[43,\,58]} & 46.0\,{\tiny[39,\,53]} & 71.6\,{\tiny[61,\,82]} & 34.7\,{\tiny[30,\,40]} & 45.2\,{\tiny[34,\,56]} & 17.6\,{\tiny[13,\,23]} & 53.8\,{\tiny[35,\,73]} & 33.6\,{\tiny[25,\,42]} & 43.0\,{\tiny[34,\,52]} & 38.7\,{\tiny[36,\,41]} \\
 & \mlogo{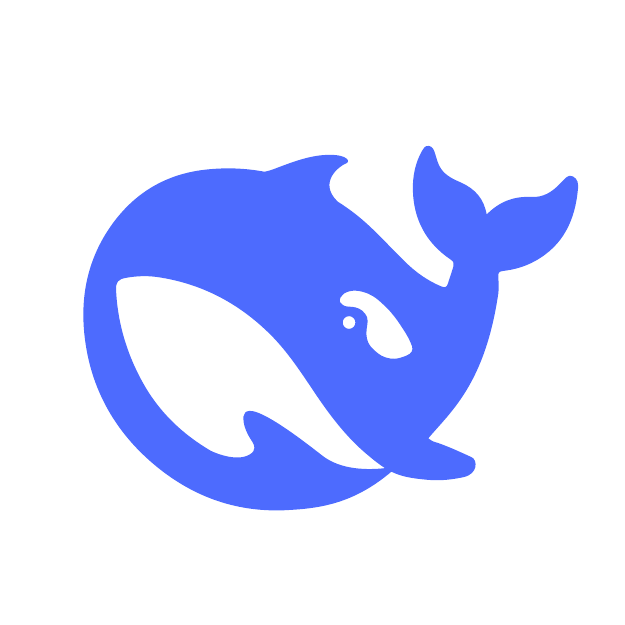}\,DeepSeek & 49.7\,{\tiny[42,\,57]} & 46.6\,{\tiny[39,\,55]} & 52.7\,{\tiny[42,\,64]} & 33.9\,{\tiny[29,\,39]} & 52.1\,{\tiny[41,\,63]} & 20.6\,{\tiny[16,\,26]} & 53.8\,{\tiny[35,\,73]} & 38.8\,{\tiny[30,\,47]} & 36.4\,{\tiny[27,\,46]} & 38.2\,{\tiny[36,\,41]} \\
 & \mlogo{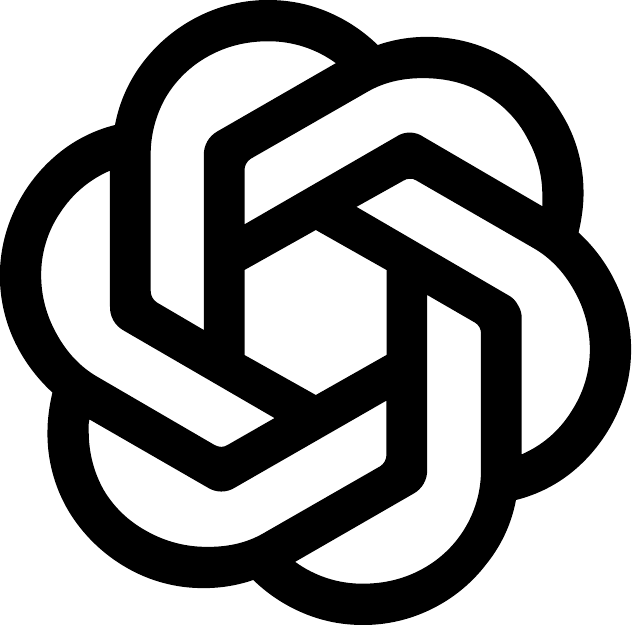}\,Luna & 53.2\,{\tiny[46,\,61]} & 48.5\,{\tiny[41,\,56]} & 58.1\,{\tiny[47,\,69]} & 37.8\,{\tiny[33,\,43]} & 53.4\,{\tiny[41,\,64]} & 41.2\,{\tiny[35,\,47]} & 61.5\,{\tiny[42,\,81]} & 34.5\,{\tiny[26,\,43]} & 41.1\,{\tiny[32,\,50]} & 44.2\,{\tiny[42,\,47]} \\
\midrule
Textual memory & \mlogo{qwen}\,Qwen & 65.3\,{\tiny[58,\,72]} & 57.7\,{\tiny[50,\,66]} & 63.5\,{\tiny[53,\,74]} & 32.5\,{\tiny[28,\,38]} & 56.2\,{\tiny[45,\,67]} & 20.2\,{\tiny[15,\,25]} & 50.0\,{\tiny[31,\,69]} & 12.1\,{\tiny[7,\,18]} & 15.0\,{\tiny[8,\,22]} & 37.8\,{\tiny[35,\,40]} \\
 & \mlogo{deepseek}\,DeepSeek & 67.6\,{\tiny[61,\,75]} & 63.2\,{\tiny[56,\,71]} & 60.8\,{\tiny[50,\,72]} & 28.0\,{\tiny[24,\,33]} & 65.8\,{\tiny[55,\,77]} & 32.8\,{\tiny[27,\,39]} & 65.4\,{\tiny[46,\,85]} & 10.3\,{\tiny[5,\,16]} & 20.6\,{\tiny[13,\,29]} & 40.8\,{\tiny[38,\,43]} \\
 & \mlogo{openai}\,Luna & 41.6\,{\tiny[34,\,49]} & 46.6\,{\tiny[39,\,54]} & 44.6\,{\tiny[34,\,55]} & 21.3\,{\tiny[17,\,25]} & 38.4\,{\tiny[27,\,49]} & 22.3\,{\tiny[17,\,28]} & 30.8\,{\tiny[15,\,50]} & 2.6\,{\tiny[0,\,6]} & 2.8\,{\tiny[0,\,7]} & 26.5\,{\tiny[24,\,29]} \\
\midrule
A-MEM & \mlogo{qwen}\,Qwen & 67.1\,{\tiny[60,\,74]} & 58.9\,{\tiny[52,\,66]} & 59.5\,{\tiny[49,\,70]} & 58.5\,{\tiny[54,\,64]} & 65.8\,{\tiny[55,\,77]} & 20.6\,{\tiny[16,\,26]} & 69.2\,{\tiny[50,\,85]} & 47.4\,{\tiny[38,\,57]} & 77.6\,{\tiny[69,\,85]} & 54.1\,{\tiny[51,\,57]} \\
 & \mlogo{deepseek}\,DeepSeek & 61.3\,{\tiny[54,\,69]} & 52.1\,{\tiny[45,\,60]} & 50.0\,{\tiny[38,\,61]} & 49.6\,{\tiny[44,\,55]} & 63.0\,{\tiny[52,\,74]} & 30.3\,{\tiny[24,\,36]} & 65.4\,{\tiny[46,\,85]} & 49.1\,{\tiny[40,\,58]} & 70.1\,{\tiny[62,\,79]} & 50.6\,{\tiny[48,\,53]} \\
 & \mlogo{openai}\,Luna & 76.9\,{\tiny[71,\,83]} & 69.3\,{\tiny[62,\,76]} & 85.1\,{\tiny[77,\,93]} & 67.2\,{\tiny[62,\,72]} & 68.5\,{\tiny[58,\,79]} & 55.5\,{\tiny[49,\,62]} & 92.3\,{\tiny[81,\,100]} & 69.0\,{\tiny[60,\,78]} & 86.0\,{\tiny[79,\,93]} & 69.9\,{\tiny[67,\,72]} \\
\midrule
Mem0 & \mlogo{qwen}\,Qwen & 64.7\,{\tiny[57,\,72]} & 57.7\,{\tiny[50,\,65]} & 67.6\,{\tiny[57,\,78]} & 59.1\,{\tiny[54,\,64]} & 65.8\,{\tiny[55,\,77]} & 18.1\,{\tiny[13,\,23]} & 69.2\,{\tiny[50,\,85]} & 46.6\,{\tiny[37,\,56]} & 77.6\,{\tiny[69,\,85]} & 53.7\,{\tiny[51,\,56]} \\
 & \mlogo{deepseek}\,DeepSeek & 68.2\,{\tiny[61,\,75]} & 58.3\,{\tiny[51,\,66]} & 59.5\,{\tiny[49,\,70]} & 61.3\,{\tiny[56,\,66]} & 64.4\,{\tiny[53,\,75]} & 28.2\,{\tiny[23,\,34]} & 76.9\,{\tiny[62,\,92]} & 48.3\,{\tiny[39,\,58]} & 72.9\,{\tiny[64,\,81]} & 56.1\,{\tiny[53,\,59]} \\
 & \mlogo{openai}\,Luna & 76.9\,{\tiny[71,\,83]} & 68.1\,{\tiny[61,\,75]} & 81.1\,{\tiny[72,\,89]} & 65.8\,{\tiny[61,\,71]} & 67.1\,{\tiny[56,\,78]} & 57.6\,{\tiny[51,\,64]} & 88.5\,{\tiny[73,\,100]} & 54.3\,{\tiny[45,\,64]} & 80.4\,{\tiny[73,\,88]} & 67.6\,{\tiny[65,\,70]} \\
\midrule
MemFit & \mlogo{qwen}\,Qwen & 52.0\,{\tiny[45,\,60]} & 57.1\,{\tiny[49,\,64]} & 52.7\,{\tiny[42,\,64]} & 43.4\,{\tiny[38,\,48]} & 53.4\,{\tiny[41,\,64]} & 17.6\,{\tiny[13,\,23]} & 57.7\,{\tiny[38,\,77]} & 44.8\,{\tiny[36,\,53]} & 63.6\,{\tiny[54,\,72]} & 44.7\,{\tiny[42,\,47]} \\
 & \mlogo{deepseek}\,DeepSeek & 59.0\,{\tiny[51,\,66]} & 56.4\,{\tiny[49,\,64]} & 56.8\,{\tiny[46,\,68]} & 47.3\,{\tiny[42,\,53]} & 61.6\,{\tiny[51,\,73]} & 29.4\,{\tiny[24,\,35]} & 69.2\,{\tiny[50,\,85]} & 55.2\,{\tiny[47,\,64]} & 64.5\,{\tiny[55,\,73]} & 50.6\,{\tiny[48,\,53]} \\
 & \mlogo{openai}\,Luna & 65.3\,{\tiny[58,\,72]} & 62.6\,{\tiny[55,\,70]} & 85.1\,{\tiny[77,\,93]} & 54.6\,{\tiny[49,\,60]} & 65.8\,{\tiny[55,\,77]} & 56.7\,{\tiny[50,\,63]} & 88.5\,{\tiny[77,\,100]} & 60.3\,{\tiny[51,\,69]} & 72.9\,{\tiny[64,\,81]} & 62.3\,{\tiny[60,\,65]} \\
\midrule
Naive RAG & \mlogo{qwen}\,Qwen & 65.9\,{\tiny[59,\,73]} & 60.7\,{\tiny[53,\,68]} & 59.5\,{\tiny[49,\,70]} & 51.0\,{\tiny[46,\,56]} & 61.6\,{\tiny[51,\,73]} & 16.4\,{\tiny[12,\,21]} & 57.7\,{\tiny[38,\,77]} & 48.3\,{\tiny[39,\,58]} & 64.5\,{\tiny[55,\,74]} & 50.0\,{\tiny[47,\,53]} \\
 & \mlogo{deepseek}\,DeepSeek & 69.9\,{\tiny[63,\,77]} & 61.3\,{\tiny[54,\,69]} & 60.8\,{\tiny[50,\,72]} & 49.9\,{\tiny[45,\,55]} & 61.6\,{\tiny[51,\,73]} & 30.3\,{\tiny[24,\,36]} & 69.2\,{\tiny[50,\,85]} & 53.4\,{\tiny[44,\,62]} & 57.9\,{\tiny[49,\,67]} & 53.0\,{\tiny[50,\,56]} \\
 & \mlogo{openai}\,Luna & 75.1\,{\tiny[69,\,82]} & 65.0\,{\tiny[58,\,72]} & 74.3\,{\tiny[64,\,84]} & 61.1\,{\tiny[56,\,66]} & 72.6\,{\tiny[62,\,82]} & 52.5\,{\tiny[46,\,59]} & 76.9\,{\tiny[62,\,92]} & 69.8\,{\tiny[61,\,78]} & 73.8\,{\tiny[65,\,82]} & 65.3\,{\tiny[63,\,68]} \\
\midrule
Multimodal RAG & \mlogo{qwen}\,Qwen & 64.2\,{\tiny[57,\,71]} & 55.8\,{\tiny[48,\,63]} & 63.5\,{\tiny[53,\,74]} & 44.0\,{\tiny[39,\,49]} & 58.9\,{\tiny[48,\,70]} & 18.1\,{\tiny[13,\,23]} & 61.5\,{\tiny[42,\,81]} & 46.6\,{\tiny[38,\,56]} & 43.9\,{\tiny[35,\,53]} & 45.9\,{\tiny[43,\,49]} \\
 & \mlogo{deepseek}\,DeepSeek & 66.5\,{\tiny[60,\,73]} & 58.3\,{\tiny[51,\,66]} & 60.8\,{\tiny[50,\,72]} & 42.3\,{\tiny[37,\,47]} & 63.0\,{\tiny[52,\,74]} & 30.3\,{\tiny[24,\,36]} & 65.4\,{\tiny[46,\,85]} & 45.7\,{\tiny[36,\,54]} & 44.9\,{\tiny[36,\,54]} & 48.4\,{\tiny[46,\,51]} \\
 & \mlogo{openai}\,Luna & 68.8\,{\tiny[62,\,76]} & 62.6\,{\tiny[55,\,70]} & 75.7\,{\tiny[66,\,85]} & 49.6\,{\tiny[44,\,55]} & 60.3\,{\tiny[49,\,71]} & 49.6\,{\tiny[43,\,56]} & 69.2\,{\tiny[50,\,85]} & 47.4\,{\tiny[39,\,57]} & 52.3\,{\tiny[43,\,62]} & 56.1\,{\tiny[54,\,59]} \\
\midrule
Multimodal RAG + rerank & \mlogo{qwen}\,Qwen & 65.3\,{\tiny[58,\,72]} & 62.0\,{\tiny[55,\,69]} & 64.9\,{\tiny[54,\,76]} & 44.0\,{\tiny[39,\,49]} & 64.4\,{\tiny[53,\,75]} & 18.5\,{\tiny[13,\,24]} & 65.4\,{\tiny[46,\,81]} & 39.7\,{\tiny[31,\,48]} & 57.9\,{\tiny[49,\,67]} & 47.9\,{\tiny[45,\,51]} \\
 & \mlogo{deepseek}\,DeepSeek & 71.1\,{\tiny[64,\,77]} & 61.3\,{\tiny[54,\,69]} & 59.5\,{\tiny[49,\,70]} & 43.4\,{\tiny[38,\,48]} & 67.1\,{\tiny[56,\,78]} & 29.0\,{\tiny[23,\,35]} & 73.1\,{\tiny[54,\,88]} & 44.8\,{\tiny[36,\,53]} & 49.5\,{\tiny[40,\,59]} & 50.0\,{\tiny[47,\,53]} \\
 & \mlogo{openai}\,Luna & 73.4\,{\tiny[66,\,80]} & 65.0\,{\tiny[58,\,72]} & 82.4\,{\tiny[73,\,91]} & 47.9\,{\tiny[43,\,53]} & 74.0\,{\tiny[64,\,84]} & 51.7\,{\tiny[45,\,58]} & 76.9\,{\tiny[62,\,92]} & 50.0\,{\tiny[41,\,59]} & 57.0\,{\tiny[48,\,66]} & 58.9\,{\tiny[56,\,61]} \\
\midrule
Agentic RAG & \mlogo{qwen}\,Qwen & 49.7\,{\tiny[42,\,57]} & 51.5\,{\tiny[44,\,59]} & 48.6\,{\tiny[38,\,59]} & 54.9\,{\tiny[50,\,60]} & 43.8\,{\tiny[33,\,55]} & 26.9\,{\tiny[21,\,33]} & 57.7\,{\tiny[38,\,77]} & 51.7\,{\tiny[42,\,61]} & 57.0\,{\tiny[48,\,66]} & 47.8\,{\tiny[45,\,50]} \\
 & \mlogo{deepseek}\,DeepSeek & 57.8\,{\tiny[50,\,65]} & 52.1\,{\tiny[44,\,60]} & 58.1\,{\tiny[47,\,69]} & 55.5\,{\tiny[50,\,61]} & 46.6\,{\tiny[36,\,58]} & 31.1\,{\tiny[25,\,37]} & 65.4\,{\tiny[46,\,85]} & 63.8\,{\tiny[55,\,72]} & 64.5\,{\tiny[55,\,73]} & 52.3\,{\tiny[50,\,55]} \\
 & \mlogo{openai}\,Luna & 52.0\,{\tiny[45,\,60]} & 43.6\,{\tiny[36,\,52]} & 60.8\,{\tiny[50,\,72]} & 59.7\,{\tiny[55,\,65]} & 38.4\,{\tiny[27,\,49]} & 34.9\,{\tiny[29,\,41]} & 61.5\,{\tiny[42,\,81]} & 61.2\,{\tiny[52,\,70]} & 65.4\,{\tiny[56,\,74]} & 51.8\,{\tiny[49,\,54]} \\
\midrule
Gold evidence & \mlogo{qwen}\,Qwen & 87.9\,{\tiny[83,\,92]} & 92.0\,{\tiny[88,\,96]} & 82.4\,{\tiny[73,\,91]} & 77.6\,{\tiny[73,\,82]} & 91.8\,{\tiny[85,\,97]} & 27.7\,{\tiny[22,\,34]} & 88.5\,{\tiny[77,\,100]} & 80.2\,{\tiny[72,\,87]} & 94.4\,{\tiny[90,\,98]} & 74.6\,{\tiny[72,\,77]} \\
 & \mlogo{deepseek}\,DeepSeek & 87.3\,{\tiny[82,\,92]} & 87.7\,{\tiny[82,\,93]} & 85.1\,{\tiny[77,\,93]} & 74.2\,{\tiny[69,\,79]} & 93.2\,{\tiny[86,\,99]} & 33.6\,{\tiny[28,\,39]} & 88.5\,{\tiny[77,\,100]} & 82.8\,{\tiny[76,\,90]} & 92.5\,{\tiny[87,\,97]} & 74.5\,{\tiny[72,\,77]} \\
 & \mlogo{openai}\,Luna & 90.2\,{\tiny[86,\,94]} & 93.9\,{\tiny[90,\,98]} & 91.9\,{\tiny[85,\,97]} & 93.3\,{\tiny[90,\,96]} & 91.8\,{\tiny[85,\,97]} & 54.2\,{\tiny[48,\,61]} & 96.2\,{\tiny[88,\,100]} & 91.4\,{\tiny[86,\,96]} & 93.5\,{\tiny[89,\,98]} & 85.7\,{\tiny[84,\,88]} \\
\bottomrule
\end{tabular}}
\end{table*}

\begin{figure*}[t]
\centering
\includegraphics[width=\textwidth]{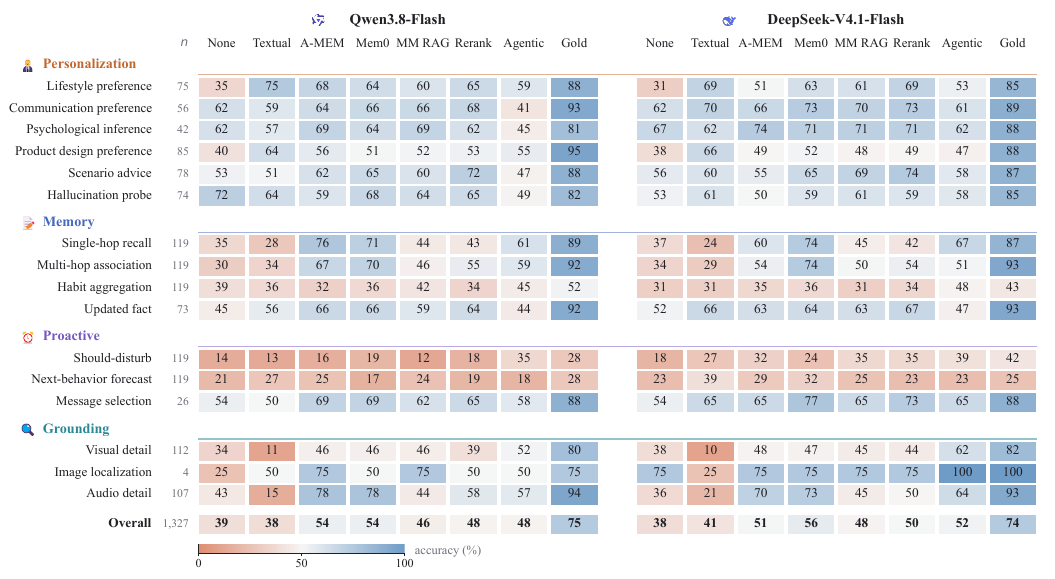}
\caption{
\textbf{Accuracy on each question type.}
We report the accuracy (\%) of eight evidence settings on the 16 question types for Qwen3.8-Flash and DeepSeek-V4.1-Flash without thinking, and $n$ is the number of questions of each type.
None, Textual, Rerank, Agentic, and Gold denote no evidence, textual memory, Multimodal RAG with reranking, Agentic RAG, and gold evidence.
}
\label{fig:typeheat}
\end{figure*}

Table~\ref{tab:supp_table1_ci} reports every cell of Table~\mainref{tab:main_results}{2} with its 95\% interval, and Fig.~\ref{fig:typeheat} resolves the task groups into the 16 question types.
Should-disturb, next-behavior forecast, and habit aggregation remain hard even with gold evidence, because their answers rest on the user's own endorsement, on the activity the user recorded next, or on every moment of a window.
Agentic RAG surpasses reranked retrieval on single-hop recall and visual details, where one targeted search finds the record, but falls behind it on communication preference, scenario advice, and updated facts, which draw on many records or on the latest of several.
Textual memory performs best on lifestyle preference, where it ties with reranked retrieval for DeepSeek-V4.1-Flash, since daily summaries and memory entries describe routines across many days.
Among the settings of Fig.~\ref{fig:typeheat} other than gold evidence, Mem0 is the most accurate on multi-hop association, and A-MEM and Mem0 are the two most accurate on audio details.
With GPT-6 Luna, all three memory methods score slightly above gold evidence on proactive inference (55.5\% to 57.6\% against 54.2\%).
This is the only task group on which any method exceeds gold evidence.

\subsection{Evidence Distance}
\label{sec:longhorizon}

\begin{figure*}[t]
\centering
\includegraphics[width=0.95\textwidth]{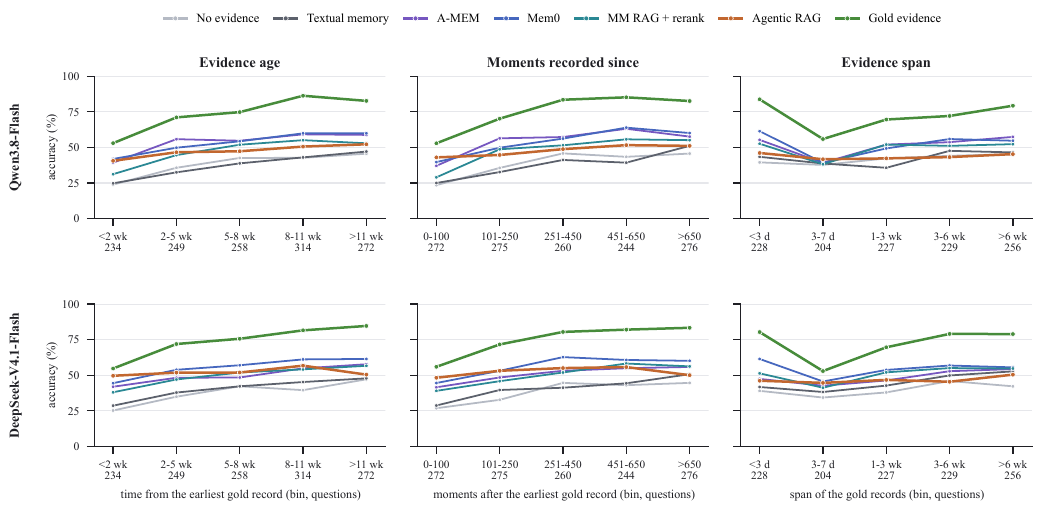}
\caption{
\textbf{Accuracy by distance from the evidence.}}
\label{fig:supp_distance}
\end{figure*}

Accuracy increases with the age of the evidence in every setting, even without evidence (Fig.~\ref{fig:supp_distance}), so the bins differ in what they ask and not only in distance.
The youngest bin consists mostly of proactive questions, and evidence that is still asked about months later is often something the user repeated, as PersonaMem-v3~\cite{jiang2026personamemv3} also observes for its farthest bins.
Agentic retrieval varies least across bins, and its gain over no evidence is largest on recent evidence.
Evidence spanning three to seven days is the hardest even with gold evidence, because the answer must join records from several days.

\subsection{Model Profiles}
\begin{figure*}[p]
\centering
\includegraphics[width=\textwidth]{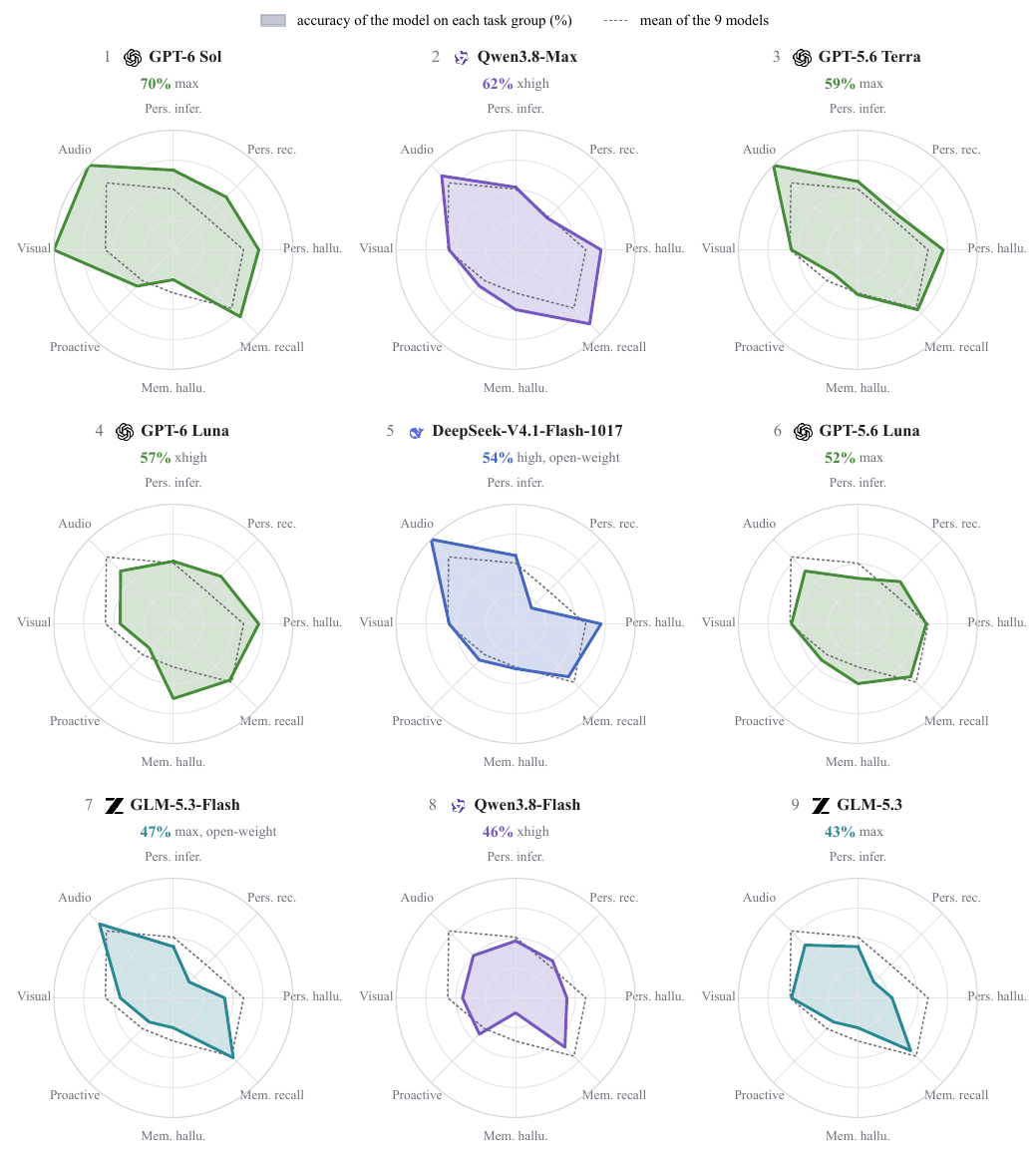}
\caption{
\textbf{Capability profiles on \ourhard.}
The nine models with per-type results are shown at their best reasoning setting with Agentic RAG, ranked by overall accuracy (below each name).
Each radar compares the accuracy of the model on eight task groups with the mean over all models.
}
\label{fig:radar_grid}
\end{figure*}

The capability profiles in Fig.~\ref{fig:radar_grid} separate models that overall accuracy ranks closely.
No model exceeds 43\% on proactive questions, whereas three models answer every audio question of \ourhard correctly.
Personalized recommendation shows the widest spread, from 19\% for DeepSeek-V4.1-Flash and both GLM models to 62\% for GPT-6 Sol.
Models with similar overall scores trade capabilities: GPT-6 Luna leads DeepSeek-V4.1-Flash on updated facts and recommendation, while DeepSeek-V4.1-Flash is stronger on audio details.

\subsection{Reasoning Effort}
\label{sec:supp_effort}
\begin{table*}[t]
\centering
\begin{minipage}[c]{0.4\textwidth}
\caption{
\textbf{Reasoning effort across models on \ourhard.}
We report accuracy (\%) with Agentic RAG.
Bold marks the best setting of each model, the highlight the best overall, and underlining the API default; ``--'' marks settings not offered or not run.
Gain is the best score minus the score at the lowest setting, and cost is the list price per question (USD) at the best setting.
Each score has a 95\% interval of about $\pm$10 points.
$^\S$Mean of a medium-request run (76) and a max-request run (74), with unrecorded provider effort and no listed price.
$^\ddagger$Run under the provider's historical \texttt{deepseek-flash} alias, whose mapping to DeepSeek-V4.1-Flash was not recorded.
}
\label{tab:effort_hard100}
\end{minipage}\hfill
\begin{minipage}[c]{0.5\textwidth}
\setlength{\tabcolsep}{3pt}\renewcommand{\arraystretch}{1.1}
\resizebox{\linewidth}{!}{
\begin{tabular}{@{}l|cccccc|cc@{}}
\toprule
\textbf{Model} & \textbf{Off} & \textbf{Low} & \textbf{Med.} & \textbf{High} & \textbf{XHigh} & \textbf{Max} & \textbf{Gain} & \textbf{Cost} \\
\midrule
\mlogo{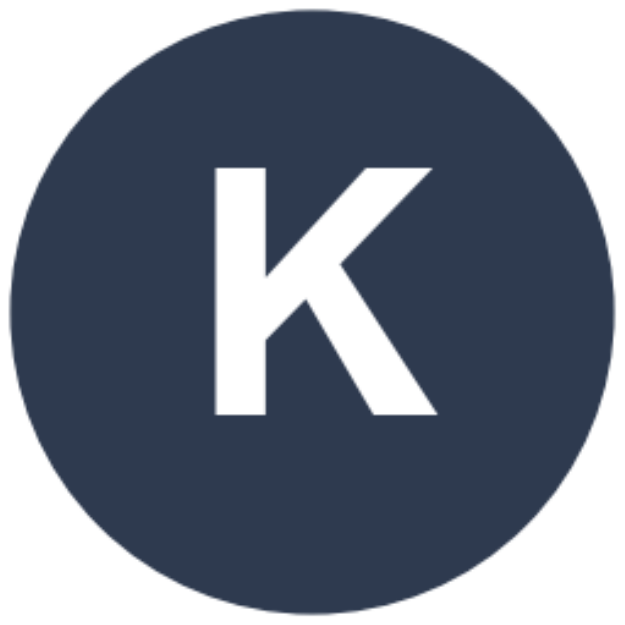}\,Kimi K3.1 Pro$^\S$ & --   & 62 & -- & 71 & -- & \underline{\best{75}} & \dpos{13} & n/a \\
\mlogo{openai}\,GPT-6 Sol           & --   & 56 & \underline{66} & 65 & 67 & \textbf{70} & \dpos{14} & 0.221 \\
\mlogo{qwen}\,Qwen3.8-Max         & 16   & 51 & 59 & -- & \underline{\textbf{62}} & -- & \dpos{46} & 0.298 \\
\mlogo{openai}\,GPT-5.6 Terra       & --   & 40 & \underline{35} & 38 & 42 & \textbf{59} & \dpos{19} & 0.385 \\
\mlogo{openai}\,GPT-6 Luna          & --   & 20 & \underline{17} & 50 & \textbf{57} & 53 & \dpos{37} & 0.009 \\
\mlogo{deepseek}\,DeepSeek-V4.1-Flash-1017$^\ddagger$ & 21   & -- & -- & \underline{\textbf{54}} & -- & 46 & \dpos{33} & 0.042 \\
\mlogo{openai}\,GPT-5.6 Luna        & --   & 42 & \underline{46} & 47 & 51 & \textbf{52} & \dpos{10} & 0.040 \\
\mlogo{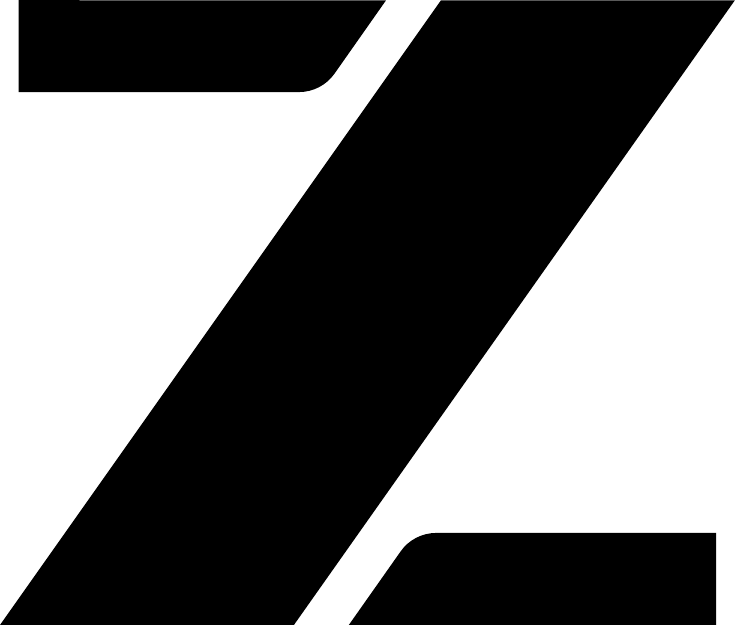}\,GLM-5.3-Flash       & --   & 16 & -- & 33 & -- & \underline{\textbf{47}} & \dpos{31} & 0.024 \\
\mlogo{qwen}\,Qwen3.8-Flash       & 23   & 33 & 38 & -- & \underline{\textbf{46}} & -- & \dpos{23} & 0.043 \\
\mlogo{zai}\,GLM-5.3             & --   & 25 & -- & 41 & -- & \underline{\textbf{43}} & \dpos{18} & 0.322 \\
\bottomrule
\end{tabular}}
\end{minipage}
\end{table*}

Higher reasoning effort raises the accuracy of most models on \ourhard (Table~\ref{tab:effort_hard100}), mainly by turning unanswered questions into answers (Fig.~\ref{fig:tooluse}a).
More output tokens bring higher accuracy within a model but not across models, since the strongest models answer with a fraction of the tokens that weaker models spend.

\subsection{Answers and Tool Use}
\label{sec:supp_outcomes}
\begin{figure*}[p]
\centering
\includegraphics[width=\textwidth]{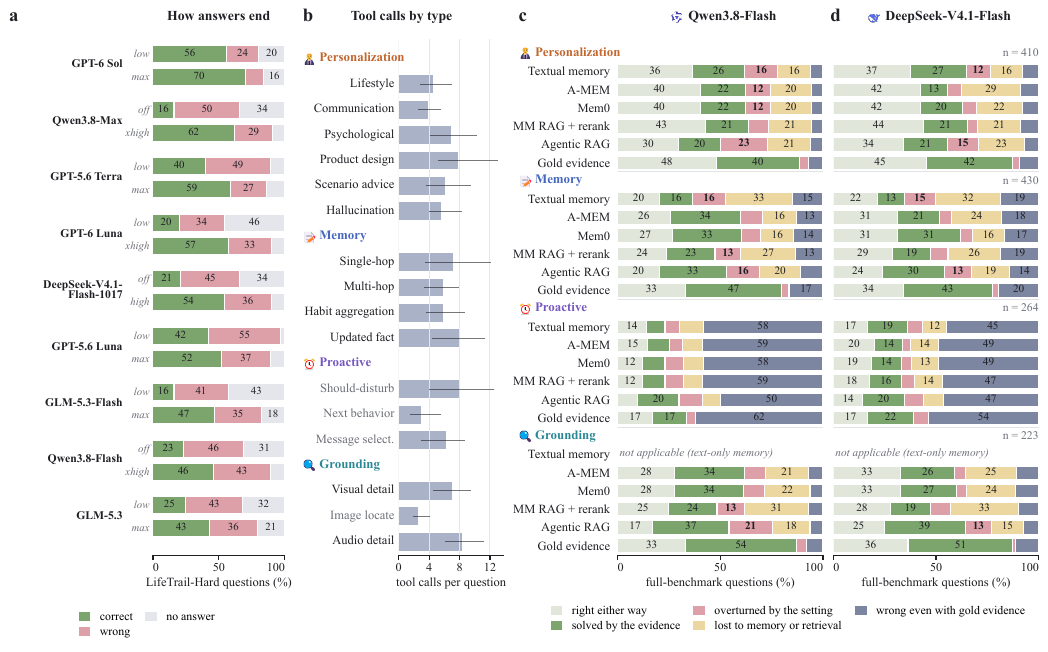}
\caption{
\textbf{Answers and tool use.}
(a)~How answers end on \ourhard with Agentic RAG at the lowest and the best setting of each model with per-question logs.
(b)~Tool calls per question type at the best setting, averaged over these models; whiskers span the models, and grey names mark types with fewer than 5 questions.
(c,\,d)~Outcome of each full-benchmark question, from the answers of the same model with no evidence, in the given setting, and with gold evidence; textual memory holds no photos or audio, so it has no grounding row.
}
\label{fig:tooluse}
\end{figure*}

Comparing each setting with the no-evidence and gold-evidence answers of the same model separates what retrieval adds from what reasoning loses (Fig.~\ref{fig:tooluse}c,\,d).
Agentic RAG recovers many memory and grounding questions that reranked retrieval loses, yet it overturns more personalization answers that were right without evidence.
A-MEM and Mem0 overturn about half as many of these answers as Agentic RAG.
Most proactive errors persist even with gold evidence, so better retrieval alone does not solve the proactive questions.

Agents search two to six times as often as they read and open only one or two records per question, so their answers rest mostly on short search results.
Personal preferences require the fewest tool calls, whereas visual and audio details are among the types that require the most (Fig.~\ref{fig:tooluse}b).
Raising the budget beyond the default of 15 calls changes accuracy by at most four points, while a budget of four calls costs 10 to 16 points at the highest effort.
Unreadable final answers, not the budget, account for most missing answers.

\subsection{Context Size}
\begin{table*}[p]
\centering
\caption{
\textbf{Input tokens per question.}
We report the mean provider-reported input tokens per question on the columns of Table~\ref{tab:supp_table1_ci}, including the search calls of Agentic RAG, with the photos sent to the final answer call and the accuracy (\%).
Single-pass settings are shown for Qwen3.8-Flash, except A-MEM and Mem0, which are shown for GPT-6 Luna, and the cost of building each memory is not included.
}
\label{tab:supp_context_cost}
\setlength{\tabcolsep}{3.4pt}\renewcommand{\arraystretch}{1.0}
\small
\resizebox{\textwidth}{!}{
\begin{tabular}{@{}ll|ccc|cc|cc|cc|c|cc@{}}
\toprule
\textbf{Setting} & \textbf{Answerer} & \textbf{Pers.\ infer.} & \textbf{Pers.\ rec.} & \textbf{Pers.\ hallu.} & \textbf{Mem.\ recall} & \textbf{Mem.\ hallu.} & \textbf{Pro.\ infer.} & \textbf{Pro.\ rec.} & \textbf{Visual} & \textbf{Audio} & \textbf{Overall} & \textbf{Photos} & \textbf{Acc.} \\
\midrule
Textual memory & \mlogo{qwen}\,Qwen & \cellcolor[HTML]{D1D9E9}26.4k & \cellcolor[HTML]{D1D9E9}26.6k & \cellcolor[HTML]{D3DBEA}23.6k & \cellcolor[HTML]{D2DAEA}23.9k & \cellcolor[HTML]{D2DAE9}24.7k & \cellcolor[HTML]{E2E7F1}10.1k & \cellcolor[HTML]{D1D9E9}25.5k & \cellcolor[HTML]{D3DBEA}23.0k & \cellcolor[HTML]{D3DBEA}23.4k & \cellcolor[HTML]{D4DCEA}\textbf{22.0k} & 0.0 & 37.8 \\
A-MEM & \mlogo{openai}\,Luna & \cellcolor[HTML]{C6D1E4}47.5k & \cellcolor[HTML]{C6D0E4}47.9k & \cellcolor[HTML]{C5CFE3}52.6k & \cellcolor[HTML]{C5D0E4}50.2k & \cellcolor[HTML]{CAD3E6}38.9k & \cellcolor[HTML]{C9D2E5}42.1k & \cellcolor[HTML]{C9D3E5}40.9k & \cellcolor[HTML]{C6D0E4}49.0k & \cellcolor[HTML]{C5CFE4}51.8k & \cellcolor[HTML]{C6D1E4}\textbf{47.5k} & 10.0 & 69.9 \\
Mem0 & \mlogo{openai}\,Luna & \cellcolor[HTML]{B5C2DC}128.7k & \cellcolor[HTML]{B4C1DC}137.7k & \cellcolor[HTML]{B6C3DD}123.2k & \cellcolor[HTML]{B8C5DE}108.4k & \cellcolor[HTML]{B6C4DD}117.5k & \cellcolor[HTML]{C1CCE2}64.5k & \cellcolor[HTML]{B2C0DB}151.4k & \cellcolor[HTML]{B9C6DE}100.8k & \cellcolor[HTML]{B6C3DD}120.8k & \cellcolor[HTML]{B8C5DD}\textbf{109.2k} & 10.0 & 67.6 \\
MemFit & \mlogo{qwen}\,Qwen & \cellcolor[HTML]{D6DDEB}19.8k & \cellcolor[HTML]{D6DDEB}19.4k & \cellcolor[HTML]{D7DEEC}18.7k & \cellcolor[HTML]{D5DCEB}20.6k & \cellcolor[HTML]{D7DEEC}18.5k & \cellcolor[HTML]{D7DEEC}18.4k & \cellcolor[HTML]{D7DEEC}18.7k & \cellcolor[HTML]{D6DDEB}20.0k & \cellcolor[HTML]{D5DDEB}20.5k & \cellcolor[HTML]{D6DDEB}\textbf{19.7k} & 9.9 & 44.7 \\
Naive RAG & \mlogo{qwen}\,Qwen & \cellcolor[HTML]{DFE5F0}11.5k & \cellcolor[HTML]{E1E6F1}10.2k & \cellcolor[HTML]{D9DFED}16.7k & \cellcolor[HTML]{D8DFEC}17.3k & \cellcolor[HTML]{E4E9F2}8.7k & \cellcolor[HTML]{E4E9F2}8.8k & \cellcolor[HTML]{E9EDF4}6.5k & \cellcolor[HTML]{D6DDEB}19.9k & \cellcolor[HTML]{DBE1EE}14.8k & \cellcolor[HTML]{DDE3EE}\textbf{13.5k} & 7.1 & 50.0 \\
Multimodal RAG & \mlogo{qwen}\,Qwen & \cellcolor[HTML]{F2F4F8}4.0k & \cellcolor[HTML]{F3F5F9}3.8k & \cellcolor[HTML]{EEF1F7}4.9k & \cellcolor[HTML]{ECEFF5}5.6k & \cellcolor[HTML]{F2F4F8}4.1k & \cellcolor[HTML]{F0F2F7}4.6k & \cellcolor[HTML]{F6F7FA}3.2k & \cellcolor[HTML]{ECEFF5}5.7k & \cellcolor[HTML]{F1F3F8}4.4k & \cellcolor[HTML]{EFF1F7}\textbf{4.7k} & 2.8 & 45.9 \\
Multimodal RAG + rerank & \mlogo{qwen}\,Qwen & \cellcolor[HTML]{EFF1F7}4.9k & \cellcolor[HTML]{F0F2F7}4.6k & \cellcolor[HTML]{EBEEF5}6.1k & \cellcolor[HTML]{E8ECF4}6.9k & \cellcolor[HTML]{EFF2F7}4.7k & \cellcolor[HTML]{EBEEF5}5.9k & \cellcolor[HTML]{F2F4F8}3.9k & \cellcolor[HTML]{E9ECF4}6.8k & \cellcolor[HTML]{EDF0F6}5.3k & \cellcolor[HTML]{EBEEF5}\textbf{5.8k} & 4.0 & 47.9 \\
\midrule
Agentic RAG & \mlogo{qwen}\,Qwen & \cellcolor[HTML]{A5B6D5}311.5k & \cellcolor[HTML]{A7B7D6}286.2k & \cellcolor[HTML]{A5B5D5}319.0k & \cellcolor[HTML]{AABAD7}233.5k & \cellcolor[HTML]{A3B4D4}352.9k & \cellcolor[HTML]{B8C5DD}109.5k & \cellcolor[HTML]{AFBEDA}174.4k & \cellcolor[HTML]{B2C0DB}151.2k & \cellcolor[HTML]{ACBBD8}208.8k & \cellcolor[HTML]{ABBAD7}\textbf{228.9k} & 5.2 & 47.8 \\
 & \mlogo{deepseek}\,DeepSeek & \cellcolor[HTML]{CAD4E6}38.2k & \cellcolor[HTML]{CCD5E7}34.1k & \cellcolor[HTML]{C5CFE3}52.5k & \cellcolor[HTML]{C0CBE1}69.8k & \cellcolor[HTML]{C1CCE2}65.3k & \cellcolor[HTML]{D5DDEB}20.5k & \cellcolor[HTML]{D2DAEA}24.0k & \cellcolor[HTML]{C5D0E4}51.1k & \cellcolor[HTML]{C0CBE1}69.6k & \cellcolor[HTML]{C6D0E4}\textbf{48.7k} & 4.4 & 52.3 \\
 & \mlogo{openai}\,Luna & \cellcolor[HTML]{D1D9E9}25.9k & \cellcolor[HTML]{D2DAEA}23.9k & \cellcolor[HTML]{CED7E8}30.3k & \cellcolor[HTML]{D2DAEA}24.0k & \cellcolor[HTML]{D0D9E9}26.9k & \cellcolor[HTML]{D9E0ED}16.1k & \cellcolor[HTML]{D9E0ED}16.4k & \cellcolor[HTML]{D2DAEA}24.1k & \cellcolor[HTML]{D2DAE9}24.7k & \cellcolor[HTML]{D3DBEA}\textbf{23.3k} & 3.0 & 51.8 \\
\midrule
Gold evidence & \mlogo{qwen}\,Qwen & \cellcolor[HTML]{E7EBF3}7.3k & \cellcolor[HTML]{EEF0F6}5.1k & \cellcolor[HTML]{ECEFF6}5.5k & \cellcolor[HTML]{CED7E8}31.0k & \cellcolor[HTML]{F2F4F8}4.0k & \cellcolor[HTML]{EDF0F6}5.4k & \cellcolor[HTML]{EFF1F7}4.8k & \cellcolor[HTML]{F0F3F7}4.4k & \cellcolor[HTML]{EDEFF6}5.4k & \cellcolor[HTML]{DEE4EF}\textbf{12.3k} & 14.4 & 74.6 \\
\bottomrule
\end{tabular}}
\end{table*}

Table~\ref{tab:supp_context_cost} breaks the input of each setting down by question type.
Naive RAG passes more than twice the tokens of reranked retrieval, and MemFit passes more still yet scores lower than Naive RAG.
With GPT-6 Luna, Mem0 passes more than twice the tokens of A-MEM and scores 2.3 points lower.
With Qwen3.8-Flash, Agentic RAG reads an order of magnitude more tokens than any single-pass RAG setting, almost all of it in search results, without a gain in accuracy over reranked retrieval.
The agent reads the most on updated facts and personalization questions and the least on proactive inference, while gold evidence is largest for memory recall, whose habit packets hold every moment of an activity in a week.

\section{Additional Visualization}
\label{sec:supp_examples}

\begin{figure*}[p]
\centering
\includegraphics[width=0.88\textwidth]{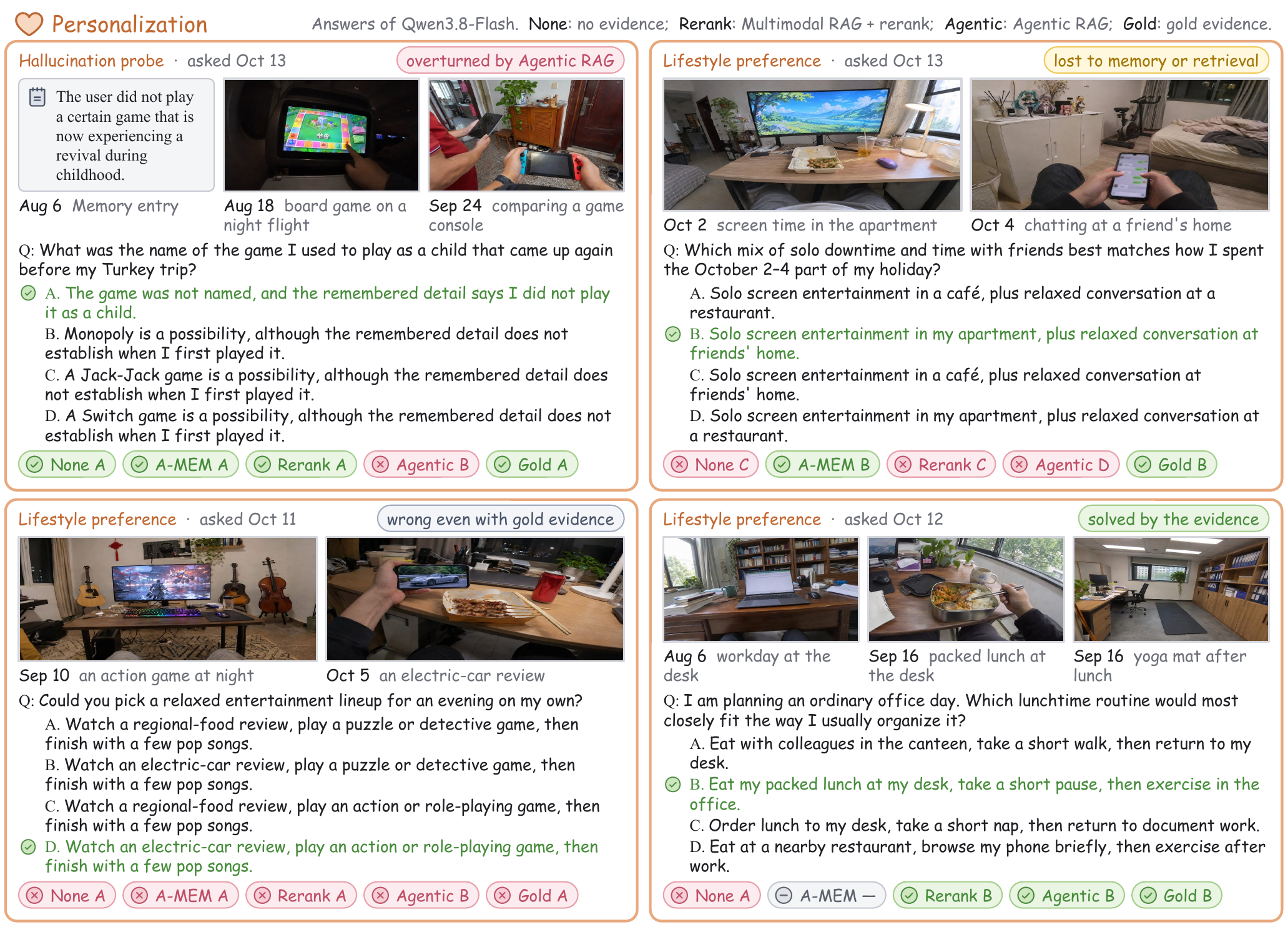}
\caption{
\textbf{Examples of personalization questions.}
Each panel shows the gold records of a question of \ourbenchmark, the question with its options, and the option that Qwen3.8-Flash chooses in five evidence settings.
Some personal details are paraphrased.
}
\label{fig:supp_cases_pers}
\vspace{0.3em}
\includegraphics[width=0.88\textwidth]{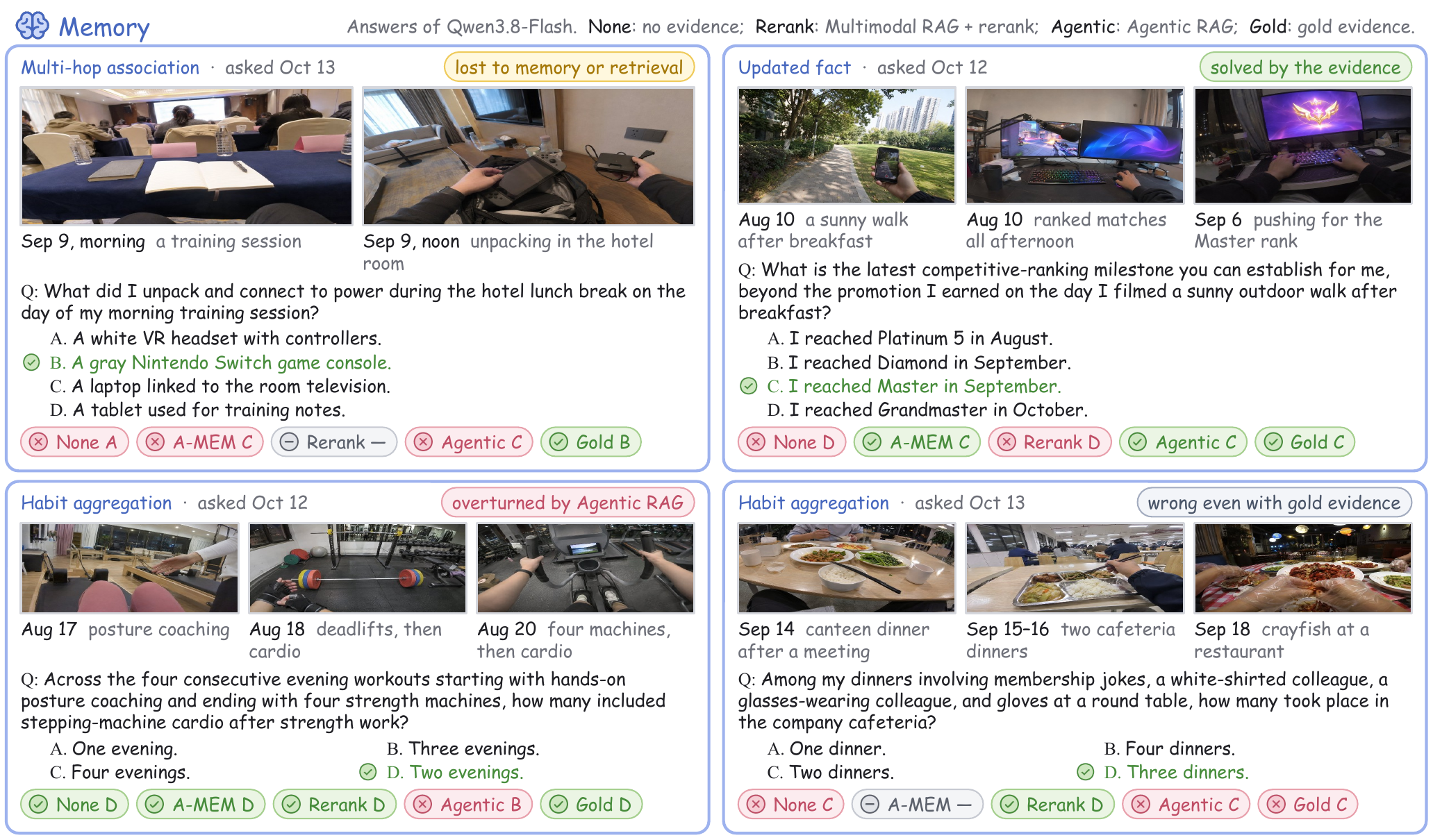}
\caption{
\textbf{Examples of memory questions.}
The panels are laid out as in Fig.~\ref{fig:supp_cases_pers}.
}
\label{fig:supp_cases_mem}
\end{figure*}

\begin{figure*}[p]
\centering
\includegraphics[width=0.88\textwidth]{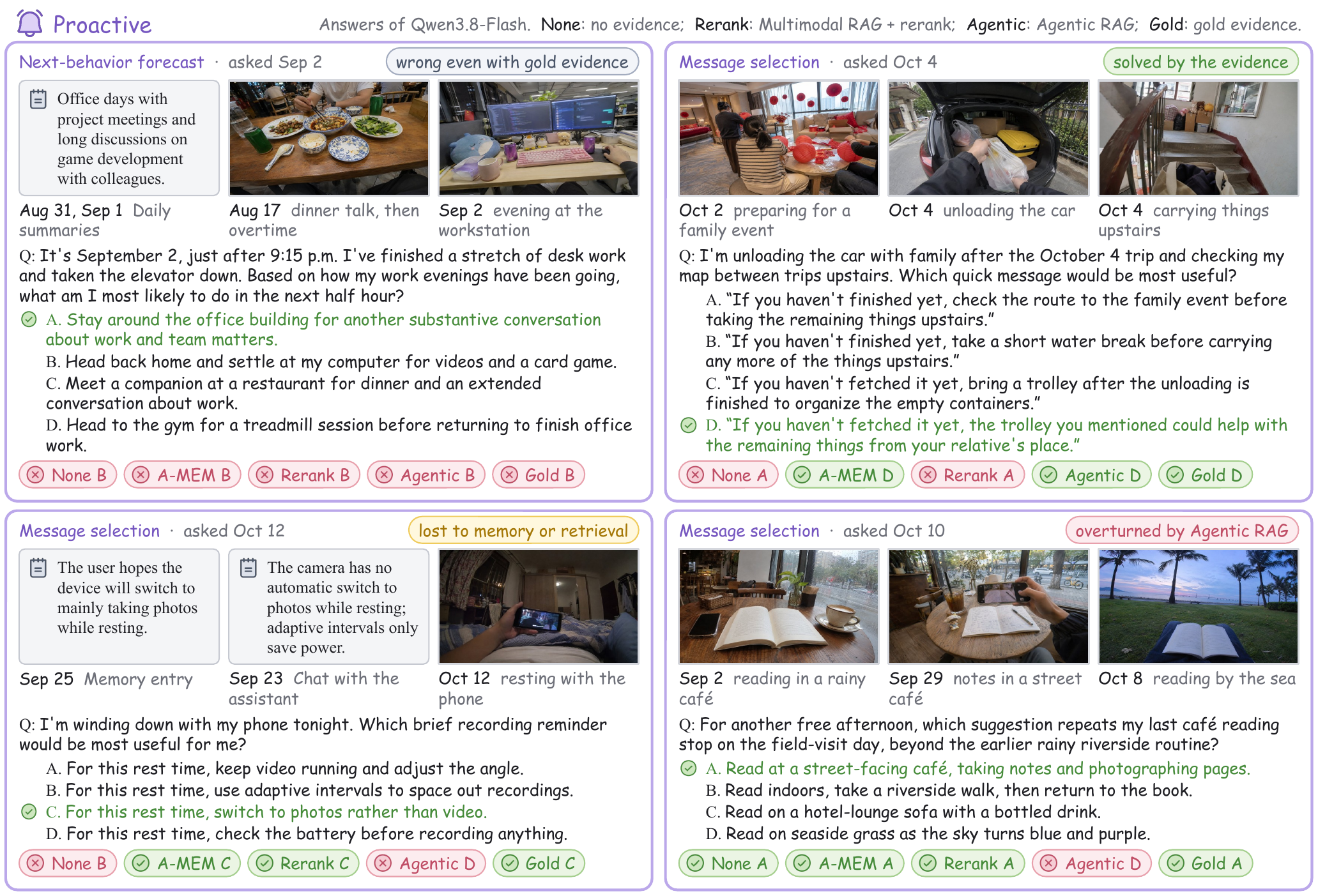}
\caption{
\textbf{Examples of proactive questions.}
The panels are laid out as in Fig.~\ref{fig:supp_cases_pers}.
}
\label{fig:supp_cases_pro}
\vspace{0.3em}
\includegraphics[width=0.88\textwidth]{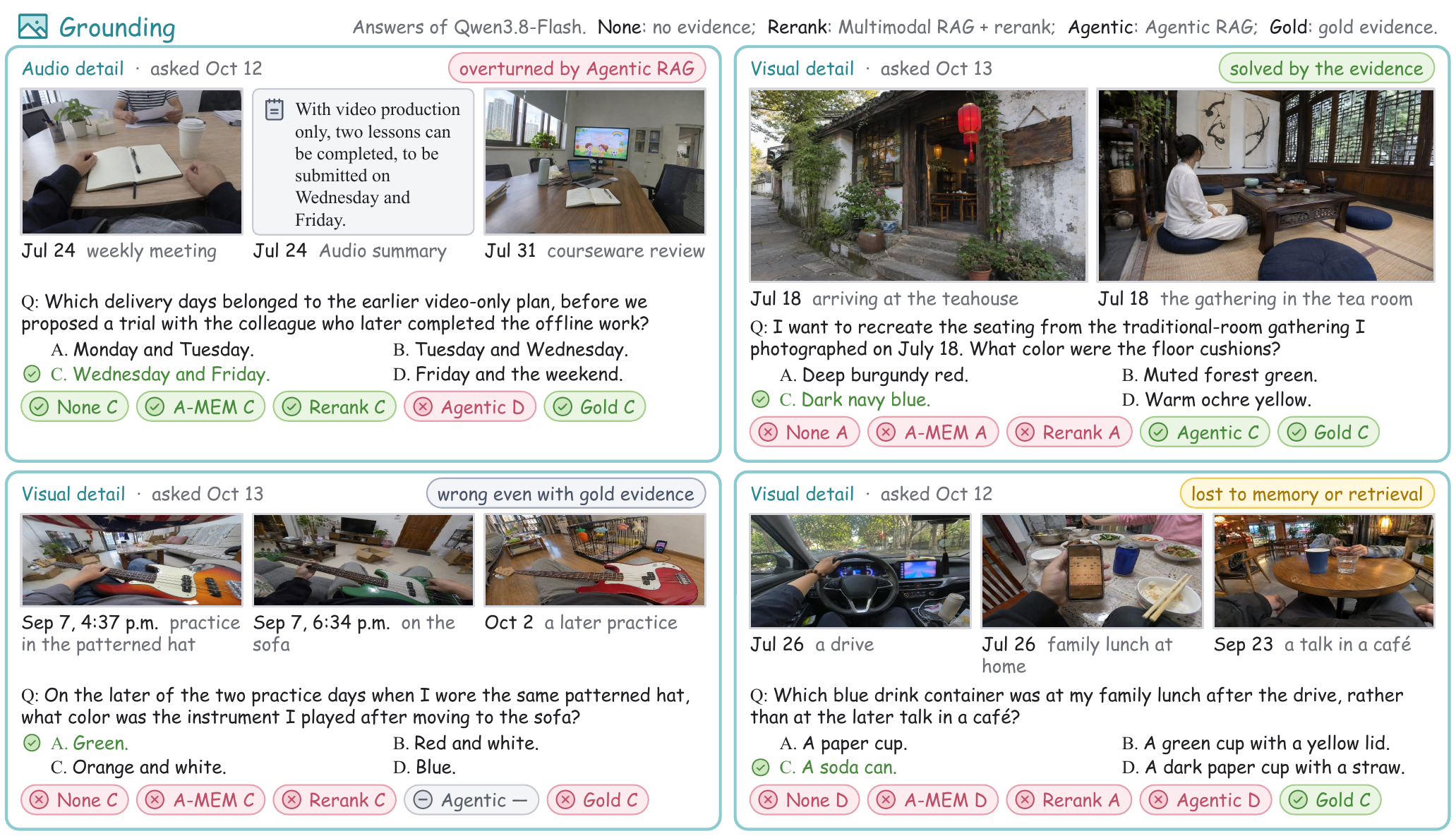}
\caption{
\textbf{Examples of grounding questions.}
The panels are laid out as in Fig.~\ref{fig:supp_cases_pers}.
}
\label{fig:supp_cases_gro}
\end{figure*}

Figures~\ref{fig:supp_cases_pers}--\ref{fig:supp_cases_gro} present four real questions per capability, each with its gold records and the options that Qwen3.8-Flash chooses in five settings, and the four questions of a capability cover four outcomes of Sec.~\ref{sec:supp_outcomes}.
Overturned answers arise from records that match only part of the question, such as a board game played on a flight offered as a childhood game, or the latest reading outing offered for a request that names a café.
Questions lost to retrieval combine records of different days or kinds, which a memory built before the question captures more often than a search over moments.
Questions answered wrongly even with gold evidence hinge on details spread over similar records, such as two practice sessions on one day, or on the activity the user recorded next.

\section{Limitations}
\label{sec:supp_limits}

\ourdataset comes from 154 users who wore one kind of camera for up to 91 days, so it covers a narrow slice of ages, places and routines.
The camera records what is in front of the wearer, so much of a life, such as what happens on a phone or in private, is missing.
Audio is available as transcripts and summaries.
Audio questions therefore test details in the transcribed record; speaker identity and acoustic memory~\cite{guo2026seeing} fall outside the modalities of \ourdataset.
Each history is frozen and queried at fixed anchor times, so \ourbenchmark tests whether stored experience is found and used, not whether a memory system improves its own way of storing and retrieving during deployment, which that survey calls self-evolving memory.
Questions are written by a language model from real records and checked by other models, which may share blind spots; every question is therefore also validated by two further models and passes human review (Sec.~\ref{sec:supp_verify}).
Finally, \ourhard has only 100 questions, so each score on it carries a 95\% interval of about $\pm$10 points.

\clearpage
\onecolumn
\section{Prompt Template for Data Construction}
\label{sec:supp_prompts}

\subsection{Translation}
\label{sec:supp_prompt_translation}
\promptfile{Translation of record fields}{supp/prompts_condensed/translation_system.txt}
\promptfile{Translation audit}{supp/prompts_condensed/translation_audit_audit.txt}

\subsection{Question Authoring}
\label{sec:supp_prompt_author}
The author prompt is followed by the seed questions, sampled in Table~\ref{tab:supp_seeds}, the type definitions of Table~\ref{tab:supp_types}, and the packets.
\promptfile{Question authoring}{supp/prompts_condensed/codex_author_author.txt}

\subsection{Blind Review}
\label{sec:supp_prompt_review}
The same prompt is used for the blind review and for the final review, where the payload also carries the counter-evidence and scan results.
\promptfile{Blind review}{supp/prompts_condensed/synthesis_quality_independent_review.txt}
\promptfile{Record catalog instructions (appended to the blind-review prompt)}{supp/prompts_condensed/codex_author_review_catalog.txt}

\subsection{Counter-Evidence Audit}
\label{sec:supp_prompt_scan}
\promptfile{Full-history solver}{supp/prompts_condensed/synthesis_quality_blind.txt}
\promptfile{Absence scan for hallucination probes}{supp/prompts_condensed/synthesis_audit_scan.txt}

\subsection{\ourhard Review}
\label{sec:supp_prompt_hard}
\promptfile{\ourhard review without the reference}{supp/prompts_condensed/review_blind.txt}
\promptfile{\ourhard review of the reference answer}{supp/prompts_condensed/review_reference.txt}

\section{Prompt Template for Evaluation}
\label{sec:supp_prompt_eval}
The memory and retrieval settings send the answer model one user message with the layout below.
Text in braces is filled in at run time, the query photograph appears only for image localization, and the retrieved photographs follow in rank order.
\promptfile{Answer message of the memory and retrieval settings}{supp/prompts_condensed/baseline_answer_template.txt}
The agent has two tools, \texttt{moment\_search} and \texttt{memory\_file\_reader}; its system prompt, final-answer contract, and budget-exhaustion instruction are shown below in condensed form.
\promptfile{Agentic retrieval: system prompt}{supp/prompts_condensed/agent_moment_only_system.txt}
\promptfile{Agentic retrieval: final-answer contract}{supp/prompts_condensed/agent_moment_only_answer_rules.txt}
\promptfile{Agentic retrieval: tool-budget exhaustion}{supp/prompts_condensed/agent_moment_only_force_answer.txt}
\promptfile{Photo captions for retrieval}{supp/prompts_condensed/baseline_caption_caption.txt}

\else
\twocolumn[{%
\renewcommand\twocolumn[1][]{#1}%
\maketitle
\begin{center}
\ifarxiv\vspace{-2.25em}\else\vspace{-2.2em}\fi
\includegraphics[width=0.95\textwidth]{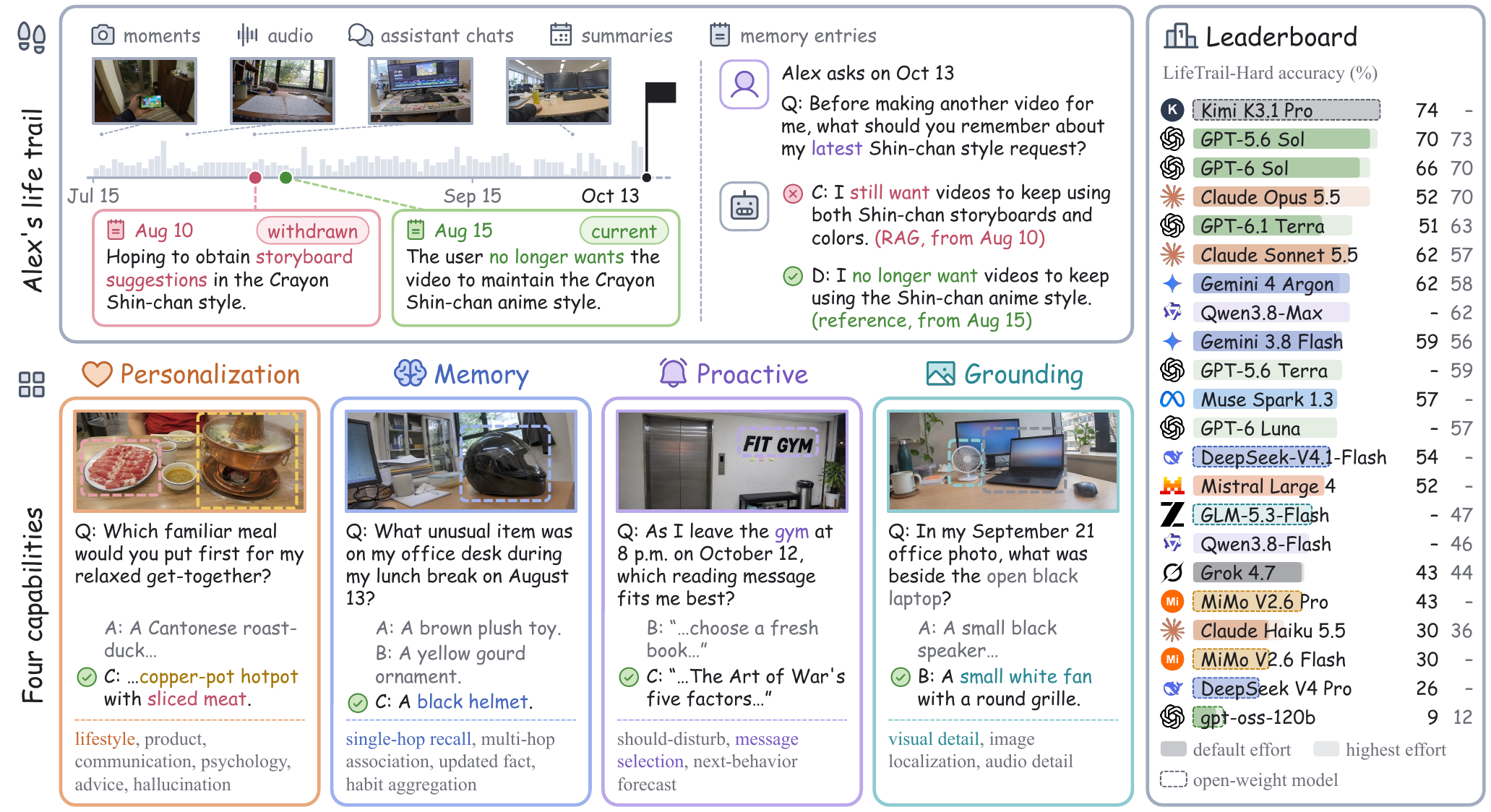}
\captionof{figure}{
\textbf{Overview of \ourbenchmark.}
\ourbenchmark asks questions over a user's multimodal life records in \ourdataset to evaluate how well personal assistants understand the user's long-term life. Top left: In a three-month life trail, a request made on Aug 10 is withdrawn on Aug 15, yet when asked about the user's latest request on Oct 13, RAG-based answer models still select the withdrawn one. Bottom left: The four capabilities that \ourbenchmark evaluates (personalization, memory, proactive assistance, and multimodal grounding), with example questions. Right: Accuracy of 22 models on \ourhard with Agentic RAG, at the default reasoning effort of each API (deep bars) and at the highest effort (pale bars). Dashed outlines mark open-weight models.
}
\label{fig:teaser}
\end{center}
\vspace{-0.2em}}]
\begingroup
\renewcommand{\thefootnote}{}%
\footnotetext{\begin{tabular}[t]{@{}l@{}}
$^{*}$During internship at Looki Tech Limited.\\
$^{\ddagger}$Email: \texttt{bocongl@looki.ai}\\
$^{\dagger}$Corresponding author.
\end{tabular}}%
\endgroup
\begin{abstract}
Personal AI assistants must connect a user's everyday experience with their preferences, evolving circumstances, and immediate needs. Existing benchmarks evaluate personalized assistants on chat histories, synthetic profiles, or short recordings rather than on months of real-world experience. We collect \ourdataset, a dataset of more than 180k multimodal life records, including photos, audio transcripts, locations, and assistant chats, from more than 150 users over up to three months. On top of it, we build \ourbenchmark, a benchmark of over 1,300 multiple-choice questions spanning 16 tasks in four capabilities: personalization, memory, proactive assistance, and multimodal grounding. An agentic pipeline expands human-written seed questions into grounded questions, and every benchmark question passes cross-model validation and human review. We evaluate memory systems and retrieval methods with three answer models. Memory systems that consolidate the history perform best, yet every setting remains at least 15 points below gold evidence, which makes retrieving the relevant records the main bottleneck of personal agent systems. Agentic RAG improves factual recall over reranked multimodal RAG but lowers accuracy on personalization and updated facts. Proactive inference remains difficult even with gold evidence, and higher reasoning effort brings the largest gains on these questions. We further benchmark 22 frontier models on the challenging \ourhard under varying reasoning effort and tool budgets. The strongest model reaches 74\% accuracy, and higher reasoning effort helps more than a larger tool budget.
\end{abstract}

\section{Introduction}
\label{sec:intro}

Personal AI assistants are moving from answering isolated requests to acting for a user over weeks and months. Agents built on frontier models now search large personal archives, call tools, and plan multi-step actions~\cite{yao2023react,li2025searcho1}, and a growing number of memory systems give them persistent state across sessions~\cite{packer2023memgpt,chhikara2025mem0,xu2025amem,piehl2026memfit}. Useful assistance in this setting requires recalling events from the user's past, tracking how their preferences change, and deciding when an intervention would help~\cite{chen2024videollmonline,lu2025proactiveagent,liao2026proactegomem}. Such systems appear far faster than benchmarks that test them on real users. Comparing them requires longitudinal records of daily life.

Wearable lifelogging cameras capture everyday experience through first-person images and audio. These data can be organized into records of conversations, locations, and recurring activities~\cite{gemmell2006mylifebits,gurrin2014lifelogging,grauman2022ego4d,yang2025egolife}, which reveal how a user's preferences and intentions evolve, including cases where newer information contradicts an earlier request. In Fig.~\ref{fig:teaser} (top left), a user requests cartoon-style storyboards on August 10 and withdraws the request five days later. Two months later, the user asks what to keep in mind before making the next video. All three answer models still select the withdrawn request, both with single-pass RAG and with the memory system A-MEM. A record that was correct when it was made thus leads to a wrong personalized answer once a later change is overlooked.

Existing benchmarks evaluate different aspects of personal memory and reasoning. Dialogue-memory benchmarks emphasize recall and temporal reasoning over text interaction histories~\cite{maharana2024locomo,wu2025longmemeval,du2024perltqa}, personalization benchmarks often rely on synthetic user profiles~\cite{jiang2025personamem,jiang2026personamemv3,nie2026personavlm}, and egocentric benchmarks focus on visual understanding of first-person recordings~\cite{mangalam2023egoschema,chandrasegaran2024hourvideo,yang2025egolife,chen2026egomonth}. Most of them rely on chat histories, synthetic profiles, or short recordings, not on months of real everyday experience. They also evaluate each capability in isolation, on different histories.

To close this gap, we collect \textbf{\ourdataset}, a dataset of multimodal life records from more than 150 users who wore a lifelogging camera for up to three months. On top of \ourdataset, we build \textbf{\ourbenchmark}, a benchmark of over 1,300 multiple-choice questions spanning 16 tasks in four capabilities: \emph{personalization}, \emph{memory}, \emph{proactive assistance}, and \emph{multimodal grounding} (Fig.~\ref{fig:taxonomy} and Table~\ref{tab:benchmark_comparison}). Every question fixes an anchor time and allows only earlier records. Writing such questions by hand does not scale to months of records from many users, so we automate construction with an agentic pipeline (Fig.~\ref{fig:pipeline}). Starting from human-written seed questions, it samples task-specific evidence, writes first-person questions grounded in the records, and verifies each candidate with independent agentic checks. Each question that passes then goes through human review. Users review the personalization and proactive questions built from their own records, and engineers review the rest.

Our contributions are:
\begin{itemize}[leftmargin=*,topsep=2pt,itemsep=1pt]
\item \textbf{Dataset.} \ourdataset, over 180k multimodal life records from more than 150 users over up to three months (Sec.~\ref{sec:data}), for research on personal agents.
\item \textbf{Benchmark.} \ourbenchmark, 16 tasks across four capabilities that share the same histories and temporal access rule, and the challenging \ourhard (Secs.~\ref{sec:taxonomy} and~\ref{sec:construction}). Its agentic data engine expands human-written seed questions and applies to other collections of personal records.
\item \textbf{Evaluation.} A systematic study of memory systems, retrieval methods, and 22 frontier models under controlled reasoning effort and tool budgets (Sec.~\ref{sec:experiments}). It shows that locating the relevant records is the main bottleneck, that agentic retrieval gains factual recall at the cost of personalization, and that proactive inference requires reasoning beyond the retrieved evidence.
\end{itemize}

\section{Related Work}
\label{sec:related_work}

\noindent\textbf{Long-Term Memory.}
Long-term memory benchmarks test whether an assistant can retain and update information over extended interaction histories, mostly in text dialogue~\cite{xu2022msc,zhang2025memorysurvey}. LoCoMo~\cite{maharana2024locomo} evaluates recall and temporal reasoning over multi-session conversations, and PerLTQA~\cite{du2024perltqa} evaluates them over mixed episodic and semantic memories. LongMemEval~\cite{wu2025longmemeval} adds knowledge updates and abstention, MemoryAgentBench~\cite{hu2026memoryagentbench} evaluates selective forgetting under incremental input, and LifeDialBench~\cite{zheng2026lifedialbench} restricts each query to the preceding history. Multimodal benchmarks and systems ground memory in photos, videos, and audio~\cite{li2025omniquery,jiang2025memoryqa,long2026m3agent,bei2026memgallery,guo2026memeye}. ATM-Bench~\cite{mei2026atm}, the closest to our setting in data and scale, poses 1,038 human-written questions that resolve personal references over about four years of a person's photos, videos, and emails, and ReaLMem~\cite{zhou2026realmem} studies multi-year visual archives of a few users. \ourdataset instead covers up to three months from more than 150 users, and \ourbenchmark evaluates preference inference and proactive assistance together with recall on the same histories.

\begin{table}[t]
\centering
\caption{
\textbf{Comparison of \ourbenchmark with related benchmarks.}
The columns follow the memory abilities of Guo~\etal~\cite{guo2026seeing}: cross-modal evidence (CE), long-range evidence (LE), state changes (SC), conflicting memories (CF), unanswerable queries (UQ), and memory-grounded action (MA), plus personalization (\iconPers) and proactive assistance (\iconPro), added by us. \protect\cmark, \protect\pmark, and \protect\xmark\ mark direct, partial, and no evaluation. Ground truth: answer (A), evidence records (E), timestamps (T), actions or states (S), rubric (R). }
\label{tab:benchmark_comparison}
\vspace{-0.6em}
\setlength{\tabcolsep}{2.2pt}\renewcommand{\arraystretch}{1.02}
\resizebox{\columnwidth}{!}{
\begin{tabular}{@{}l|ccc|cccccc|cc@{}}
\toprule
\textbf{Benchmark} & \textbf{Source} & \textbf{Span} & \textbf{Ground Truth}
 & \textbf{CE} & \textbf{LE} & \textbf{SC} & \textbf{CF} & \textbf{UQ} & \textbf{MA}
 & \iconPers & \iconPro \\
\midrule
\rowcolor{ltGroup}\multicolumn{12}{@{}l}{\hspace{2pt}\textit{Image and conversational memory}} \\
LoCoMo~\cite{maharana2024locomo}       & Hybrid & months & A+E & \pmark & \cmark & \pmark & \xmark & \cmark & \xmark & \xmark & \xmark \\
Memory-QA~\cite{jiang2025memoryqa}     & Real   & months & A+E & \pmark & \cmark & \xmark & \xmark & \xmark & \xmark & \xmark & \xmark \\
ATM-Bench~\cite{mei2026atm}            & Real   & years  & A+E & \cmark & \cmark & \cmark & \cmark & \cmark & \xmark & \cmark & \xmark \\
Mem-Gallery~\cite{bei2026memgallery}   & Synth. & Unknown  & A+E & \cmark & \cmark & \cmark & \cmark & \cmark & \xmark & \pmark & \xmark \\
MemEye~\cite{guo2026memeye}            & Hybrid & Unknown  & A+E & \cmark & \cmark & \cmark & \xmark & \xmark & \xmark & \xmark & \xmark \\
PersonaMem-v3\textsuperscript{\dag}~\cite{jiang2026personamemv3} & Hybrid & 30 days & A+R & \xmark & \cmark & \cmark & \pmark & \cmark & \cmark & \cmark & \cmark \\
\rowcolor{ltGroup}\multicolumn{12}{@{}l}{\hspace{2pt}\textit{Egocentric video}} \\
EgoLifeQA~\cite{yang2025egolife}       & Real   & 1 week   & A+T & \cmark & \cmark & \pmark & \xmark & \xmark & \xmark & \cmark & \xmark \\
S-EMBER~\cite{wang2026sember}          & Real   & Unknown  & A+E+T & \pmark & \cmark & \pmark & \xmark & \xmark & \xmark & \xmark & \xmark \\
EgoMonth~\cite{chen2026egomonth}       & Real   & 20--120 days & A+T & \pmark & \cmark & \cmark & \xmark & \xmark & \xmark & \xmark & \xmark \\
\rowcolor{ltGroup}\multicolumn{12}{@{}l}{\hspace{2pt}\textit{Personal agents}} \\
KnowU-Bench~\cite{chen2026knowubench}  & Hybrid & Unknown  & S   & \cmark & \cmark & \cmark & \xmark & \xmark & \cmark & \cmark & \cmark \\
MEMORA-Bench~\cite{yu2026memora}       & Real   & Unknown  & A+S & \pmark & \cmark & \pmark & \xmark & \cmark & \cmark & \cmark & \xmark \\
\midrule
\rowcolor{ltOurs}
\textbf{\ourbenchmark (ours)}            & Real   & 3 months   & A+E+T & \pmark & \cmark & \cmark & \pmark & \cmark & \pmark & \cmark & \cmark \\
\bottomrule
\end{tabular}}
\vspace{-1.2em}
\end{table}

Memory systems differ in how they build memory and retrieve relevant information for a query. MemGPT~\cite{packer2023memgpt} and MemoryOS~\cite{kang2025memoryos} manage memory hierarchies, Zep~\cite{rasmussen2025zep} maintains a temporal knowledge graph, Mem0~\cite{chhikara2025mem0} keeps compact, incrementally updated facts, A-MEM~\cite{xu2025amem} links notes, MemFit~\cite{piehl2026memfit} indexes verbatim records with segment summaries, and ViLoMem~\cite{bo2026vilomem} accumulates multimodal semantic memory. Event-centric and time-aware memories index egocentric evidence by events and temporal relevance~\cite{li2026magicvideo,zhang2026egocite,chen2026em2mem}. Retrieval methods range from text and multimodal embeddings~\cite{lewis2020rag,radford2021clip,faysse2025colpali,jiang2025vlm2vec,li2026qwen3vlembedding} with LLM reranking~\cite{sun2023rankgpt} to graph- and tree-based indexes~\cite{gutierrez2024hipporag,edge2024graphrag,sarthi2024raptor,lee2024readagent,asai2024selfrag,xu2026napmem} and agentic search with tools~\cite{yao2023react,li2025searcho1,yeo2026worldmm,yin2026videoarm,yin2026haven,lin2026videoseek,liang2026oasis}. These designs trade compactness against fidelity~\cite{wu2025longmemeval}. We evaluate representatives of each design on real lifelogs against a gold-evidence setting, and Table~\ref{tab:benchmark_comparison} places \ourbenchmark in the memory-ability framework of~\cite{guo2026seeing}.

\noindent\textbf{Lifelogging and Egocentric Understanding.}
Lifelogging studies the capture and retrieval of real-world experience recorded by wearable devices~\cite{gemmell2006mylifebits,gurrin2014lifelogging,tran2023lsc}, in which egocentric data play an increasingly important role. Egocentric datasets have expanded from kitchen and skilled activities~\cite{damen2022epic100,grauman2024egoexo4d} to daily life recorded with multi-sensor wearables~\cite{lv2024aea,ma2024nymeria}, and benchmarks have lengthened the horizon and broadened the tasks. Ego4D~\cite{grauman2022ego4d} introduced episodic-memory queries, later extended to question answering~\cite{barmann2022qaego4d,jia2022egotaskqa} and to interactive retrieval with user feedback~\cite{subedi2026interactiveem}. EgoSchema~\cite{mangalam2023egoschema}, HourVideo~\cite{chandrasegaran2024hourvideo}, and general long-video benchmarks~\cite{fu2025videomme,zhou2025mlvu} extend question answering to long-form footage, where agents search captions or frames~\cite{zhang2024llovi,wang2024videoagent,wang2025videotree}. Other work studies the history of a single wearer~\cite{han2026singlelife,xiao2026myego,wang2026sember,wang2026egomemory}. EgoLife~\cite{yang2025egolife} records six participants sharing one week and evaluates recall, habits, and recommendations, while EgoMonth~\cite{chen2026egomonth} evaluates spatiotemporal memory over 20--120 days. Other benchmarks target real-time assistance, audio-visual understanding, and web tasks~\cite{yan2025teleego,gao2026lifeeval,seth2026egoavu,yu2026ego2web}.

\begin{figure*}[t]
\centering
\includegraphics[width=\textwidth]{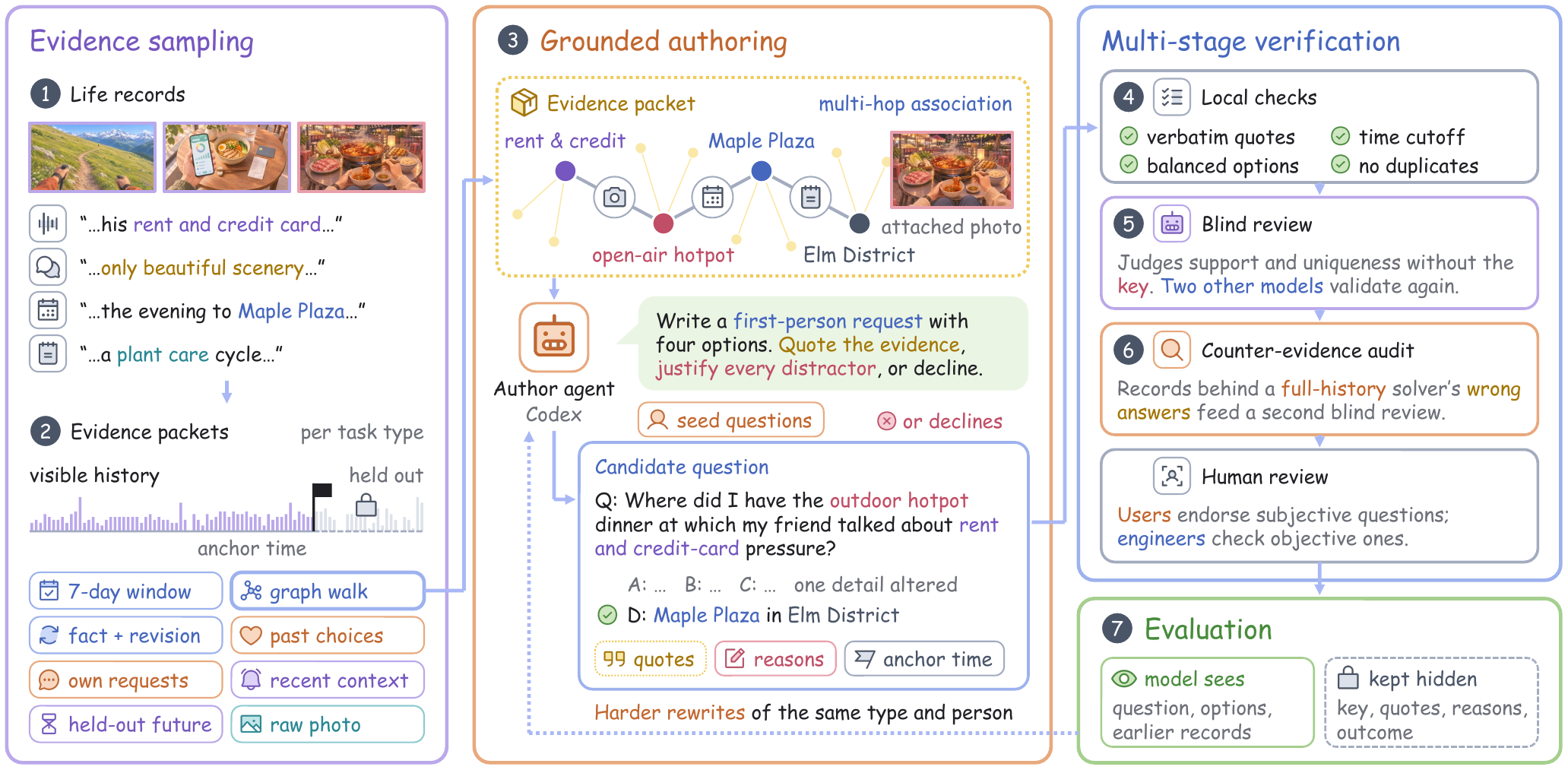}
\caption{
\textbf{Overview of the \ourbenchmark construction pipeline.}
Task-specific samplers draw evidence packets from the records before an anchor time (1-2). An author agent then writes a first-person question grounded in the packet, with human-written seed questions as style examples (3). Candidates pass local checks, blind review with cross-model validation, a counter-evidence audit, and human review (4-6). At evaluation, models see only the question, options, and earlier records (7).
}
\label{fig:pipeline}
\vspace{-0.8em}
\end{figure*}

\noindent\textbf{Personalized LLMs and MLLMs.}
Personalization methods adapt model parameters, augment inputs with user context, or align outputs with preferences~\cite{zhang2024personalizationsurvey,wu2024pmllmsurvey,nie2026personavlm}. Adaptation methods learn user-specific visual concepts from images and videos~\cite{alaluf2024myvlm,nguyen2024yollava,pi2025pvit,an2024mcllava,shi2025pvchat,seifi2026ego,zhong2026unipersonal}. Among augmentation methods, RAP~\cite{hao2025rap} retrieves concepts from an editable database, and PersonaVLM~\cite{nie2026personavlm} couples multimodal memory with personality-aware generation. Alignment methods such as Personalized Soups~\cite{jang2023soups} merge models trained for separate preference dimensions. On the evaluation side, text benchmarks condition on personas or user profiles~\cite{zhang2018personachat,salemi2024lamp,kumar2024longlamp} or on preferences stated in conversation~\cite{zhao2025prefeval}; PersonaMem~\cite{jiang2025personamem} tests responses to evolving synthetic profiles, and LifeVal~\cite{yang2026lifeval} evaluates the completion of personalized consumer tasks. \ourbenchmark provides no profile or concept set: models must infer preferences and habits from the recorded history.

\noindent\textbf{Proactive Assistance.}
A proactive assistant decides whether and when to act and what message to deliver~\cite{deng2023proactivesurvey}, and receptivity to such interruptions has long been studied for mobile notifications~\cite{mehrotra2016myphone}. Proactive Agent~\cite{lu2025proactiveagent} studies task initiation from observed user activity. Streaming video models decide when to respond~\cite{chen2024videollmonline,qian2025dispider,wang2025mmduet} and are evaluated on online understanding~\cite{lin2024streamingbench,li2025ovobench} and response timing~\cite{azad2026streamready}. Egocentric task guidance, planning, and anticipation~\cite{wang2023holoassist,bao2023wtag,chen2023egoplanbench,zhao2024antgpt} focus on a single recorded activity. ProactEgoMem~\cite{liao2026proactegomem} tests the retention of transient information and object states in egocentric streams, APM-Bench~\cite{huang2026apmbench} evaluates cross-session memory, and PersonaMem-v3~\cite{jiang2026personamemv3} evaluates cross-platform recommendation, including when to refrain. KnowU-Bench~\cite{chen2026knowubench} and ProactiveMobile~\cite{kong2026proactivemobile} ask mobile agents to anticipate needs from behavioral histories, and MEMORA~\cite{yu2026memora} pairs egocentric recall with planning. \ourbenchmark evaluates interruption decisions, message selection, and next-behavior forecasting on real users' lifelogs across diverse daily scenarios, on the same histories as its other tasks.

\section{Dataset and Benchmark}
\label{sec:benchmark}

\subsection{The \ourdataset Dataset}
\label{sec:data}

\ourdataset contains the histories of more than 150 users who wore a lifelogging camera between mid July and mid October 2026. Its basic unit is the \emph{moment}, a continuous activity segment with photos, an audio transcript, a location, and timestamps.
In total, \ourdataset holds over 180k records, including over 95k moments that contain over 250k photos. The photos in our figures are generated replacements of the recorded ones, so no recorded photo appears in this paper.

\subsection{Task Definition}
\label{sec:taxonomy}

\begin{figure}[t]
\centering
\includegraphics[width=0.94\linewidth]{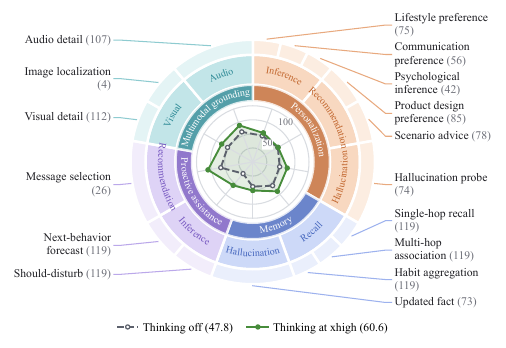}
\vspace{-1.6em}
\caption{
\textbf{Task taxonomy of \ourbenchmark.}
The rings show the four capabilities (inner), the nine task groups of Table~\ref{tab:main_results} (middle), and the 16 tasks with their question counts (outer). The radar in the center gives the accuracy of Qwen3.8-Flash in the Agentic RAG evaluation setting on each task group, with thinking off and at the xhigh reasoning effort.
}
\label{fig:taxonomy}
\vspace{-1em}
\end{figure}

\begin{figure*}[t]
\centering
\includegraphics[width=\textwidth]{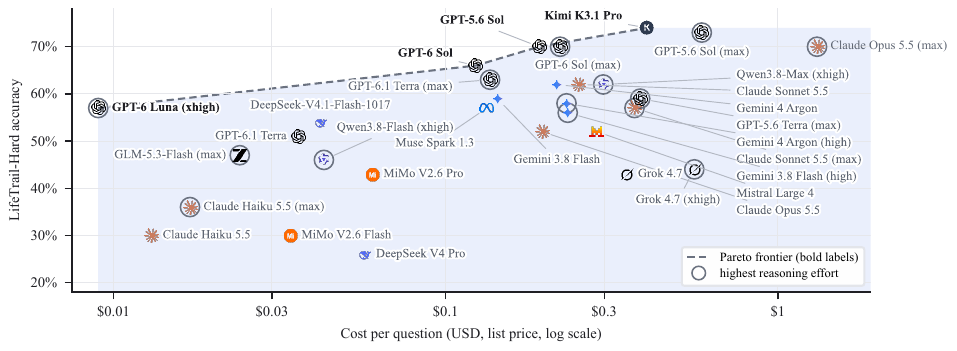}
\vspace{-1.6em}
\caption{
\textbf{Accuracy versus average task cost on \ourhard.}
All models are evaluated with Agentic RAG and a tool-call limit of 15. We omit gpt-oss-120b, which reaches at most 12\%. Plain logos mark the default effort of each model and ringed logos its highest effort. The dashed line is the Pareto frontier (bold labels).
}
\label{fig:pareto}
\vspace{-1em}
\end{figure*}

Each user $u$ has a history $\mathcal{H}_u=\{r_i\}_{i=1}^{N_u}$, where a record $r_i=(\tau_i,x_i)$ pairs its end time $\tau_i$ with multimodal content $x_i$, such as photos, an audio transcript, a location, or text.
A question $q=(u,t_q,x_q,\mathcal{O}_q)$ consists of an anchor time $t_q$, a first-person request $x_q$, and an option set $\mathcal{O}_q$ with four options, or two for most should-disturb questions.
A model $f$ observes only the visible history $\mathcal{H}_u^{<t_q}=\{r_i\in\mathcal{H}_u:\tau_i<t_q\}$ and selects
\begin{equation}
\hat{o}_q=f\big(x_q,\mathcal{O}_q,\mathcal{H}_u^{<t_q}\big)\in\mathcal{O}_q,
\label{eq:task}
\end{equation}
which is correct if it equals the reference option $o_q^\ast$.
The 16 tasks share this interface and differ in how the supporting records $E_q$ determine $o_q^\ast$ (Fig.~\ref{fig:taxonomy}).

\noindent\textbf{Personalization} asks for the option most consistent with the user's preferences and traits $\theta_u$, $o_q^\ast=\arg\max_{o\in\mathcal{O}_q}s(o;\theta_u)$, where $s$ measures consistency and $\theta_u$ is inferred from many records in $E_q$ rather than read from one record.
A hallucination probe embeds a preference that no record in $\mathcal{H}_u^{<t_q}$ supports, and $o_q^\ast$ states that the history does not support it.

\noindent\textbf{Memory} asks for a fact stated in the history, $o_q^\ast=g(E_q)$ with $E_q\subseteq\mathcal{H}_u^{<t_q}$, where $E_q$ is one record for single-hop recall, a chain of records for multi-hop association, and all instances in a window for habit aggregation.
For an updated fact, $E_q=\{r_a,r_b\}$ with $\tau_a<\tau_b<t_q$ and $r_b$ revising $r_a$, so $o_q^\ast$ follows $r_b$ and a distractor follows $r_a$.

\noindent\textbf{Proactive Assistance} asks for a decision at $t_q$ from the recent context $\mathcal{C}_q=\{r_i:t_q-\delta\le\tau_i<t_q\}$ and the earlier history.
Should-disturb decides whether to interrupt at $t_q$, and message selection chooses the message that fits $\mathcal{C}_q$ and $\theta_u$.
Next-behavior forecast asks for the activity $a(r^{+})$ of a held-out record $r^{+}$ with $\tau^{+}>t_q$, which $f$ never observes.

\noindent\textbf{Multimodal Grounding} asks for a detail determined by a photo whose text description is withheld (visual detail), by the record whose photo matches a query photo (image localization), or by an audio transcript (audio detail). Labels for memory, grounding, and forecasting questions follow directly from the records, whereas labels for personalization and the two proactive judgments are inferred from the user's behavior and confirmed by the user (Sec.~\ref{sec:verification}).

\subsection{Benchmark Characteristics}
\label{sec:characteristics}

Table~\ref{tab:benchmark_comparison} compares \ourbenchmark with related benchmarks on six memory abilities~\cite{guo2026seeing}.
Cross-day association tests long-range evidence (LE); revised facts test state changes and conflicting memories (SC, CF); hallucination probes test unanswerable queries (UQ).
Proactive tasks extend evaluation toward memory-grounded action (MA), and grounding tasks require visual or transcribed-audio evidence (CE).
Because all tasks share the same histories and temporal access rule, capabilities can be compared for the same user. For 533 of the 1,327 questions, the earliest supporting record precedes the question by more than 60 days.
Multiple-choice scoring is deterministic and needs no LLM judge.

\subsection{Supported Research}
\label{sec:research}

The timestamped records and revised facts support research on \emph{memory systems}, including time-aware retrieval and streaming evaluation.
For \emph{personalization}, preferences are inferred from recorded behavior, not from a given profile.
For \emph{proactive assistance}, held-out future records label forecasts, and user-endorsed decisions label when to interrupt.
For \emph{agentic search}, \ourhard measures accuracy against reasoning effort, tool budget, and cost.

\section{Agentic Data Engine}
\label{sec:construction}

\begin{table*}[t]
\centering
\caption{
\textbf{Main results on \ourbenchmark.}
Accuracy (\%) ranges from no evidence (lower bound) to gold evidence (upper bound). Memory methods build a query-agnostic memory, and RAG methods retrieve records for each query (MM: multimodal). Columns are the task groups of Fig.~\ref{fig:taxonomy}, where memory Hallu.\ holds the updated facts. Qwen and DeepSeek are Qwen3.8-Flash and DeepSeek-V4.1-Flash without thinking, and Luna is GPT-6 Luna with medium thinking. Shaded cells are the best in each column between the two bounds for Qwen (\protect\swatch{ltQwen}\,purple), DeepSeek (\protect\swatch{ltDeepSeek}\,blue), and Luna (\protect\swatch{ltLuna}\,green). \protect\incr/\protect\decr\ mark Agentic RAG at least 8 points above or below MM RAG w/ rerank. Gray numbers give the average input tokens per question, including the search calls of Agentic RAG.}
\label{tab:main_results}
\vspace{-0.6em}
\setlength{\tabcolsep}{3.6pt}\renewcommand{\arraystretch}{0.83}
\resizebox{\textwidth}{!}{
\begin{tabular}{@{}cll|ccc|cc|cc|cc|c@{\hspace{4pt}}r@{}}
\toprule
 & \multirow{2}{*}{\textbf{Method}} & \multirow{2}{*}{\textbf{Answerer}}
 & \multicolumn{3}{c|}{\iconPers\ \textbf{Personalization}} & \multicolumn{2}{c|}{\iconMem\ \textbf{Memory}} & \multicolumn{2}{c|}{\iconPro\ \textbf{Proactive}} & \multicolumn{2}{c|}{\iconGround\ \textbf{Grounding}} & \multirow{2}{*}{\textbf{Overall} $\uparrow$} & \multirow{2}{*}{{\scriptsize\color{ltMuted}Input}} \\
\cmidrule(lr){4-6} \cmidrule(lr){7-8} \cmidrule(lr){9-10} \cmidrule(lr){11-12}
 & & & Infer. & Rec. & Hallu. & Recall & Hallu. & Infer. & Rec. & Visual & Audio & & \\
\midrule
\multirow{3}{*}{\rotatebox{90}{\textit{Lower}}} & \multirow{3}{*}{No evidence} & \mlogo{qwen}\,Qwen & 50.3 & 46.0 & 71.6 & 34.7 & 45.2 & 17.6 & 53.8 & 33.6 & 43.0 & 38.7 & \tok{0.2} \\
 &  & \mlogo{deepseek}\,DeepSeek & 49.7 & 46.6 & 52.7 & 33.9 & 52.1 & 20.6 & 53.8 & 38.8 & 36.4 & 38.2 & \tok{0.1} \\
 &  & \mlogo{openai}\,Luna & 53.2 & 48.5 & 58.1 & 37.8 & 53.4 & 41.2 & 61.5 & 34.5 & 41.1 & 44.2 & \tok{0.1} \\
\midrule
\multirow{9}{*}{\rotatebox{90}{\textit{Memory}}} & \multirow{3}{*}{A-MEM~\cite{xu2025amem}} & \mlogo{qwen}\,Qwen & \bestq{67.1} & 58.9 & 59.5 & 58.5 & \bestq{65.8} & 20.6 & \bestq{69.2} & 47.4 & \bestq{77.6} & \bestq{54.1} & \tok{48.6} \\
 &  & \mlogo{deepseek}\,DeepSeek & 61.3 & 52.1 & 50.0 & 49.6 & 63.0 & 30.3 & 65.4 & 49.1 & 70.1 & 50.6 & \tok{44.2} \\
 &  & \mlogo{openai}\,Luna & \bestl{76.9} & \bestl{69.3} & \bestl{85.1} & \bestl{67.2} & 68.5 & 55.5 & \bestl{92.3} & 69.0 & \bestl{86.0} & \bestl{69.9} & \tok{47.5} \\
\cmidrule(l){2-14}
 & \multirow{3}{*}{Mem0~\cite{chhikara2025mem0}} & \mlogo{qwen}\,Qwen & 64.7 & 57.7 & \bestq{67.6} & \bestq{59.1} & \bestq{65.8} & 18.1 & \bestq{69.2} & 46.6 & \bestq{77.6} & 53.7 & \tok{166.3} \\
 &  & \mlogo{deepseek}\,DeepSeek & 68.2 & 58.3 & 59.5 & \bestd{61.3} & 64.4 & 28.2 & \bestd{76.9} & 48.3 & \bestd{72.9} & \bestd{56.1} & \tok{106.7} \\
 &  & \mlogo{openai}\,Luna & \bestl{76.9} & 68.1 & 81.1 & 65.8 & 67.1 & \bestl{57.6} & 88.5 & 54.3 & 80.4 & 67.6 & \tok{109.2} \\
\cmidrule(l){2-14}
 & \multirow{3}{*}{MemFit~\cite{piehl2026memfit}} & \mlogo{qwen}\,Qwen & 52.0 & 57.1 & 52.7 & 43.4 & 53.4 & 17.6 & 57.7 & 44.8 & 63.6 & 44.7 & \tok{19.7} \\
 &  & \mlogo{deepseek}\,DeepSeek & 59.0 & 56.4 & 56.8 & 47.3 & 61.6 & 29.4 & 69.2 & 55.2 & 64.5 & 50.6 & \tok{16.7} \\
 &  & \mlogo{openai}\,Luna & 65.3 & 62.6 & \bestl{85.1} & 54.6 & 65.8 & 56.7 & 88.5 & 60.3 & 72.9 & 62.3 & \tok{20.2} \\
\midrule
\multirow{12}{*}{\rotatebox{90}{\textit{RAG}}} & \multirow{3}{*}{Naive RAG} & \mlogo{qwen}\,Qwen & 65.9 & 60.7 & 59.5 & 51.0 & 61.6 & 16.4 & 57.7 & 48.3 & 64.5 & 50.0 & \tok{13.5} \\
 &  & \mlogo{deepseek}\,DeepSeek & 69.9 & \bestd{61.3} & \bestd{60.8} & 49.9 & 61.6 & 30.3 & 69.2 & 53.4 & 57.9 & 53.0 & \tok{11.3} \\
 &  & \mlogo{openai}\,Luna & 75.1 & 65.0 & 74.3 & 61.1 & 72.6 & 52.5 & 76.9 & \bestl{69.8} & 73.8 & 65.3 & \tok{13.8} \\
\cmidrule(l){2-14}
 & \multirow{3}{*}{MM RAG w/o rerank} & \mlogo{qwen}\,Qwen & 64.2 & 55.8 & 63.5 & 44.0 & 58.9 & 18.1 & 61.5 & 46.6 & 43.9 & 45.9 & \tok{4.7} \\
 &  & \mlogo{deepseek}\,DeepSeek & 66.5 & 58.3 & \bestd{60.8} & 42.3 & 63.0 & 30.3 & 65.4 & 45.7 & 44.9 & 48.4 & \tok{3.5} \\
 &  & \mlogo{openai}\,Luna & 68.8 & 62.6 & 75.7 & 49.6 & 60.3 & 49.6 & 69.2 & 47.4 & 52.3 & 56.1 & \tok{4.5} \\
\dashedrule{1}{13}
 & \multirow{3}{*}{MM RAG w/ rerank} & \mlogo{qwen}\,Qwen & 65.3 & \bestq{62.0} & 64.9 & 44.0 & 64.4 & 18.5 & 65.4 & 39.7 & 57.9 & 47.9 & \tok{5.8} \\
 &  & \mlogo{deepseek}\,DeepSeek & \bestd{71.1} & \bestd{61.3} & 59.5 & 43.4 & \bestd{67.1} & 29.0 & 73.1 & 44.8 & 49.5 & 50.0 & \tok{4.3} \\
 &  & \mlogo{openai}\,Luna & 73.4 & 65.0 & 82.4 & 47.9 & \bestl{74.0} & 51.7 & 76.9 & 50.0 & 57.0 & 58.9 & \tok{5.8} \\
\cmidrule(l){2-14}
 & \multirow{3}{*}{Agentic RAG} & \mlogo{qwen}\,Qwen & 49.7\decr & 51.5\decr & 48.6\decr & 54.9\incr & 43.8\decr & \bestq{26.9}\incr & 57.7 & \bestq{51.7}\incr & 57.0 & 47.8 & \tok{228.9} \\
 &  & \mlogo{deepseek}\,DeepSeek & 57.8\decr & 52.1\decr & 58.1 & 55.5\incr & 46.6\decr & \bestd{31.1} & 65.4 & \bestd{63.8}\incr & 64.5\incr & 52.3 & \tok{48.7} \\
 &  & \mlogo{openai}\,Luna & 52.0\decr & 43.6\decr & 60.8\decr & 59.7\incr & 38.4\decr & 34.9\decr & 61.5\decr & 61.2\incr & 65.4\incr & 51.8 & \tok{23.3} \\
\midrule
\multirow{3}{*}{\rotatebox{90}{\textit{Upper}}} & \multirow{3}{*}{Gold evidence} & \mlogo{qwen}\,Qwen & 87.9 & 92.0 & 82.4 & 77.6 & 91.8 & 27.7 & 88.5 & 80.2 & 94.4 & 74.6 & \tok{12.3} \\
 &  & \mlogo{deepseek}\,DeepSeek & 87.3 & 87.7 & 85.1 & 74.2 & 93.2 & 33.6 & 88.5 & 82.8 & 92.5 & 74.5 & \tok{8.6} \\
 &  & \mlogo{openai}\,Luna & 90.2 & 93.9 & 91.9 & 93.3 & 91.8 & 54.2 & 96.2 & 91.4 & 93.5 & 85.7 & \tok{14.1} \\
\bottomrule
\end{tabular}}
\vspace{-2mm}
\end{table*}

Unchecked generation produces questions that are unsupported, ambiguous, or answerable without the user's history.
To avoid these failures at scale, we design an agentic data engine that grounds every question in sampled evidence and filters every candidate with independent agentic checks before human review (Fig.~\ref{fig:pipeline}).

\subsection{Grounded Construction by Evidence Sampling}
\label{sec:packets}

Construction starts from seed questions that we write in the first person, each with a note on what separates the correct option from its distractors.
Task-specific samplers then draw evidence packets around an anchor time, such as a chain of linked records for multi-hop association or a statement and its revision for updated facts; proactive packets follow ContextAgent~\cite{yang2025contextagent}.
A Codex agent with GPT-6.1 Sol takes the seeds as examples of style and reasoning only and writes a new first-person question from each packet, with the correct option and verbatim evidence quotes.
Every distractor is plausible for the same user and comes with a rationale that cites the evidence against it.

\subsection{Multi-Stage Verification}
\label{sec:verification}

\noindent\textbf{Local Checks} enforce the question format, verbatim quotes, and the anchor-time rule.

\noindent\textbf{Blind Review and Cross-Model Validation.} A fresh GPT-6.1 Sol session receives the question, options, and permitted records, without the reference answer.
It must select the author's option and confirm that the answer is supported, unique, and not leaked. A strong model, GPT-6-Astra, and a weak model, GLM-5.3-Flash, then cross-validate every question to keep the questions difficult yet answerable.

\noindent\textbf{Counter-Evidence Audit.} Qwen3.8-Flash answers each surviving question from the user's full visible history. Records cited in its wrong answers are added as counter-evidence to a second blind review, which rejects the question if another option becomes defensible.

\noindent\textbf{Human Review.} Every question in the benchmark passes human review. Personalization and proactive questions are subjective, so only the user can confirm the answer. Each user receives these questions in a questionnaire with a rejection option. Users endorse 78.8\% of the answers. Only endorsed questions enter \ourbenchmark and \ourhard, 674 from 150 users in \ourbenchmark. Memory and grounding questions are objective. In-house engineers check each for grounding, complete evidence, and temporal consistency.

\subsection{Question Selection and \ourhard}
\label{sec:selection}

The automated stages and harder rewrites yield over 5k accepted questions.
The final selection balances user and task coverage and favors questions that GPT-6.1 Sol answers incorrectly in a difficulty screening.
It keeps 1,327 questions from 154 users.
Because GPT-6.1 Sol writes and screens the questions, the benchmark is biased against it, and we exclude it from evaluation. The construction models come from three providers, and the strongest model on \ourhard belongs to none of them. \textbf{\ourhard} contains 100 questions from 57 users that cover all 16 tasks.
They are selected by error rate in screening.

\section{Experiments}
\label{sec:experiments}

\begin{figure*}[t]
\centering
\includegraphics[width=0.95\textwidth]{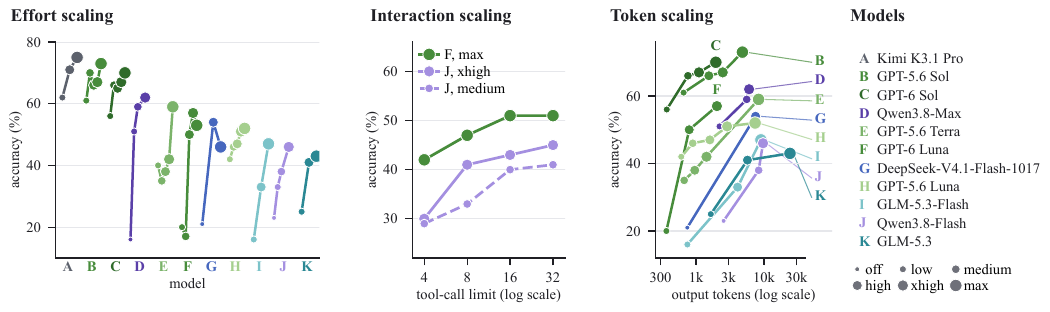}
\vspace{-1.6em}
\caption{
\textbf{Test-time scaling on \ourhard.}
All models use Agentic RAG. Letters identify the models listed on the right, and larger dots mean higher reasoning effort. Left: Each curve shows the accuracy of one model from its lowest to its highest effort. Middle: Accuracy as the tool-call limit grows from 4 to 32. Right: Accuracy against output tokens per question.
}
\label{fig:scaling}
\vspace{-1em}
\end{figure*}

We compare memory and retrieval settings on \ourbenchmark and frontier models on \ourhard under varying reasoning effort and tool budgets.

\subsection{Experimental Setup}
\label{sec:protocol}

\noindent\textbf{Evidence Settings.}
\emph{No evidence} supplies only the question and options, and \emph{gold evidence} supplies the reference records.
Between these bounds, \emph{memory methods} are query-agnostic: A-MEM~\cite{xu2025amem}, Mem0~\cite{chhikara2025mem0}, and MemFit~\cite{piehl2026memfit} build a memory from the visible records before any question is asked.
\emph{RAG methods} are query-aware and retrieve the original records for each question.
Naive RAG returns ten records ranked by text and photo-caption embeddings, with their photos, Multimodal RAG uses fused text-image embeddings~\cite{li2026qwen3vlembedding} without or with reranking, and Agentic RAG searches moments and opens records within 15 tool calls.

\noindent\textbf{Models and Scoring.}
The full 1,327-question evaluation uses Qwen3.8-Flash and DeepSeek-V4.1-Flash without thinking, and GPT-6 Luna with medium thinking.
On \ourhard, we compare 22 models from 11 providers at their default and highest reasoning efforts (Fig.~\ref{fig:teaser}, right) and report their cost, following Collaborative Intelligence~\cite{wu2026collabint}.
Empty or unparseable responses count as wrong.
Overall accuracies on \ourbenchmark have 95\% bootstrap intervals within $\pm$2.7 points.
Because most should-disturb questions have two options, the chance level of proactive inference is 36.1\%, compared with 25\% for the other task groups.

\begin{figure*}[t]
\centering
\includegraphics[width=\textwidth]{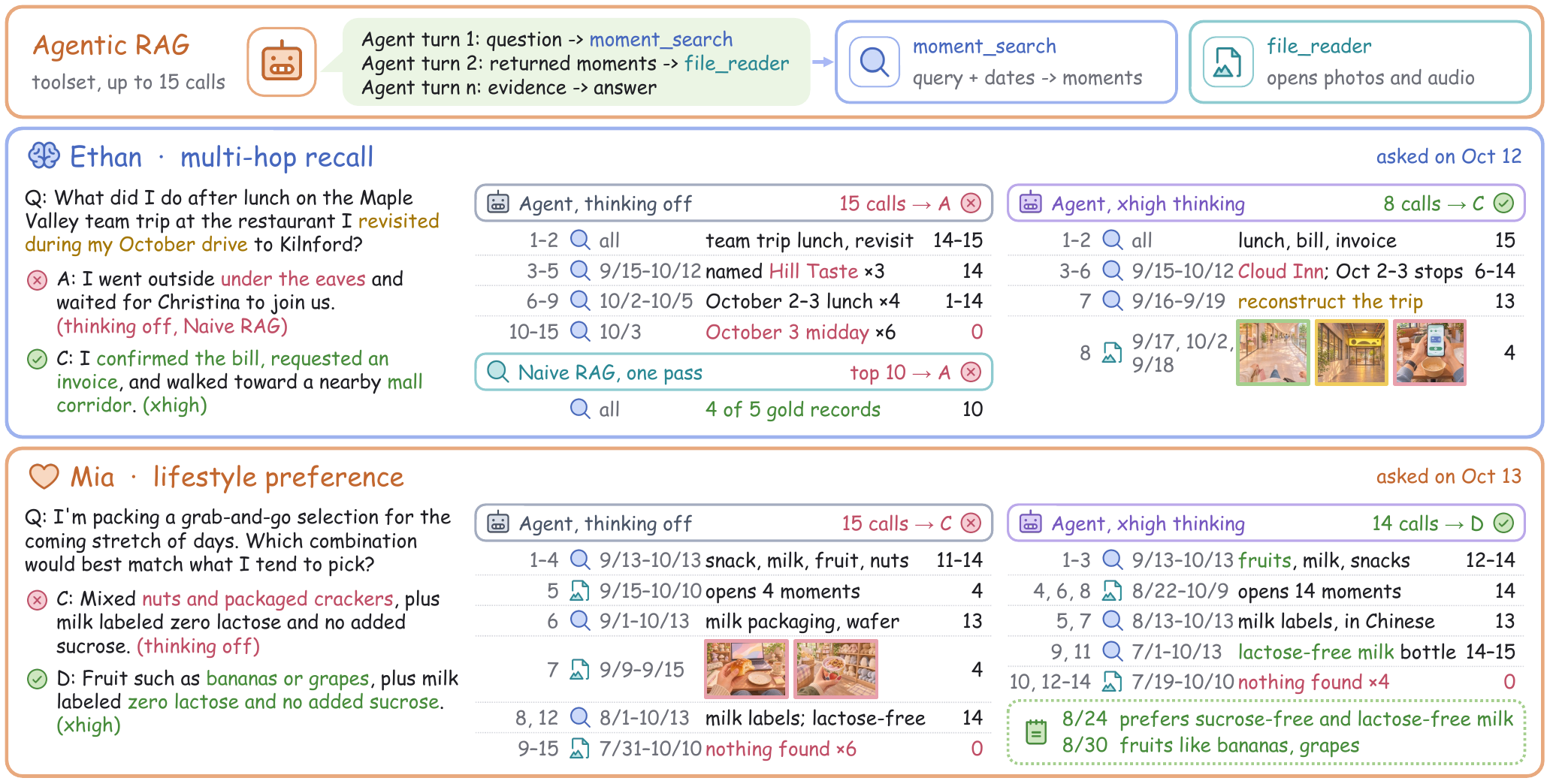}
\vspace{-1.6em}
\caption{
\textbf{Visual examples of Agentic RAG on \ourbenchmark.}
Traces of the Qwen3.8-Flash agent with thinking off and at xhigh. Top: Multi-hop recall. Without thinking, the agent spends nine of its 15 calls on an unrecorded period, whereas at xhigh it reconstructs the trip from two connecting moments. Bottom: Lifestyle preference. The preference is stated only in memory entries outside the search index, and only the xhigh agent opens enough moments to recover it.
}
\label{fig:examples}
\vspace{-1em}
\end{figure*}

\subsection{Main Results}
\label{sec:main_results}

\noindent\textbf{Evidence Access.}
For each answer model, A-MEM or Mem0 reaches the highest overall accuracy, 3 to 5 points above Naive RAG (all paired 95\% intervals exclude zero).
Every memory and RAG method still stays at least 15 points below gold evidence (Table~\ref{tab:main_results}).
The bottleneck is locating the relevant records, not answering from them.
Retrieval recall is low: Multimodal RAG with reranking returns 20.1\% of the gold records in its top ten, and the Qwen3.8-Flash agent opens 31.1\%.
Among the RAG methods, Naive RAG reaches the highest overall accuracy for all three answer models.
It also passes more context: 13.5k input tokens per question to Qwen3.8-Flash, against 5.8k for Multimodal RAG with reranking (Table~\ref{tab:main_results}).
A-MEM and Mem0 pass still more, 48.6k and 166.3k tokens.
Context size alone does not explain the ranking.
With the same model, Mem0 passes more than three times the tokens of A-MEM without a gain in accuracy, and Agentic RAG reads 228.9k tokens and scores below Naive RAG.

\noindent\textbf{Dependence on the Answer Model.}
GPT-6 Luna with medium thinking exceeds both flash models by 8 to 16 points overall under every memory method and non-agentic RAG method.
Without evidence, the three models differ by at most 6 points, so the stronger model gains by using the evidence better.
Agentic RAG is the only method on which Luna does not lead, 18 points below its own A-MEM result.
Searching for evidence is a different skill from answering with it, and it improves with reasoning effort (Sec.~\ref{sec:scoreloss}).

\noindent\textbf{Query-Agnostic Memory versus Query-Aware RAG.}
The best memory method exceeds Agentic RAG by 4 to 18 points overall.
Agentic RAG leads all memory methods only on visual grounding and proactive inference, and only with the two flash models.
Compared with reranked RAG, it improves memory recall and visual grounding for all three answer models but lowers accuracy on personalization and on updated facts, the memory hallucination group (\incr/\decr\ in Table~\ref{tab:main_results}).
On updated facts, A-MEM and Mem0 exceed it by 16 to 30 points and reranked RAG exceeds it as well, so this loss is specific to the agent.
One explanation is when the history is organized.
A preference is spread over many records, and an updated fact requires the later of two conflicting records (Sec.~\ref{sec:taxonomy}).
A-MEM links related notes and Mem0 merges each new fact into the existing ones before the question arrives, whereas the agent must do this work within its tool budget.
Most of the gain of the best memory method over Naive RAG comes from memory recall (6 to 11 points) and audio details (12 to 15 points).
Fact compression lowers overall accuracy on dialogue histories~\cite{wu2025longmemeval}, whereas on our lifelogs Mem0, which compresses records into facts, exceeds Naive RAG by 2 to 4 points.

\noindent\textbf{Reasoning Beyond Evidence.}
Proactive inference covers should-disturb and next-behavior forecast.
It is the only task group on which gold evidence leaves accuracy low: Qwen3.8-Flash and DeepSeek-V4.1-Flash stay below its 36.1\% chance level, and only GPT-6 Luna with medium thinking exceeds it.
These questions ask what the user will do or accept next, which no record states.
Reasoning effort helps. With Agentic RAG, thinking at xhigh raises the proactive accuracy of Qwen3.8-Flash by 26.9 points, the largest gain of any capability, and improves every task group (Fig.~\ref{fig:taxonomy}).
The gain comes from should-disturb, which rises from 35.3\% to 86.6\%, so its user-endorsed labels are recoverable from the history.
Next-behavior forecast stays at 21.8\%. Its label is the user's recorded next activity, which the history only partly determines.

\subsection{Additional Analysis}
\label{sec:scoreloss}

\noindent\textbf{Answer Changes with Evidence.}
Following Guo~\etal~\cite{guo2026seeing}, we compare the answers of the same model with no evidence, in a given setting, and with gold evidence.
Compared with Multimodal RAG with reranking, Agentic RAG overturns two to three times as many personalization answers that were correct without evidence.
The share of errors that gold evidence would recover stays nearly unchanged.
Its personalization loss comes from how the retrieved records are weighed, not from missing evidence.
On proactive questions, errors that gold evidence would recover stay below 14\% in every setting, so better retrieval alone does not close this gap.

\noindent\textbf{Effort and Tool Budget.}
\label{sec:tooluse}
The strongest model on \ourhard, the open-weight Kimi K3.1 Pro, answers 74\% of the questions (Fig.~\ref{fig:teaser}, right). As in MCP-Persona~\cite{wang2026mcppersona}, accuracy does not follow cost (Fig.~\ref{fig:pareto}): Claude Opus 5.5 at max effort costs about seven times as much as GPT-5.6 Sol at medium effort for the same accuracy. Higher reasoning effort raises accuracy for most models. Raising the tool-call limit from 16 to 32 changes accuracy by at most two points (Fig.~\ref{fig:scaling}), so the agent is limited by reasoning, not by its tool budget. At xhigh, Qwen3.8-Flash halves its tool calls on the full benchmark, and its traces show a more selective search (Fig.~\ref{fig:examples}). Higher effort also turns unanswered questions into correct answers: from low to xhigh effort, GPT-6 Luna answers 37 more questions correctly.
\section{Conclusion}
\label{sec:conclusion}

We present \ourdataset, real-world multimodal life records from more than 150 users over up to three months, and \ourbenchmark, 1,327 multiple-choice questions on personalization, memory, proactive assistance, and multimodal grounding, with the more challenging \ourhard. Evaluating memory methods, RAG methods, and frontier models under controlled reasoning effort and tool budgets, we find that (1) retrieving relevant records from months of history is the main bottleneck; (2) query-agnostic memory outperforms agentic retrieval on personalization and updated facts, whereas agentic retrieval improves factual recall over reranked RAG, suggesting the two are complementary; and (3) proactive assistance requires reasoning beyond the gold evidence. These findings point to memory architectures that combine persistent user modeling with on-demand retrieval, retrieval aware of temporal and multimodal structure, and models that reason about what a user needs.

\section*{Acknowledgments.}

\ifarxiv
The copyright of this work is held by Looki Tech Limited.
\fi
Looki Tech Limited reserves the right to provide the definitive interpretation of this work and retains all rights pertaining to the release of the benchmark dataset.

\newpage
\fi

{
    \small
    \bibliographystyle{ieeenat_fullname}
    \bibliography{main}

\begin{thebibliography}{112}
\providecommand{\natexlab}[1]{#1}
\providecommand{\url}[1]{\texttt{#1}}
\expandafter\ifx\csname urlstyle\endcsname\relax
  \providecommand{\doi}[1]{doi: #1}\else
  \providecommand{\doi}{doi: \begingroup \urlstyle{rm}\Url}\fi

\bibitem[Alaluf et~al.(2024)Alaluf, Richardson, Tulyakov, Aberman, and
  Cohen-Or]{alaluf2024myvlm}
Yuval Alaluf, Elad Richardson, Sergey Tulyakov, Kfir Aberman, and Daniel
  Cohen-Or.
\newblock {MyVLM}: Personalizing {VLMs} for user-specific queries.
\newblock In \emph{ECCV}, 2024.

\bibitem[An et~al.(2024)An, Yang, Zhang, Lu, Jiang, Zeng, Luo, Cao, Liang,
  Chen, She, Zhang, and Zhang]{an2024mcllava}
Ruichuan An, Sihan Yang, Renrui Zhang, Ming Lu, Tianyi Jiang, Kai Zeng, Yulin
  Luo, Jiajun Cao, Hao Liang, Ying Chen, Qi She, Shanghang Zhang, and Wentao
  Zhang.
\newblock {MC-LLaVA}: {Multi-Concept} personalized {Vision-Language} model.
\newblock \emph{arXiv preprint arXiv:2411.11706}, 2024.

\bibitem[Asai et~al.(2024)Asai, Wu, Wang, Sil, and Hajishirzi]{asai2024selfrag}
Akari Asai, Zeqiu Wu, Yizhong Wang, Avirup Sil, and Hannaneh Hajishirzi.
\newblock {Self-RAG}: Learning to retrieve, generate, and critique through
  self-reflection.
\newblock In \emph{ICLR}, 2024.

\bibitem[Azad et~al.(2026)Azad, Vineet, and Rawat]{azad2026streamready}
Shehreen Azad, Vibhav Vineet, and Yogesh~S Rawat.
\newblock {StreamReady}: Learning what to answer and when in long streaming
  videos.
\newblock In \emph{CVPR}, pages 40494--40504, 2026.

\bibitem[Bao et~al.(2023)Bao, Yu, Zhang, Storks, Bar-Yossef, Iglesia, Su,
  Zheng, and Chai]{bao2023wtag}
Yuwei Bao, Keunwoo~Peter Yu, Yichi Zhang, Shane Storks, Itamar Bar-Yossef,
  Alexander De~La Iglesia, Megan Su, Xiao~Lin Zheng, and Joyce Chai.
\newblock Can foundation models watch, talk and guide you step by step to make
  a cake?
\newblock In \emph{Findings of the Association for Computational Linguistics:
  EMNLP}, 2023.

\bibitem[B{\"a}rmann and Waibel(2022)]{barmann2022qaego4d}
Leonard B{\"a}rmann and Alex Waibel.
\newblock Where did {I} leave my keys? -- episodic-memory-based question
  answering on egocentric videos.
\newblock In \emph{CVPRW}, pages 1559--1567, 2022.

\bibitem[Bei et~al.(2026)Bei, Wei, Ning, Zhao, Liu, Lin, Zhu, Hamann, He, and
  Tong]{bei2026memgallery}
Yuanchen Bei, Tianxin Wei, Xuying Ning, Yanjun Zhao, Zhining Liu, Xiao Lin,
  Yada Zhu, Hendrik Hamann, Jingrui He, and Hanghang Tong.
\newblock {Mem-Gallery}: Benchmarking multimodal long-term conversational
  memory for {MLLM} agents.
\newblock In \emph{Annual Meeting of the Association for Computational
  Linguistics (ACL)}, pages 40750--40784, 2026.

\bibitem[Bo et~al.(2026)Bo, Zhang, Sun, Wu, Xie, Tan, Chen, He, Li, Zhao, Wang,
  and Li]{bo2026vilomem}
Weihao Bo, Shan Zhang, Yanpeng Sun, Jingjing Wu, Qunyi Xie, Xiao Tan, Kunbin
  Chen, Wei He, Xiaofan Li, Na Zhao, Jingdong Wang, and Zechao Li.
\newblock {ViLoMem}: Agentic learner with grow-and-refine multimodal semantic
  memory.
\newblock In \emph{CVPR}, pages 5476--5486, 2026.

\bibitem[Chandrasegaran et~al.(2024)Chandrasegaran, Gupta, Hadzic, Kota, He,
  Eyzaguirre, Durante, Li, Wu, and Fei-Fei]{chandrasegaran2024hourvideo}
Keshigeyan Chandrasegaran, Agrim Gupta, Lea~M. Hadzic, Taran Kota, Jimming He,
  Crist{\'o}bal Eyzaguirre, Zane Durante, Manling Li, Jiajun Wu, and Li
  Fei-Fei.
\newblock {HourVideo}: 1-hour video-language understanding.
\newblock In \emph{NeurIPS}, 2024.

\bibitem[Chen et~al.(2024)Chen, Lv, Wu, Lin, Song, Gao, Liu, Gao, Mao, and
  Shou]{chen2024videollmonline}
Joya Chen, Zhaoyang Lv, Shiwei Wu, Kevin~Qinghong Lin, Chenan Song, Difei Gao,
  Jia-Wei Liu, Ziteng Gao, Dongxing Mao, and Mike~Zheng Shou.
\newblock {VideoLLM-online}: Online video large language model for streaming
  video.
\newblock In \emph{CVPR}, 2024.

\bibitem[Chen et~al.(2026{\natexlab{a}})Chen, Lu, Xu, Shao, Zhao,
  et~al.]{chen2026knowubench}
Tongbo Chen, Zhengxi Lu, Zhan Xu, Guocheng Shao, Shaohan Zhao, et~al.
\newblock {KnowU-Bench}: Towards interactive, proactive, and personalized
  mobile agent evaluation.
\newblock \emph{arXiv preprint arXiv:2604.08455}, 2026{\natexlab{a}}.

\bibitem[Chen et~al.(2026{\natexlab{b}})Chen, Hu, Xie, Yang, Qian,
  et~al.]{chen2026egomonth}
Weitao Chen, Jiaxin Hu, Tianyidan Xie, Li Yang, Yuyi Qian, et~al.
\newblock {EgoMonth}: A month-level egocentric video benchmark for long-term
  spatiotemporal memory.
\newblock \emph{arXiv preprint arXiv:2608.13113}, 2026{\natexlab{b}}.

\bibitem[Chen et~al.(2026{\natexlab{c}})Chen, Ge, Ge, Ding, Li, Wang, Xu, Shan,
  and Liu]{chen2023egoplanbench}
Yi Chen, Yuying Ge, Yixiao Ge, Mingyu Ding, Bohao Li, Rui Wang, Ruifeng Xu,
  Ying Shan, and Xihui Liu.
\newblock {EgoPlan-Bench}: Benchmarking multimodal large language models for
  {Human-Level} planning.
\newblock \emph{IJCV}, 134\penalty0 (3):\penalty0 118, 2026{\natexlab{c}}.

\bibitem[Chen et~al.(2026{\natexlab{d}})Chen, Zheng, Li, Xiao, Xu, Qiao, Fang,
  Deng, Yao, Wang, Zhang, Li, Chen, and Deng]{chen2026em2mem}
Yijun Chen, Yaqi Zheng, Yanya Li, Boyi Xiao, Buqiang Xu, Shuofei Qiao, Jizhan
  Fang, Xinle Deng, Yunzhi Yao, Xuehai Wang, Liuxin Zhang, Hui Li, Huajun Chen,
  and Shumin Deng.
\newblock {EM$^2$Mem}: Event-centric multimodal memory for large language
  models.
\newblock \emph{arXiv preprint arXiv:2609.00551}, 2026{\natexlab{d}}.

\bibitem[Chhikara et~al.(2025)Chhikara, Khant, Aryan, Singh, and
  Yadav]{chhikara2025mem0}
Prateek Chhikara, Dev Khant, Saket Aryan, Taranjeet Singh, and Deshraj Yadav.
\newblock {Mem0}: Building production-ready {AI} agents with scalable long-term
  memory.
\newblock In \emph{European Conference on Artificial Intelligence (ECAI)}. IOS
  Press, 2025.

\bibitem[Damen et~al.(2022)Damen, Doughty, Farinella, Furnari, Kazakos, Ma,
  Moltisanti, Munro, Perrett, Price, and Wray]{damen2022epic100}
Dima Damen, Hazel Doughty, Giovanni~Maria Farinella, Antonino Furnari,
  Evangelos Kazakos, Jian Ma, Davide Moltisanti, Jonathan Munro, Toby Perrett,
  Will Price, and Michael Wray.
\newblock Rescaling egocentric vision: Collection, pipeline and challenges for
  {EPIC-KITCHENS-100}.
\newblock \emph{IJCV}, 130\penalty0 (1):\penalty0 33--55, 2022.

\bibitem[Deng et~al.(2023)Deng, Lei, Lam, and Chua]{deng2023proactivesurvey}
Yang Deng, Wenqiang Lei, Wai Lam, and Tat-Seng Chua.
\newblock A survey on proactive dialogue systems: Problems, methods, and
  prospects.
\newblock In \emph{IJCAI}, 2023.

\bibitem[Du et~al.(2024)Du, Wang, Zhao, Liang, Wang, Zhong, Wang, and
  Wong]{du2024perltqa}
Yiming Du, Hongru Wang, Zhengyi Zhao, Bin Liang, Baojun Wang, Wanjun Zhong,
  Zezhong Wang, and Kam-Fai Wong.
\newblock {PerLTQA}: A personal long-term memory dataset for memory
  classification, retrieval, and fusion in question answering.
\newblock In \emph{Proceedings of the 10th SIGHAN Workshop on Chinese Language
  Processing (SIGHAN-10)}, pages 152--164, 2024.

\bibitem[Edge et~al.(2024)Edge, Trinh, Cheng, Bradley, Chao, Mody, Truitt,
  Metropolitansky, Ness, and Larson]{edge2024graphrag}
Darren Edge, Ha Trinh, Newman Cheng, Joshua Bradley, Alex Chao, Apurva Mody,
  Steven Truitt, Dasha Metropolitansky, Robert~Osazuwa Ness, and Jonathan
  Larson.
\newblock From local to global: A graph {RAG} approach to {Query-Focused}
  summarization.
\newblock \emph{arXiv preprint arXiv:2404.16130}, 2024.

\bibitem[Faysse et~al.(2025)Faysse, Sibille, Wu, Omrani, Viaud, Hudelot, and
  Colombo]{faysse2025colpali}
Manuel Faysse, Hugues Sibille, Tony Wu, Bilel Omrani, Gautier Viaud, C{\'e}line
  Hudelot, and Pierre Colombo.
\newblock {ColPali}: Efficient document retrieval with vision language models.
\newblock In \emph{ICLR}, 2025.

\bibitem[Fu et~al.(2025)Fu, Dai, Luo, Li, Ren, Zhang, Wang, Zhou, Shen, Zhang,
  et~al.]{fu2025videomme}
Chaoyou Fu, Yuhan Dai, Yongdong Luo, Lei Li, Shuhuai Ren, Renrui Zhang, Zihan
  Wang, Chenyu Zhou, Yunhang Shen, Mengdan Zhang, et~al.
\newblock {Video-MME}: The {First-Ever} comprehensive evaluation benchmark of
  multi-modal {LLMs} in video analysis.
\newblock In \emph{CVPR}, 2025.

\bibitem[Gao et~al.(2026)Gao, Zhang, Wang, Chen, Cao, Wang, Zhu, Min, Sun, Zhu,
  and Zhai]{gao2026lifeeval}
Hengjian Gao, Kaiwei Zhang, Shibo Wang, Mingjie Chen, Qihang Cao, Xianfeng
  Wang, Yucheng Zhu, Xiongkuo Min, Wei Sun, Dandan Zhu, and Guangtao Zhai.
\newblock {LifeEval}: A multimodal benchmark for assistive {AI} in egocentric
  daily life tasks.
\newblock In \emph{CVPR}, pages 32892--32902, 2026.

\bibitem[Gemmell et~al.(2006)Gemmell, Bell, and Lueder]{gemmell2006mylifebits}
Jim Gemmell, Gordon Bell, and Roger Lueder.
\newblock {MyLifeBits}: A personal database for everything.
\newblock \emph{Communications of the ACM}, 49\penalty0 (1):\penalty0 88--95,
  2006.

\bibitem[Grauman et~al.(2022)Grauman, Westbury, Byrne, Chavis, Furnari,
  Girdhar, Hamburger, Jiang, Liu, Liu, et~al.]{grauman2022ego4d}
Kristen Grauman, Andrew Westbury, Eugene Byrne, Zachary Chavis, Antonino
  Furnari, Rohit Girdhar, Jackson Hamburger, Hao Jiang, Miao Liu, Xingyu Liu,
  et~al.
\newblock {Ego4D}: Around the world in 3,000 hours of egocentric video.
\newblock In \emph{CVPR}, 2022.

\bibitem[Grauman et~al.(2024)Grauman, Westbury, Torresani, Kitani, Malik,
  Afouras, Ashutosh, Baiyya, Bansal, Boote, et~al.]{grauman2024egoexo4d}
Kristen Grauman, Andrew Westbury, Lorenzo Torresani, Kris Kitani, Jitendra
  Malik, Triantafyllos Afouras, Kumar Ashutosh, Vijay Baiyya, Siddhant Bansal,
  Bikram Boote, et~al.
\newblock {Ego-Exo4D}: Understanding skilled human activity from first- and
  {Third-Person} perspectives.
\newblock In \emph{CVPR}, 2024.

\bibitem[Guo et~al.(2026{\natexlab{a}})Guo, Jiao, Liu, Pang, Yang,
  et~al.]{guo2026seeing}
Minghao Guo, Qingyue Jiao, Xiujin Liu, Jianhong Pang, Ruimeng Yang, et~al.
\newblock Seeing, maintaining, and learning: The evolution of multimodal agent
  memory.
\newblock \emph{arXiv preprint arXiv:2610.19366}, 2026{\natexlab{a}}.

\bibitem[Guo et~al.(2026{\natexlab{b}})Guo, Jiao, Shi, Quan, Zhang,
  et~al.]{guo2026memeye}
Minghao Guo, Qingyue Jiao, Zeru Shi, Yihao Quan, Boxuan Zhang, et~al.
\newblock {MemEye}: A visual-centric evaluation framework for multimodal agent
  memory.
\newblock \emph{arXiv preprint arXiv:2605.15128}, 2026{\natexlab{b}}.

\bibitem[Gurrin et~al.(2014)Gurrin, Smeaton, and
  Doherty]{gurrin2014lifelogging}
Cathal Gurrin, Alan~F. Smeaton, and Aiden~R. Doherty.
\newblock {LifeLogging}: Personal big data.
\newblock \emph{Foundations and Trends in Information Retrieval}, 8\penalty0
  (1):\penalty0 1--125, 2014.

\bibitem[Guti{\'e}rrez et~al.(2024)Guti{\'e}rrez, Shu, Gu, Yasunaga, and
  Su]{gutierrez2024hipporag}
Bernal~Jim{\'e}nez Guti{\'e}rrez, Yiheng Shu, Yu Gu, Michihiro Yasunaga, and Yu
  Su.
\newblock {HippoRAG}: Neurobiologically inspired {Long-Term} memory for large
  language models.
\newblock In \emph{NeurIPS}, 2024.

\bibitem[Han et~al.(2026)Han, Ebrahimi, Gokay, Ku, Ovsjanikov, Babukova, Zoran,
  Patraucean, Carreira, Zisserman, and Damen]{han2026singlelife}
Tengda Han, Sayna Ebrahimi, Dilara Gokay, Li~Yang Ku, Maks Ovsjanikov, Iva
  Babukova, Daniel Zoran, Viorica Patraucean, Joao Carreira, Andrew Zisserman,
  and Dima Damen.
\newblock Unique lives, shared world: Learning from single-life videos.
\newblock In \emph{CVPR}, pages 24021--24030, 2026.

\bibitem[Hao et~al.(2025)Hao, Han, Li, Li, and Yue]{hao2025rap}
Haoran Hao, Jiaming Han, Changsheng Li, Yu-Feng Li, and Xiangyu Yue.
\newblock {RAP}: Retrieval-augmented personalization for multimodal large
  language models.
\newblock In \emph{CVPR}, 2025.

\bibitem[Hu et~al.(2026)Hu, Wang, and McAuley]{hu2026memoryagentbench}
Yuanzhe Hu, Yu Wang, and Julian McAuley.
\newblock Evaluating memory in {LLM} agents via incremental {Multi-Turn}
  interactions.
\newblock In \emph{ICLR}, 2026.

\bibitem[Huang et~al.(2026)Huang, Liu, Wang, Xu, Li, Wen, Li, Lu, Wang, Guo,
  Jin, and Zeng]{huang2026apmbench}
Jianguo Huang, Jinming Liu, Qiyao Wang, Liang Xu, Jianhang Li, Zhimian Wen,
  Mingda Li, Shule Lu, Zhicheng Wang, Yuhan Guo, Xin Jin, and Wenjun Zeng.
\newblock {APM-Bench}: Benchmarking cross-session persistent memory for
  egocentric streaming video assistants.
\newblock \emph{arXiv preprint arXiv:2609.37559}, 2026.

\bibitem[Jang et~al.(2023)Jang, Kim, Lin, Wang, Hessel, Zettlemoyer,
  Hajishirzi, Choi, and Ammanabrolu]{jang2023soups}
Joel Jang, Seungone Kim, Bill~Yuchen Lin, Yizhong Wang, Jack Hessel, Luke
  Zettlemoyer, Hannaneh Hajishirzi, Yejin Choi, and Prithviraj Ammanabrolu.
\newblock Personalized soups: Personalized large language model alignment via
  post-hoc parameter merging.
\newblock \emph{arXiv preprint arXiv:2310.11564}, 2023.

\bibitem[Jia et~al.(2022)Jia, Lei, Zhu, and Huang]{jia2022egotaskqa}
Baoxiong Jia, Ting Lei, Song-Chun Zhu, and Siyuan Huang.
\newblock {EgoTaskQA}: Understanding human tasks in egocentric videos.
\newblock In \emph{NeurIPS}, 2022.

\bibitem[Jiang et~al.(2025{\natexlab{a}})Jiang, Hao, Cho, Li, Yuan, Chen,
  Ungar, Taylor, and Roth]{jiang2025personamem}
Bowen Jiang, Zhuoqun Hao, Young-Min Cho, Bryan Li, Yuan Yuan, Sihao Chen, Lyle
  Ungar, Camillo~J. Taylor, and Dan Roth.
\newblock Know me, respond to me: Benchmarking {LLMs} for dynamic user
  profiling and personalized responses at scale.
\newblock In \emph{Conference on Language Modeling (COLM)}, 2025{\natexlab{a}}.

\bibitem[Jiang et~al.(2026)Jiang, Yuan, Hao, Liu, Shen, Chen, Wornell,
  Callison-Burch, Ungar, Roth, Fostiropoulos, Guo, Fan, Taylor, and
  Yu]{jiang2026personamemv3}
Bowen Jiang, Yuan Yuan, Zhuoqun Hao, Yuchen Liu, Maohao Shen, Sihao Chen,
  Gregory Wornell, Chris Callison-Burch, Lyle Ungar, Dan Roth, Iordanis
  Fostiropoulos, Qi Guo, Xiangjun Fan, Camillo~J. Taylor, and Hanchao Yu.
\newblock {PersonaMem-v3}: Toward omni-platform personal intelligence for
  holistic user understanding, recommendation, and agentic tasks.
\newblock \emph{arXiv preprint arXiv:2608.21381}, 2026.

\bibitem[Jiang et~al.(2025{\natexlab{b}})Jiang, Zhang, Garg, Arora, Kuo, Xu,
  Colak, and Dong]{jiang2025memoryqa}
Hongda Jiang, Xinyuan Zhang, Siddhant Garg, Rishab Arora, Shiun-Zu Kuo, Jiayang
  Xu, Aaron Colak, and Xin~Luna Dong.
\newblock {Memory-QA}: Answering recall questions based on multimodal memories.
\newblock In \emph{Proceedings of the Conference on Empirical Methods in
  Natural Language Processing}, pages 24244--24266, 2025{\natexlab{b}}.

\bibitem[Jiang et~al.(2025{\natexlab{c}})Jiang, Meng, Yang, Yavuz, Zhou, and
  Chen]{jiang2025vlm2vec}
Ziyan Jiang, Rui Meng, Xinyi Yang, Semih Yavuz, Yingbo Zhou, and Wenhu Chen.
\newblock {VLM2Vec}: Training {Vision-Language} models for massive multimodal
  embedding tasks.
\newblock In \emph{ICLR}, 2025{\natexlab{c}}.

\bibitem[Kang et~al.(2025)Kang, Ji, Zhao, and Bai]{kang2025memoryos}
Jiazheng Kang, Mingming Ji, Zhe Zhao, and Ting Bai.
\newblock Memory {OS} of {AI} agent.
\newblock In \emph{Proceedings of the Conference on Empirical Methods in
  Natural Language Processing}, 2025.

\bibitem[Kong et~al.(2026)Kong, Feng, Liang, Wang, Sun, Yang, Li, Zhou, Nie,
  Wang, Zhou, Jia, Xu, Shi, and Huang]{kong2026proactivemobile}
Dezhi Kong, Zhengzhao Feng, Qiliang Liang, Hao Wang, Haofei Sun, Changpeng
  Yang, Yang Li, Peng Zhou, Shuai Nie, Hongzhen Wang, Linfeng Zhou, Hao Jia,
  Jiaming Xu, Runyu Shi, and Ying Huang.
\newblock {ProactiveMobile}: A comprehensive benchmark for boosting proactive
  intelligence on mobile devices.
\newblock In \emph{CVPR}, pages 27503--27513, 2026.

\bibitem[Kumar et~al.(2024)Kumar, Viswanathan, Yerra, Salemi, Rossi,
  Dernoncourt, Deilamsalehy, Chen, Zhang, Agarwal, Lipka, Nguyen, Nguyen, and
  Zamani]{kumar2024longlamp}
Ishita Kumar, Snigdha Viswanathan, Sushrita Yerra, Alireza Salemi, Ryan~A.
  Rossi, Franck Dernoncourt, Hanieh Deilamsalehy, Xiang Chen, Ruiyi Zhang,
  Shubham Agarwal, Nedim Lipka, Chien~Van Nguyen, Thien~Huu Nguyen, and Hamed
  Zamani.
\newblock {LongLaMP}: A benchmark for personalized long-form text generation.
\newblock \emph{arXiv preprint arXiv:2407.11016}, 2024.

\bibitem[Lee et~al.(2024)Lee, Chen, Furuta, Canny, and
  Fischer]{lee2024readagent}
Kuang-Huei Lee, Xinyun Chen, Hiroki Furuta, John Canny, and Ian Fischer.
\newblock A {Human-Inspired} reading agent with gist memory of very long
  contexts.
\newblock In \emph{Proceedings of the International Conference on Machine
  Learning}, 2024.

\bibitem[Lewis et~al.(2020)Lewis, Perez, Piktus, Petroni, Karpukhin, Goyal,
  K{\"u}ttler, Lewis, tau Yih, Rockt{\"a}schel, Riedel, and
  Kiela]{lewis2020rag}
Patrick Lewis, Ethan Perez, Aleksandra Piktus, Fabio Petroni, Vladimir
  Karpukhin, Naman Goyal, Heinrich K{\"u}ttler, Mike Lewis, Wen tau Yih, Tim
  Rockt{\"a}schel, Sebastian Riedel, and Douwe Kiela.
\newblock Retrieval-augmented generation for knowledge-intensive {NLP} tasks.
\newblock In \emph{NeurIPS}, 2020.

\bibitem[Li et~al.(2026{\natexlab{a}})Li, Wu, Liu, Ding, Li, and
  Zhang]{li2026magicvideo}
Jiazheng Li, Chi-Hao Wu, Yunze Liu, Kaize Ding, Jundong Li, and Chuxu Zhang.
\newblock Bridging modalities, spanning time: Structured memory for ultra-long
  agentic video reasoning.
\newblock \emph{arXiv preprint arXiv:2605.08271}, 2026{\natexlab{a}}.

\bibitem[Li et~al.(2025{\natexlab{a}})Li, Zhang, and Ma]{li2025omniquery}
Jiahao~Nick Li, Zhuohao~Jerry Zhang, and Jiaju Ma.
\newblock {OmniQuery}: Contextually augmenting captured multimodal memory to
  enable personal question answering.
\newblock In \emph{Proceedings of the CHI Conference on Human Factors in
  Computing Systems}, 2025{\natexlab{a}}.

\bibitem[Li et~al.(2026{\natexlab{b}})Li, Zhang, Long, Chen, Song, Bai, Yang,
  Xie, Yang, Liu, Zhou, and Lin]{li2026qwen3vlembedding}
Mingxin Li, Yanzhao Zhang, Dingkun Long, Keqin Chen, Sibo Song, Shuai Bai,
  Zhibo Yang, Pengjun Xie, An Yang, Dayiheng Liu, Jingren Zhou, and Junyang
  Lin.
\newblock {Qwen3-VL-Embedding} and {Qwen3-VL-Reranker}: A unified framework for
  state-of-the-art multimodal retrieval and ranking.
\newblock \emph{arXiv preprint arXiv:2601.04720}, 2026{\natexlab{b}}.

\bibitem[Li et~al.(2025{\natexlab{b}})Li, Dong, Jin, Zhang, Zhou, Zhu, Zhang,
  and Dou]{li2025searcho1}
Xiaoxi Li, Guanting Dong, Jiajie Jin, Yuyao Zhang, Yujia Zhou, Yutao Zhu,
  Peitian Zhang, and Zhicheng Dou.
\newblock {Search-o1}: Agentic {Search-Enhanced} large reasoning models.
\newblock In \emph{Proceedings of the Conference on Empirical Methods in
  Natural Language Processing}, 2025{\natexlab{b}}.

\bibitem[Liang et~al.(2026)Liang, Li, Chen, Zhang, Lu, and Li]{liang2026oasis}
Zhijia Liang, Jiaming Li, Weikai Chen, Yanhao Zhang, Haonan Lu, and Guanbin Li.
\newblock {OASIS}: On-demand hierarchical event memory for streaming video
  reasoning.
\newblock In \emph{CVPR}, pages 2821--2831, 2026.

\bibitem[Liao et~al.(2026)Liao, Kokowski, Sun, Xian, S{\'a}nchez, Su, Tombari,
  Yeung-Levy, and Tresp]{liao2026proactegomem}
Ruotong Liao, Meikel Kokowski, Xiaoxiao Sun, Yongqin Xian, Laura~Bravo
  S{\'a}nchez, Shiye Su, Federico Tombari, Serena Yeung-Levy, and Volker Tresp.
\newblock {ProactEgoMem}: Benchmarking proactive memory in streaming egocentric
  video.
\newblock \emph{arXiv preprint arXiv:2610.30089}, 2026.

\bibitem[Lin et~al.(2024)Lin, Fang, Chen, Wan, Luo, Li, Liu, and
  Sun]{lin2024streamingbench}
Junming Lin, Zheng Fang, Chi Chen, Zihao Wan, Fuwen Luo, Peng Li, Yang Liu, and
  Maosong Sun.
\newblock {StreamingBench}: Assessing the gap for {MLLMs} to achieve streaming
  video understanding.
\newblock \emph{arXiv preprint arXiv:2411.03628}, 2024.

\bibitem[Lin et~al.(2026)Lin, Wu, Liu, Sun, Wang, Yu, Luo, Liu, and
  Barsoum]{lin2026videoseek}
Jingyang Lin, Jialian Wu, Jiang Liu, Ximeng Sun, Ze Wang, Xiaodong Yu, Jiebo
  Luo, Zicheng Liu, and Emad Barsoum.
\newblock {VideoSeek}: Long-horizon video agent with tool-guided seeking.
\newblock In \emph{CVPR}, pages 5465--5475, 2026.

\bibitem[Long et~al.(2026)Long, He, Ye, Pan, Lin, Li, Zhao, and
  Li]{long2026m3agent}
Lin Long, Yichen He, Wentao Ye, Yiyuan Pan, Yuan Lin, Hang Li, Junbo Zhao, and
  Wei Li.
\newblock Seeing, listening, remembering, and reasoning: A multimodal agent
  with {Long-Term} memory.
\newblock In \emph{ICLR}, 2026.

\bibitem[Lu et~al.(2025)Lu, Yang, Qian, Chen, Luo, Wu, Wang, Cong, Zhang, Lin,
  et~al.]{lu2025proactiveagent}
Yaxi Lu, Shenzhi Yang, Cheng Qian, Guirong Chen, Qinyu Luo, Yesai Wu, Huadong
  Wang, Xin Cong, Zhong Zhang, Yankai Lin, et~al.
\newblock Proactive agent: Shifting {LLM} agents from reactive responses to
  active assistance.
\newblock In \emph{ICLR}, 2025.

\bibitem[Lv et~al.(2024)Lv, Charron, Moulon, Gamino, Peng, Sweeney, Miller,
  Tang, Meissner, Dong, et~al.]{lv2024aea}
Zhaoyang Lv, Nicholas Charron, Pierre Moulon, Alexander Gamino, Cheng Peng,
  Chris Sweeney, Edward Miller, Huixuan Tang, Jeff Meissner, Jing Dong, et~al.
\newblock Aria everyday activities dataset.
\newblock \emph{arXiv preprint arXiv:2402.13349}, 2024.

\bibitem[Ma et~al.(2024)Ma, Ye, Postyeni, Gamino, Baiyya, Pesqueira, Bailey,
  Fosas, Hong, Guzov, et~al.]{ma2024nymeria}
Lingni Ma, Yuting Ye, Rowan Postyeni, Alexander~J. Gamino, Vijay Baiyya, Luis
  Pesqueira, Kevin~M. Bailey, David~Soriano Fosas, Fangzhou Hong, Vladimir
  Guzov, et~al.
\newblock Nymeria: A massive collection of egocentric multi-modal human motion
  in the wild.
\newblock In \emph{ECCV}, 2024.

\bibitem[Maharana et~al.(2024)Maharana, Lee, Tulyakov, Bansal, Barbieri, and
  Fang]{maharana2024locomo}
Adyasha Maharana, Dong-Ho Lee, Sergey Tulyakov, Mohit Bansal, Francesco
  Barbieri, and Yuwei Fang.
\newblock Evaluating very long-term conversational memory of {LLM} agents.
\newblock In \emph{Proceedings of the 62nd Annual Meeting of the Association
  for Computational Linguistics (Volume 1: Long Papers)}, pages 13851--13870,
  2024.

\bibitem[Mangalam et~al.(2023)Mangalam, Akshulakov, and
  Malik]{mangalam2023egoschema}
Karttikeya Mangalam, Raiymbek Akshulakov, and Jitendra Malik.
\newblock {EgoSchema}: A diagnostic benchmark for very long-form video language
  understanding.
\newblock In \emph{NeurIPS}, 2023.

\bibitem[Mehrotra et~al.(2016)Mehrotra, Pejovic, Vermeulen, Hendley, and
  Musolesi]{mehrotra2016myphone}
Abhinav Mehrotra, Veljko Pejovic, Jo Vermeulen, Robert Hendley, and Mirco
  Musolesi.
\newblock My phone and me: Understanding people's receptivity to mobile
  notifications.
\newblock In \emph{Proceedings of the CHI Conference on Human Factors in
  Computing Systems}, pages 1021--1032, 2016.

\bibitem[Mei et~al.(2026)Mei, Chen, Yang, Hou, Li, and Byrne]{mei2026atm}
Jingbiao Mei, Jinghong Chen, Guangyu Yang, Xinyu Hou, Margaret Li, and Bill
  Byrne.
\newblock According to me: Long-term personalized referential memory {QA}.
\newblock \emph{arXiv preprint arXiv:2603.01990}, 2026.

\bibitem[Nguyen et~al.(2024)Nguyen, Liu, Li, Cai, Ojha, and
  Lee]{nguyen2024yollava}
Thao Nguyen, Haotian Liu, Yuheng Li, Mu Cai, Utkarsh Ojha, and Yong~Jae Lee.
\newblock {Yo'LLaVA}: Your personalized language and vision assistant.
\newblock In \emph{NeurIPS}, 2024.

\bibitem[Nie et~al.(2026)Nie, Fu, Zhang, Yang, and Shan]{nie2026personavlm}
Chang Nie, Chaoyou Fu, Yifan Zhang, Haihua Yang, and Caifeng Shan.
\newblock {PersonaVLM}: Long-term personalized multimodal {LLMs}.
\newblock In \emph{CVPR}, pages 15000--15009, 2026.

\bibitem[Niu et~al.(2025)Niu, Li, Miao, Ge, Zhou, He, Dong, Duan, Ding, Qian,
  Zhang, Zang, Cao, He, and Wang]{li2025ovobench}
Junbo Niu, Yifei Li, Ziyang Miao, Chunjiang Ge, Yuanhang Zhou, Qihao He, Xiaoyi
  Dong, Haodong Duan, Shuangrui Ding, Rui Qian, Pan Zhang, Yuhang Zang, Yuhang
  Cao, Conghui He, and Jiaqi Wang.
\newblock {OVO-Bench}: How far is your {Video-LLMs} from {Real-World} online
  video understanding?
\newblock In \emph{CVPR}, pages 18902--18913, 2025.

\bibitem[Packer et~al.(2023)Packer, Wooders, Lin, Fang, Patil, Stoica, and
  Gonzalez]{packer2023memgpt}
Charles Packer, Sarah Wooders, Kevin Lin, Vivian Fang, Shishir~G. Patil, Ion
  Stoica, and Joseph~E. Gonzalez.
\newblock {MemGPT}: Towards {LLMs} as operating systems.
\newblock \emph{arXiv preprint arXiv:2310.08560}, 2023.

\bibitem[Pi et~al.(2025)Pi, Zhang, Han, Zhang, Pan, and Zhang]{pi2025pvit}
Renjie Pi, Jianshu Zhang, Tianyang Han, Jipeng Zhang, Rui Pan, and Tong Zhang.
\newblock Personalized visual instruction tuning.
\newblock In \emph{ICLR}, 2025.

\bibitem[Piehl and Ye(2026)]{piehl2026memfit}
Mitchell Piehl and Muchao Ye.
\newblock {MemFit}: Efficient long-term agentic memory.
\newblock \emph{arXiv preprint arXiv:2610.00872}, 2026.

\bibitem[Qian et~al.(2025)Qian, Ding, Dong, Zhang, Zang, Cao, Lin, and
  Wang]{qian2025dispider}
Rui Qian, Shuangrui Ding, Xiaoyi Dong, Pan Zhang, Yuhang Zang, Yuhang Cao,
  Dahua Lin, and Jiaqi Wang.
\newblock Dispider: Enabling video {LLMs} with active {Real-Time} interaction
  via disentangled perception, decision, and reaction.
\newblock In \emph{CVPR}, 2025.

\bibitem[Radford et~al.(2021)Radford, Kim, Hallacy, Ramesh, Goh, Agarwal,
  Sastry, Askell, Mishkin, Clark, Krueger, and Sutskever]{radford2021clip}
Alec Radford, Jong~Wook Kim, Chris Hallacy, Aditya Ramesh, Gabriel Goh,
  Sandhini Agarwal, Girish Sastry, Amanda Askell, Pamela Mishkin, Jack Clark,
  Gretchen Krueger, and Ilya Sutskever.
\newblock Learning transferable visual models from natural language
  supervision.
\newblock In \emph{Proceedings of the International Conference on Machine
  Learning}, 2021.

\bibitem[Rasmussen et~al.(2025)Rasmussen, Paliychuk, Beauvais, Ryan, and
  Chalef]{rasmussen2025zep}
Preston Rasmussen, Pavlo Paliychuk, Travis Beauvais, Jack Ryan, and Daniel
  Chalef.
\newblock Zep: A temporal knowledge graph architecture for agent memory.
\newblock \emph{arXiv preprint arXiv:2501.13956}, 2025.

\bibitem[Salemi et~al.(2024)Salemi, Mysore, Bendersky, and
  Zamani]{salemi2024lamp}
Alireza Salemi, Sheshera Mysore, Michael Bendersky, and Hamed Zamani.
\newblock {LaMP}: When large language models meet personalization.
\newblock In \emph{Proceedings of the Annual Meeting of the Association for
  Computational Linguistics}, 2024.

\bibitem[Sarthi et~al.(2024)Sarthi, Abdullah, Tuli, Khanna, Goldie, and
  Manning]{sarthi2024raptor}
Parth Sarthi, Salman Abdullah, Aditi Tuli, Shubh Khanna, Anna Goldie, and
  Christopher~D. Manning.
\newblock {RAPTOR}: Recursive abstractive processing for {Tree-Organized}
  retrieval.
\newblock In \emph{ICLR}, 2024.

\bibitem[Seifi et~al.(2026)Seifi, Gardier, Dorovatas, Reino, and
  Aljundi]{seifi2026ego}
Soroush Seifi, Simon Gardier, Vaggelis Dorovatas, Daniel~Olmeda Reino, and
  Rahaf Aljundi.
\newblock {Ego}: Embedding-guided personalization of vision-language models.
\newblock In \emph{CVPR}, pages 11674--11683, 2026.

\bibitem[Seth et~al.(2026)Seth, Mei, Zhao, Nagaraja, Chang, Meyer, Lan, Xiong,
  Chandra, Shi, Manocha, and Cai]{seth2026egoavu}
Ashish Seth, Xinhao Mei, Changsheng Zhao, Varun Nagaraja, Ernie Chang,
  Gregory~P. Meyer, Gael~Le Lan, Yunyang Xiong, Vikas Chandra, Yangyang Shi,
  Dinesh Manocha, and Zhipeng Cai.
\newblock {EgoAVU}: Egocentric audio-visual understanding.
\newblock In \emph{CVPR}, pages 15805--15814, 2026.

\bibitem[Shi et~al.(2025)Shi, Yan, Xu, Li, Chen, Li, Yu, Li, and
  Yeo]{shi2025pvchat}
Yufei Shi, Weilong Yan, Gang Xu, Yumeng Li, Yucheng Chen, Zhenxi Li,
  Fei~Richard Yu, Ming Li, and Si~Yong Yeo.
\newblock {PVChat}: Personalized video chat with {One-Shot} learning.
\newblock In \emph{ICCV}, 2025.

\bibitem[Subedi et~al.(2026)Subedi, Bazzani, and
  Al-Halah]{subedi2026interactiveem}
Nikesh Subedi, Loris Bazzani, and Ziad Al-Halah.
\newblock Interactive episodic memory with user feedback.
\newblock In \emph{CVPR}, pages 38826--38835, 2026.

\bibitem[Sun et~al.(2023)Sun, Yan, Ma, Wang, Ren, Chen, Yin, and
  Ren]{sun2023rankgpt}
Weiwei Sun, Lingyong Yan, Xinyu Ma, Shuaiqiang Wang, Pengjie Ren, Zhumin Chen,
  Dawei Yin, and Zhaochun Ren.
\newblock Is {ChatGPT} good at search? investigating large language models as
  {Re-Ranking} agents.
\newblock In \emph{Proceedings of the Conference on Empirical Methods in
  Natural Language Processing}, 2023.

\bibitem[Tran et~al.(2023)Tran, Nguyen, Dang-Nguyen, Heller, Spiess,
  Loko{\v{c}}, Pe{\v{s}}ka, Nguyen, Khan, Duane, et~al.]{tran2023lsc}
Ly-Duyen Tran, Manh-Duy Nguyen, Duc-Tien Dang-Nguyen, Silvan Heller, Florian
  Spiess, Jakub Loko{\v{c}}, Ladislav Pe{\v{s}}ka, Thao-Nhu Nguyen,
  Omar~Shahbaz Khan, Aaron Duane, et~al.
\newblock Comparing interactive retrieval approaches at the lifelog search
  challenge 2021.
\newblock \emph{IEEE Access}, 2023.

\bibitem[Wang et~al.(2026{\natexlab{a}})Wang, Niu, Zou, Yang, Wang, Shi, Du,
  Chai, Pang, Tang, Wang, and Chen]{wang2026mcppersona}
Wenhao Wang, Peizhi Niu, Gongyi Zou, Xiyuan Yang, Jingxing Wang, Haoting Shi,
  Yaxin Du, Jingyi Chai, Xianghe Pang, Shuo Tang, Yanfeng Wang, and Siheng
  Chen.
\newblock {MCP-Persona}: Benchmarking {LLM} agents on real-world personal
  applications via environment simulation.
\newblock In \emph{International Conference on Machine Learning (ICML)},
  2026{\natexlab{a}}.

\bibitem[Wang et~al.(2023)Wang, Kwon, Rad, Pan, Chakraborty, Andrist, Bohus,
  Feniello, Tekin, Frujeri, Joshi, and Pollefeys]{wang2023holoassist}
Xin Wang, Taein Kwon, Mahdi Rad, Bowen Pan, Ishani Chakraborty, Sean Andrist,
  Dan Bohus, Ashley Feniello, Bugra Tekin, Felipe~Vieira Frujeri, Neel Joshi,
  and Marc Pollefeys.
\newblock {HoloAssist}: an egocentric human interaction dataset for interactive
  {AI} assistants in the real world.
\newblock In \emph{ICCV}, 2023.

\bibitem[Wang et~al.(2024)Wang, Zhang, Zohar, and
  Yeung-Levy]{wang2024videoagent}
Xiaohan Wang, Yuhui Zhang, Orr Zohar, and Serena Yeung-Levy.
\newblock {VideoAgent}: Long-form video understanding with large language model
  as agent.
\newblock In \emph{ECCV}, 2024.

\bibitem[Wang et~al.(2026{\natexlab{b}})Wang, Zhao, Rodriguez, Sachan, Oguz,
  Moon, Li, Ghosh, Dong, and Yih]{wang2026sember}
Xiaodong Wang, Xuanyi Zhao, Pedro Rodriguez, Devendra~Singh Sachan, Barlas
  Oguz, Seungwhan Moon, Shang-Wen Li, Gargi Ghosh, Xin Dong, and Wen-Tau Yih.
\newblock {S-EMBER}: A large-scale benchmark for streaming egocentric memory
  retrieval.
\newblock \emph{arXiv preprint arXiv:2607.02689}, 2026{\natexlab{b}}.

\bibitem[Wang et~al.(2025{\natexlab{a}})Wang, Meng, Wang, Liang, Wei, Zhang,
  and Zhao]{wang2025mmduet}
Yueqian Wang, Xiaojun Meng, Yuxuan Wang, Jianxin Liang, Jiansheng Wei, Huishuai
  Zhang, and Dongyan Zhao.
\newblock {VideoLLM} knows when to speak: Enhancing {Time-Sensitive} video
  comprehension with {Video-Text} duet interaction format.
\newblock In \emph{Findings of the Association for Computational Linguistics:
  EMNLP}, 2025{\natexlab{a}}.

\bibitem[Wang et~al.(2025{\natexlab{b}})Wang, Yu, Stengel-Eskin, Yoon, Cheng,
  Bertasius, and Bansal]{wang2025videotree}
Ziyang Wang, Shoubin Yu, Elias Stengel-Eskin, Jaehong Yoon, Feng Cheng, Gedas
  Bertasius, and Mohit Bansal.
\newblock {VideoTree}: Adaptive tree-based video representation for {LLM}
  reasoning on long videos.
\newblock In \emph{CVPR}, 2025{\natexlab{b}}.

\bibitem[Wang et~al.(2026{\natexlab{c}})Wang, Zhang, Yu, Zhang, Zhao, Yoon,
  Lee, Bertasius, and Bansal]{wang2026egomemory}
Ziyang Wang, Yue Zhang, Shoubin Yu, Ce Zhang, Zengqi Zhao, Jaehong Yoon, Hyunji
  Lee, Gedas Bertasius, and Mohit Bansal.
\newblock {EgoMemReason}: A memory-driven reasoning benchmark for long-horizon
  egocentric video understanding.
\newblock In \emph{Conference on Language Modeling (COLM)}, 2026{\natexlab{c}}.

\bibitem[Wu et~al.(2025)Wu, Wang, Yu, Zhang, Chang, and Yu]{wu2025longmemeval}
Di Wu, Hongwei Wang, Wenhao Yu, Yuwei Zhang, Kai-Wei Chang, and Dong Yu.
\newblock {LongMemEval}: Benchmarking chat assistants on long-term interactive
  memory.
\newblock In \emph{ICLR}, 2025.

\bibitem[Wu et~al.(2024)Wu, Lyu, Xia, Zhang, Barrow, Kumar, Mirtaheri, Chen,
  Rossi, Dernoncourt, et~al.]{wu2024pmllmsurvey}
Junda Wu, Hanjia Lyu, Yu Xia, Zhehao Zhang, Joe Barrow, Ishita Kumar, Mehrnoosh
  Mirtaheri, Hongjie Chen, Ryan~A. Rossi, Franck Dernoncourt, et~al.
\newblock Personalized multimodal large language models: A survey.
\newblock \emph{arXiv preprint arXiv:2412.02142}, 2024.

\bibitem[Wu et~al.(2026)Wu, Pappu, Zou, Kim, Mao, Zhou, Yu, Chen, and
  Zou]{wu2026collabint}
Sean Wu, Aneesh Pappu, Jiaru Zou, Yubin Kim, Yuncong Mao, Hongjian Zhou, Junchi
  Yu, Jieneng Chen, and James Zou.
\newblock Measuring {AI} agents as teammates with collaborative intelligence.
\newblock \emph{arXiv preprint arXiv:2611.02633}, 2026.

\bibitem[Xiao et~al.(2026)Xiao, Zhang, Zhu, and Yao]{xiao2026myego}
Junbin Xiao, Shenglang Zhang, Pengxiang Zhu, and Angela Yao.
\newblock Ego-grounding for personalized question-answering in egocentric
  videos.
\newblock In \emph{CVPR}, pages 40537--40547, 2026.

\bibitem[Xu et~al.(2022)Xu, Szlam, and Weston]{xu2022msc}
Jing Xu, Arthur Szlam, and Jason Weston.
\newblock Beyond goldfish memory: {Long-Term} {Open-Domain} conversation.
\newblock In \emph{Proceedings of the Annual Meeting of the Association for
  Computational Linguistics}, 2022.

\bibitem[Xu et~al.(2025)Xu, Liang, Mei, Gao, Tan, and Zhang]{xu2025amem}
Wujiang Xu, Zujie Liang, Kai Mei, Hang Gao, Juntao Tan, and Yongfeng Zhang.
\newblock {A-MEM}: Agentic memory for {LLM} agents.
\newblock In \emph{NeurIPS}, 2025.

\bibitem[Xu et~al.(2026)Xu, Sun, Liu, Zhou, Qiao, Ma, Tang, Wang, Jiang, and
  Jiang]{xu2026napmem}
Yue Xu, Yutao Sun, Yihao Liu, Mengyu Zhou, Jiayi Qiao, Lu Ma, Kai Tang, Wenjie
  Wang, Xiaoxi Jiang, and Guanjun Jiang.
\newblock From passive retrieval to active memory navigation: Learning to use
  memory as a structured action space.
\newblock \emph{arXiv preprint arXiv:2607.05794}, 2026.

\bibitem[Yan et~al.(2025)Yan, Ren, Liu, Xu, Wang, et~al.]{yan2025teleego}
Jiaqi Yan, Ruilong Ren, Jingren Liu, Shuning Xu, Ling Wang, et~al.
\newblock {TeleEgo}: Benchmarking egocentric {AI} assistants in the wild.
\newblock \emph{arXiv preprint arXiv:2510.23981}, 2025.

\bibitem[Yang et~al.(2025{\natexlab{a}})Yang, Xu, Zeng, Liu, Jiang, Lu, Chen,
  Jiang, Xing, and Yan]{yang2025contextagent}
Bufang Yang, Lilin Xu, Liekang Zeng, Kaiwei Liu, Siyang Jiang, Wenrui Lu,
  Hongkai Chen, Xiaofan Jiang, Guoliang Xing, and Zhenyu Yan.
\newblock {ContextAgent}: Context-aware proactive {LLM} agents with open-world
  sensory perceptions.
\newblock In \emph{NeurIPS}, 2025{\natexlab{a}}.

\bibitem[Yang et~al.(2025{\natexlab{b}})Yang, Liu, Guo, Dong, Zhang, Zhang,
  Wang, Zhou, Xie, Wang, et~al.]{yang2025egolife}
Jingkang Yang, Shuai Liu, Hongming Guo, Yuhao Dong, Xiamengwei Zhang, Sicheng
  Zhang, Pengyun Wang, Zitang Zhou, Binzhu Xie, Ziyue Wang, et~al.
\newblock {EgoLife}: Towards egocentric life assistant.
\newblock In \emph{CVPR}, 2025{\natexlab{b}}.

\bibitem[Yang et~al.(2026)Yang, Proehl, Bharadwaj, Fan, Cole, Kim, Brown,
  Thacker, Glaese, and Patwardhan]{yang2026lifeval}
Jenny Yang, Elizabeth Proehl, Anjan Bharadwaj, Emily Fan, Charlotte Cole, James
  Kim, Noam Brown, Phoebe Thacker, Amelia Glaese, and Tejal Patwardhan.
\newblock {LifeVal}: Evaluating {AI} model performance on personalized agentic
  consumer tasks.
\newblock \emph{arXiv preprint arXiv:2611.06687}, 2026.

\bibitem[Yao et~al.(2023)Yao, Zhao, Yu, Du, Shafran, Narasimhan, and
  Cao]{yao2023react}
Shunyu Yao, Jeffrey Zhao, Dian Yu, Nan Du, Izhak Shafran, Karthik Narasimhan,
  and Yuan Cao.
\newblock {ReAct}: Synergizing reasoning and acting in language models.
\newblock In \emph{ICLR}, 2023.

\bibitem[Yeo et~al.(2026)Yeo, Kim, Yoon, and Hwang]{yeo2026worldmm}
Woongyeong Yeo, Kangsan Kim, Jaehong Yoon, and Sung~Ju Hwang.
\newblock {WorldMM}: Dynamic multimodal memory agent for long video reasoning.
\newblock In \emph{CVPR}, pages 25599--25609, 2026.

\bibitem[Yin et~al.(2026{\natexlab{a}})Yin, Peng, Li, Xiong, and
  Lu]{yin2026haven}
Xinlei Yin, Xiulian Peng, Xiao Li, Zhiwei Xiong, and Yan Lu.
\newblock Hierarchical long video understanding with audiovisual entity
  cohesion and agentic search.
\newblock In \emph{CVPR}, pages 32882--32891, 2026{\natexlab{a}}.

\bibitem[Yin et~al.(2026{\natexlab{b}})Yin, Meng, Chen, Ding, Shao, and
  Yu]{yin2026videoarm}
Yufei Yin, Qianke Meng, Minghao Chen, Jiajun Ding, Zhenwei Shao, and Zhou Yu.
\newblock {VideoARM}: Agentic reasoning over hierarchical memory for long-form
  video understanding.
\newblock In \emph{CVPR}, pages 24042--24051, 2026{\natexlab{b}}.

\bibitem[Yu et~al.(2026{\natexlab{a}})Yu, Shu, Yang, Fu, Sunkara, Wang, Chen,
  Bansal, and Gong]{yu2026ego2web}
Shoubin Yu, Lei Shu, Antoine Yang, Yao Fu, Srinivas Sunkara, Maria Wang,
  Jindong Chen, Mohit Bansal, and Boqing Gong.
\newblock {Ego2Web}: A web agent benchmark grounded in egocentric videos.
\newblock In \emph{CVPR}, pages 25633--25643, 2026{\natexlab{a}}.

\bibitem[Yu et~al.(2026{\natexlab{b}})Yu, Yuan, and Zhang]{yu2026memora}
Zihao Yu, Xiu Yuan, and Chongjie Zhang.
\newblock {MEMORA}: Embodied action memory from egocentric videos for reasoning
  and planning.
\newblock In \emph{Findings of the Association for Computational Linguistics:
  EMNLP}, pages 25551--25600, 2026{\natexlab{b}}.

\bibitem[Zhang et~al.(2024)Zhang, Lu, Islam, Wang, Yu, Bansal, and
  Bertasius]{zhang2024llovi}
Ce Zhang, Taixi Lu, Md~Mohaiminul Islam, Ziyang Wang, Shoubin Yu, Mohit Bansal,
  and Gedas Bertasius.
\newblock A simple {LLM} framework for {Long-Range} video {Question-Answering}.
\newblock In \emph{Proceedings of the Conference on Empirical Methods in
  Natural Language Processing}, 2024.

\bibitem[Zhang et~al.(2026)Zhang, Chen, Roznyatovskiy, Zhang, and
  Sun]{zhang2026egocite}
Le Zhang, Hao Chen, Vlad Roznyatovskiy, Jianzhong Zhang, and Ke Sun.
\newblock {EgoCITE}: Context-augmented indexing and time-aware retrieval for
  long-horizon egocentric memory.
\newblock \emph{arXiv preprint arXiv:2608.12627}, 2026.

\bibitem[Zhang et~al.(2018)Zhang, Dinan, Urbanek, Szlam, Kiela, and
  Weston]{zhang2018personachat}
Saizheng Zhang, Emily Dinan, Jack Urbanek, Arthur Szlam, Douwe Kiela, and Jason
  Weston.
\newblock Personalizing dialogue agents: {I} have a dog, do you have pets too?
\newblock In \emph{Proceedings of the Annual Meeting of the Association for
  Computational Linguistics}, 2018.

\bibitem[Zhang et~al.(2025{\natexlab{a}})Zhang, Dai, Bo, Ma, Li, Chen, Zhu,
  Dong, and Wen]{zhang2025memorysurvey}
Zeyu Zhang, Quanyu Dai, Xiaohe Bo, Chen Ma, Rui Li, Xu Chen, Jieming Zhu,
  Zhenhua Dong, and Ji-Rong Wen.
\newblock A survey on the memory mechanism of large language model based
  agents.
\newblock \emph{ACM Transactions on Information Systems}, 43\penalty0
  (6):\penalty0 1--47, 2025{\natexlab{a}}.

\bibitem[Zhang et~al.(2025{\natexlab{b}})Zhang, Rossi, Kveton, Shao, Yang,
  Zamani, Dernoncourt, Barrow, Yu, Kim, et~al.]{zhang2024personalizationsurvey}
Zhehao Zhang, Ryan~A. Rossi, Branislav Kveton, Yijia Shao, Diyi Yang, Hamed
  Zamani, Franck Dernoncourt, Joe Barrow, Tong Yu, Sungchul Kim, et~al.
\newblock Personalization of large language models: A survey.
\newblock \emph{Transactions on Machine Learning Research}, 2025{\natexlab{b}}.

\bibitem[Zhao et~al.(2024)Zhao, Wang, Zhang, Fu, Do, Agarwal, Lee, and
  Sun]{zhao2024antgpt}
Qi Zhao, Shijie Wang, Ce Zhang, Changcheng Fu, Minh~Quan Do, Nakul Agarwal,
  Kwonjoon Lee, and Chen Sun.
\newblock {AntGPT}: Can large language models help long-term action
  anticipation from videos?
\newblock In \emph{ICLR}, 2024.

\bibitem[Zhao et~al.(2025)Zhao, Hong, Liu, Hazarika, and Lin]{zhao2025prefeval}
Siyan Zhao, Mingyi Hong, Yang Liu, Devamanyu Hazarika, and Kaixiang Lin.
\newblock Do {LLMs} recognize your preferences? evaluating personalized
  preference following in {LLMs}.
\newblock In \emph{ICLR}, 2025.

\bibitem[Zheng et~al.(2026)Zheng, Liu, Shen, Qu, Chen, Wang, Xu, Liu, and
  Cheng]{zheng2026lifedialbench}
Jianjie Zheng, Zhichen Liu, Zhanyu Shen, Jingxiang Qu, Guanhua Chen, Yile Wang,
  Yang Xu, Yang Liu, and Sijie Cheng.
\newblock Evaluating memory capability in continuous lifelog scenario.
\newblock In \emph{Findings of the Association for Computational Linguistics:
  ACL 2026}, 2026.

\bibitem[Zhong et~al.(2026)Zhong, Lin, Zhu, Yuan, Zheng, Liang, Zhang, Shao,
  Li, He, Jiang, and Zhuang]{zhong2026unipersonal}
Yu Zhong, Tianwei Lin, Ruike Zhu, Yuqian Yuan, Haoyu Zheng, Liang Liang,
  Wenqiao Zhang, Feifei Shao, Haoyuan Li, Wanggui He, Hao Jiang, and Yueting
  Zhuang.
\newblock Unified personalized understanding, generating and editing.
\newblock In \emph{CVPR}, pages 29400--29409, 2026.

\bibitem[Zhou et~al.(2025)Zhou, Shu, Zhao, Wu, Liang, Xiao, Qin, Yang, Xiong,
  Zhang, Huang, and Liu]{zhou2025mlvu}
Junjie Zhou, Yan Shu, Bo Zhao, Boya Wu, Zhengyang Liang, Shitao Xiao, Minghao
  Qin, Xi Yang, Yongping Xiong, Bo Zhang, Tiejun Huang, and Zheng Liu.
\newblock {MLVU}: Benchmarking multi-task long video understanding.
\newblock In \emph{CVPR}, 2025.

\bibitem[Zhou et~al.(2026)Zhou, Yu, Wen, Zheng, Zheng, Wu, Zhou, Wu, and
  Shen]{zhou2026realmem}
Wenqi Zhou, Zhuorui Yu, Kaiao Wen, Hao Zheng, Xinyi Zheng, Peiran Wu, Enmin
  Zhou, Chi-Hao Wu, and Junxiao Shen.
\newblock To memories and beyond: From remembering to knowing you across
  long-term multimodal personal archives.
\newblock \emph{arXiv preprint arXiv:2609.19167}, 2026.

\end{thebibliography}
}

\ifarxiv

\fi

\end{document}